\documentclass[10pt,letterpaper]{article}
\usepackage{amsmath,amssymb}
\usepackage{graphicx,booktabs,array,calc}
\usepackage{visualsurvey}
\usepackage{tikz}

\providecommand{\pandocbounded}[1]{#1}

\title{Visual Coding: From Human Intent\texorpdfstring{\\}{ }to Executable Visual Artifacts}
\surveysubtitle{}
\author{Visual-Code-Survey Team}
\affiliation{\normalfont\sffamily\small See \hyperref[sec:contributions]{Contributions} section for a full author list.}
\date{}

\begin{document}
\vspace*{\stretch{2}}
\begin{surveycover}
\maketitle

\begin{abstract}
\textbf{Visual coding} translates human intent into visual artifacts by
generating, editing, and verifying executable programs, declarative
specifications, and native object models. Spanning web interfaces,
scientific visualizations, structured graphics, CAD and procedural 3D
scenes, animations and games, and documents and design, it recasts
visual creation from opaque pixel synthesis into an inspectable,
programmable, and revisable process. This paper presents a comprehensive
technical account of visual coding through the joint design of a
\textbf{learned policy}, an \textbf{executable representation}, and a
\textbf{runtime} that observes and revises its consequences. Across six
connected perspectives---foundations, technical evolution, runtime
harnesses, learning and optimization, artifact domains, and open
frontiers---we formalize visual programs and distinguish construction,
controlled editing, and interactive or temporal behavior; trace the
accumulating roles of specialized program inference, multimodal
translation, and execution-guided authoring; and compare mechanisms for
workflows, state management, tool interfaces, orchestration, validation
gates, recovery, and verification. We further examine architectural and
representation choices, executable data synthesis, multimodal alignment,
correction supervision, preference and reinforcement learning, reusable
abstractions, and experience reuse and adaptation, before grounding them
in domain interfaces and benchmarks across six artifact families.
Synthesizing 105 curated works, we identify nine research directions
across generalization, reliability, efficiency, and human control toward
visual coding systems that faithfully realize human intent and support
continued authorship.
\end{abstract}
\surveycontacts{mickyhimself4@gmail.com}{https://github.com/micky-li-hd/visual-coding-survey}

\surveycoverimage{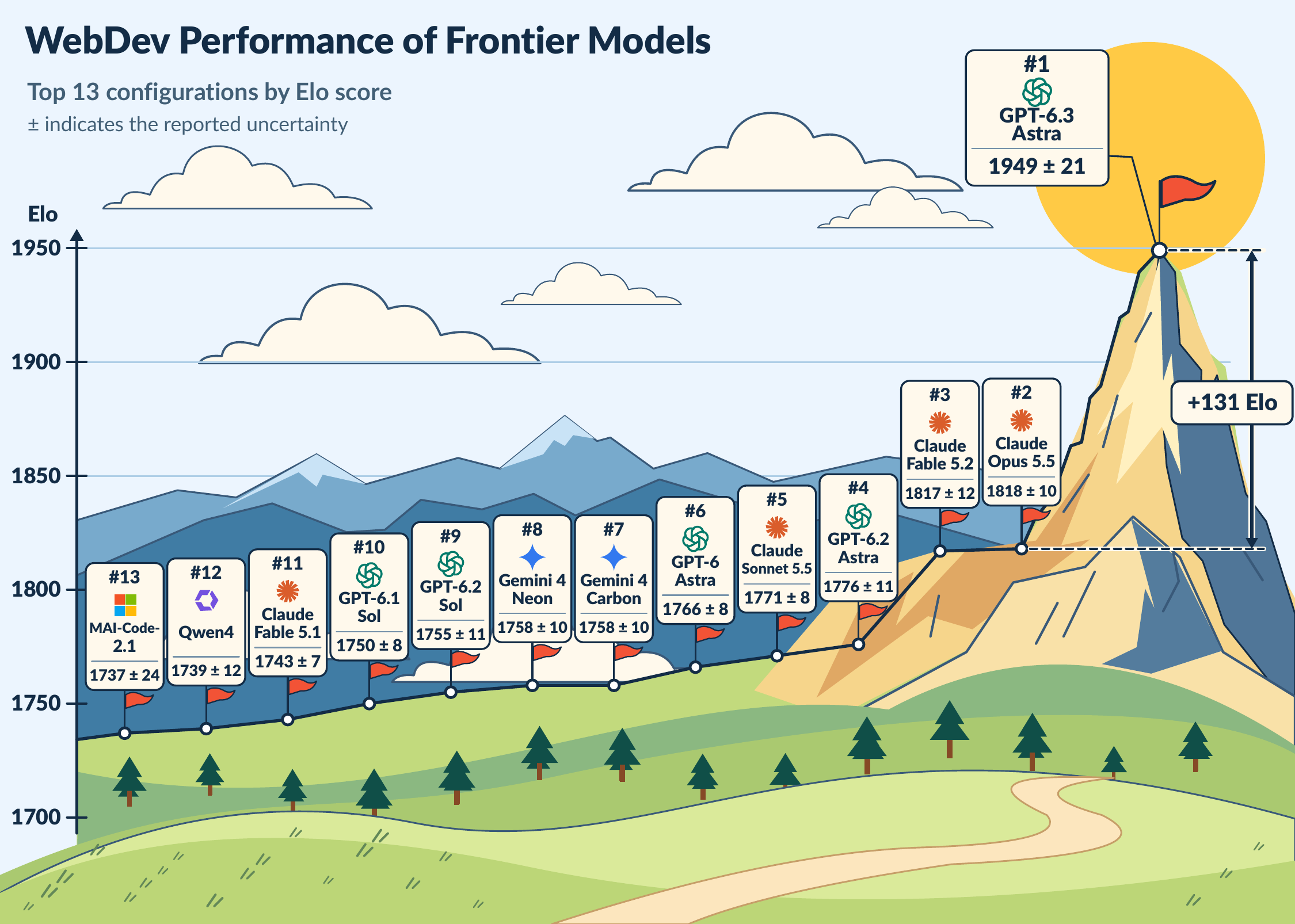}
\IfFileExists{figures/cover.pdf}{
\par\vspace{5pt}
{\footnotesize\centering\hypersetup{urlcolor=SurveyBlue}%
  \textit{*Web-development coding frontier: ranks~13--2 span 1737--1818 Elo along the ridge, while GPT-6.3 Astra opens a +131 Elo summit lead (1949\,$\pm$\,21); vertical elevation maps Elo (1700--1950)} (\href{https://arena.ai/leaderboard/code/webdev}{Code Arena WebDev Overall}, 15 Dec 2026).\par}}{}
\end{surveycover}
\vspace*{\stretch{3}}
\surveycontents

\section{Introduction}\label{introduction}

Human visual intent takes many forms---a natural-language brief, a
sketch, a reference screenshot, a data table, or an existing
design---yet turning that intent into a finished visual artifact demands
more than synthesizing convincing pixels. A web dashboard must bind
marks to underlying data, enforce layout rules, and respond reliably to
user actions; a CAD assembly must satisfy geometric and physical
constraints; an educational animation must coordinate motion and timing
across frames; and a scientific figure or slide deck must remain
structured for subsequent revision. \textbf{Visual coding} realizes this
intent by generating, editing, and verifying explicit
representations---such as HTML/CSS/JavaScript, plotting scripts, SVG,
TikZ, CAD feature sequences, procedural 3D scripts, animation programs,
or native document object models---whose execution produces the target
visual artifact. Programs expose explicit objects, parameters, and
dependencies, while renderers and interactive environments make their
consequences directly observable. Together, they provide a principled
meeting point for visual perception, program synthesis, machine
learning, and computer graphics.

Over the past decade, visual coding has expanded rapidly along several
fronts at once. Early screenshot-to-interface systems and
graphics-program induction established the possibility of recovering
executable constructions from images \citep{pix2code, graphicsprograms}.
Domain-specific representations subsequently exposed richer structural
priors for learning: differentiable vector rasterization, reusable
program libraries, hierarchical part assemblies, and CAD command
sequences \citep{diffvg, dreamcoder, shapeassembly, deepcad}. More
recently, multimodal foundation models have broadened coverage across
visual styles and programming languages
\citep{starvector, viscodex, viscoder2}, while agentic frameworks
surround these models with planning, tool use, execution, visual
inspection, and iterative repair---often combining multiple forms of
evidence within a single authoring episode
\citep{matplotagent, scenecraft, cadassistant}.

This rapid expansion creates an attribution problem. An improvement
reported as stronger visual coding may stem from a better model, a more
expressive representation, richer input context, more informative
runtime observations, or a larger search budget. A model that emits flat
coordinates solves a fundamentally different problem from one that
writes a data-bound specification; likewise, a critic viewing a single
screenshot receives far less diagnostic information than a verifier that
queries a geometric kernel or replays browser interactions. A
comprehensive understanding of the field therefore requires examining both
what models learn and what their representations and execution
environments enable them to construct, observe, and revise.

\begin{figure}[!t]
\centering
{\sffamily\bfseries\fontsize{13}{15}\selectfont
Visual Coding: From Human Intent to Executable Visual Artifacts\par}
\vspace{3bp}\nointerlineskip
\includegraphics[width=\linewidth,trim=0 0 0 17.4bp,clip]{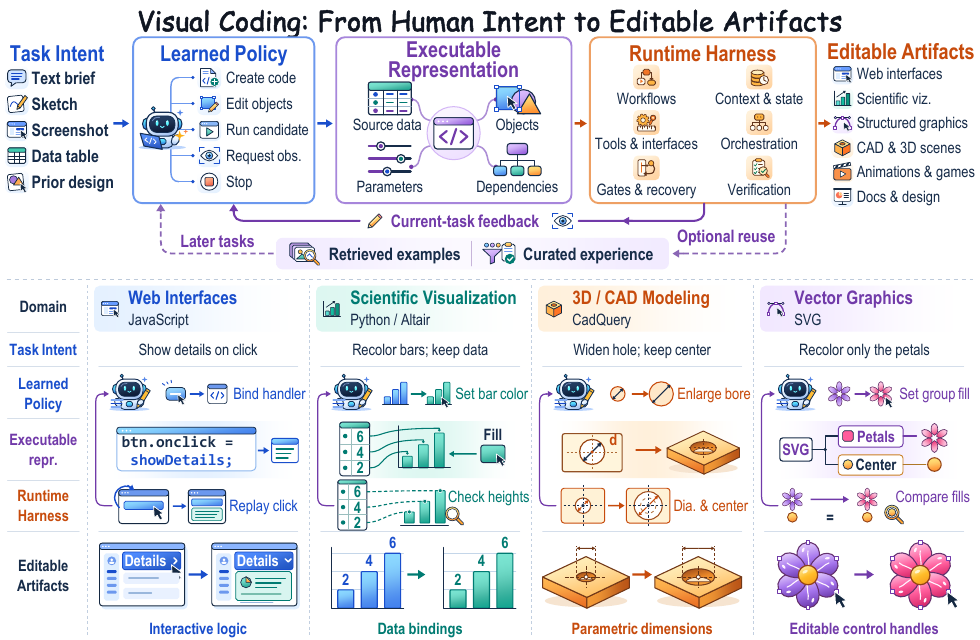}
\caption{\textbf{Visual coding as a coupled policy--representation--runtime
system.} The upper panel traces how task intent flows through a learned
policy and an executable representation into runtime execution,
inspection, and iterative revision, producing editable artifacts across
domains. Task feedback supports refining the current artifact, while
retrieved examples and curated experience support later tasks. The lower
panel instantiates this workflow across four representative domains---web
interfaces (JavaScript), scientific visualization (Python/Altair),
3D/CAD modeling (CadQuery), and vector graphics (SVG)---showing how
diverse human intents translate into executable programs whose rendered
artifacts preserve interactive logic, data bindings, parametric
dimensions, and editable control handles. Representative methods
illustrate complementary components
\citep{viscodex, starvector, deepcad, vegalite, shapeassembly, seaslides, matplotagent, scenecraft, cadassistant}.}\label{fig:01_landscape}
\end{figure}

Our central organizing view is that \textbf{visual coding depends on the
joint design of a learned policy, an executable representation, and a
runtime that observes and revises its consequences}. The policy
translates human intent into program constructions and edits; the
representation determines the controllable units and dependencies
through which that intent is expressed; and the runtime executes the
program, gathers visual or structural evidence, and guides subsequent
decisions. Figure~\ref{fig:01_landscape} illustrates both this coupled
system loop and its realization across representative domains. Task
intent enters a learned policy that selects structure and proposes
changes, an executable representation links rendered appearance to
objects and source data, and the runtime harness executes and inspects
the outcome to support targeted revision or accumulate reusable
experience across tasks.

\subsection{Three recurring
difficulties}\label{three-recurring-difficulties}

\textbf{Appearance underdetermines construction.} Multiple programs can
produce an identical image while exposing very different structures and
controls. A raster image embedded in an SVG, a group of manually
positioned vector marks, and a data-bound chart can look identical on
screen, yet updating the underlying data or regrouping elements
immediately separates what each representation can preserve or
recompute.
Similarly, a single camera view can hide the internal topology of a 3D
solid, and a static browser screenshot cannot confirm whether an
interactive control works. Mapping visual intent or observations to code
therefore entails structural ambiguity even when the visual target is
clear.

\textbf{Visual discrepancies do not directly identify program edits.} A
misplaced label may originate in a local coordinate, a parent transform,
a font substitution, or an upstream layout rule; a collision in a 3D
scene can arise from geometry, object placement, or mismatched
coordinate frames. Effective diagnosis requires mapping an observed
visual or behavioral defect back to the symbolic construct responsible
for it. Visual fault-localization systems address this step explicitly
through grounded regions, structured visual reasoning, and targeted
patch search \citep{visualrepair, svrepair, seeingfixing}. Additional
observations improve outcomes only when the system can translate them
into actionable program changes.

\textbf{Local changes can violate global requirements.} Adjusting a
chart axis may improve visual resemblance while distorting the plotted
values; moving one slide element can introduce overlap elsewhere; fixing
an interactive component can break a previously working route. Because
visual coding combines requested changes with retained obligations, the
relevant unit of correctness is often a transition between artifact
states rather than an isolated snapshot. Multi-turn editing, interactive
development, and native document manipulation make this coupling
explicit \citep{charteditbench, mtweb2code, frontalk, slideforge}.

These three difficulties link the two main technical pillars of the
field. Runtime harnesses (Section~\ref{harness-executable-environments-and-visual-feedback})
must expose appropriate representations, observations, and recovery
controls, while learning and optimization methods
(Section~\ref{optimization-learning-visual-programs-and-editing-policies})
must acquire visual--symbolic correspondences, construction priors, and
corrective behavior from data and feedback. Their interplay is
especially evident in systems trained on correction trajectories or
rendered outcomes, where training signals and deployment loops jointly
shape final performance \citep{mmrecoder, rrvf, itercad}.

\subsection{Six connected
perspectives}\label{six-connected-perspectives}

To provide a comprehensive and structured map of visual coding, we
organize the field along six connected perspectives that span formal
foundations, technical evolution, runtime harnesses, learning and
optimization, domain applications, and open frontiers. This
foundation-to-frontier progression adapts the organizational structure
of the long-horizon agent taxonomy by Dong et al.
\citep{dong2026longhorizon} to a distinct scientific object: here, the
executable representation serves as an explicit third pillar alongside
policy and runtime, and the defining challenge is coupling human intent
and visible consequences with controllable program structure. Mechanisms
such as memory, orchestration, reinforcement learning, and experience
reuse therefore enter through their concrete effects on visual artifact
construction and revision. Figure~\ref{fig:02_taxonomy} maps these six
perspectives to representative works and open questions.

\begin{surveybox}{Key Questions}
\begin{enumerate}
\renewcommand{\labelenumi}{\textbf{Q\arabic{enumi}.}}
\setlength{\itemsep}{2.5pt}
\setlength{\parskip}{0pt}
\item
  \textbf{Foundation:} What is a visual program, which authoring tasks
  does it support, and how should construction, editing, and behavior be
  distinguished?
\item
  \textbf{Evolution:} How did specialized graphics-program inference
  develop into multimodal code prediction and execution-guided authoring
  systems?
\item
  \textbf{Harness:} Which runtime components make generation,
  observation, revision, and recovery effective?
\item
  \textbf{Optimization:} How do representation choices, data,
  supervision, and outcome-based learning improve visual coding
  policies?
\item
  \textbf{Application:} How do these mechanisms specialize across
  interfaces, charts, vector graphics, geometry, temporal media, and
  documents, and how are their results assessed?
\item
  \textbf{Frontier:} Which obstacles remain in generalization,
  reliability, resource allocation, and human control?
\end{enumerate}
\end{surveybox}

This synthesis contributes a unified account of visual coding in three
respects. First, it formalizes visual construction, editing, and
interactive behavior around artifact state, permitted actions,
observations, and retained requirements, offering a common vocabulary
for tasks that share rendered outputs yet differ in underlying control.
Second, it clarifies two recurring methodological distinctions: learning
from correct final programs versus learning to act on imperfect
intermediate states, and generating verification evidence versus
deciding which candidate to accept while preserving prior requirements.
Within-study ablations and runtime comparisons show why these axes must
be analyzed jointly. Third, it maps these mechanisms to domain-specific
interfaces and evaluation benchmarks across six artifact families, then
articulates nine prospective research directions grounded in testable
interventions, explicit evidence, and transparent compute budgets.

\subsection{Scope, sources, and relation to prior
reviews}\label{scope-sources-and-relation-to-earlier-surveys}

Our core scope covers methods that generate or modify explicit code,
declarative specifications, or construction sequences that materially
produce the target visual artifact. Asset retrieval and direct raster
generation may act as components within hybrid pipelines, and we record
their role explicitly because importing a raster image or raw mesh
exposes a different editing boundary from constructing its internal
objects. General code generation and GUI operation offer informative
neighboring comparisons, entering the core scope only when the task
targets programmatic construction or modification of a visual artifact.

The curated corpus comprises 105 cited works spanning 96 core visual
coding methods and benchmarks (mapped chronologically in
Figure~\ref{fig:atlas}), foundational representations, neighboring
boundary studies, and related reviews, alongside the long-horizon agent
framework of Dong et al.~\citep{dong2026longhorizon} as organizational
inspiration. Discovery drew on the Awesome Multimodal Agentic Coding
collection together with targeted searches across venues and preprints
through 28 September 2026; our collection represents a focused narrative
synthesis rather than an exhaustive systematic database sweep.

Prior reviews have examined multimodal code intelligence, agentic
artifact creation, and language models for CAD
\citep{beyondnl2code, artifactcreation, cadsurvey}. Multimodal code
intelligence addresses the broader interplay between visual inputs and
programming; artifact-creation reviews connect representations,
policies, and runtime verification across general deliverables; and CAD
reviews delve deeply into geometric design and engineering workflows.
Our account centers specifically on the coupling between \textbf{program
structure, authoring operations, and observable evidence} across six
visual artifact families, enabling mechanism-level comparisons---for
example, between a data-bound chart and a feature-based solid---without
conflating their domain-specific evaluation metrics.

The remainder of the paper follows the six questions above.
Section~\ref{foundation-visual-programs-and-authoring-capabilities}
establishes formal definitions, authoring capabilities, and conceptual
boundaries.
Section~\ref{evolution-from-program-induction-to-visual-coding-agents}
traces the field's technical evolution alongside a chronological and
institutional literature atlas.
Sections~\ref{harness-executable-environments-and-visual-feedback} and
\ref{optimization-learning-visual-programs-and-editing-policies} analyze
runtime harness design and policy optimization in detail.
Section~\ref{application-visual-coding-across-artifact-domains} grounds
these mechanisms across six application domains and benchmark suites.
Section~\ref{frontier-generalization-reliability-efficiency-and-human-control}
develops the open research agenda, and Section~\ref{conclusion}
concludes.

\begin{figure}[p]
\centering
\begingroup
\fontspec{texgyreheros}[Extension=.otf,UprightFont=*-regular,BoldFont=*-bold,
  ItalicFont=*-italic,BoldItalicFont=*-bolditalic]
\definecolor{MapInk}{HTML}{192E45}
\definecolor{MapRule}{HTML}{D4DFE9}
\definecolor{MapLink}{HTML}{075FC0}
\definecolor{MapBlue}{HTML}{2459A4}
\definecolor{MapTeal}{HTML}{08766F}
\definecolor{MapViolet}{HTML}{67449B}
\definecolor{MapAmber}{HTML}{A54A12}
\definecolor{MapOcean}{HTML}{08647F}
\definecolor{MapRose}{HTML}{A22D58}
\hypersetup{citecolor=MapLink,linkcolor=MapInk,urlcolor=MapLink}
\newcommand{\mapwork}[2]{#1\kern1.6pt{\color{MapLink}\fontsize{6.8}{8}\selectfont\citep{#2}}}
\newcommand{\mapsep}{\kern2.8pt{\color{MapInk!55}\textperiodcentered}\kern2.8pt}

\def\mapY{.84}
\newcommand{\mapgroup}[4]{%
  \colorlet{Branch}{#1}%
  \pgfmathsetmacro{\mapY}{\mapY+.42}%
  \pgfmathsetmacro{\mapFirst}{\mapY+.5}%
  \pgfmathsetmacro{\mapMid}{\mapY+#2/2}%
  \pgfmathsetmacro{\mapEnd}{\mapY+#2}%
  \fill[Branch!9,rounded corners=3pt] (0,\mapY) rectangle (78,\mapEnd);
  \draw[Branch,line width=2pt,line cap=round] (1,{\mapY+.14}) -- (1,{\mapEnd-.14});
  \node[font=\bfseries\fontsize{8.5}{10}\selectfont,text=Branch]
    at (39.5,{\mapMid-.32}) {#3};
  \node[font=\fontsize{7.2}{9}\selectfont]
    at (39.5,{\mapMid+.43}) {\hyperref[#4]{Section~\ref*{#4}}};
  \draw[branch] (78,\mapMid) -- (88,\mapMid);
  \draw[branch,rounded corners=3pt] (98,{\mapY+.5}) -- (88,{\mapY+.5})
    -- (88,{\mapEnd-.5}) -- (98,{\mapEnd-.5});
  \draw[MapRule,line width=.45pt] (103,\mapY) -- (499,\mapY);
}
\newcommand{\maprow}[2]{%
  \pgfmathsetmacro{\mapCenter}{\mapY+.5}%
  \ifdim\mapCenter pt>\mapFirst pt
    \ifdim\mapCenter pt<\dimexpr\mapEnd pt-.5pt\relax
      \draw[branch] (88,\mapCenter) -- (98,\mapCenter);
    \fi
  \fi
  \fill[Branch] (98,\mapCenter) circle[radius=1.35pt];
  \node[anchor=west,text=Branch,font=\bfseries\fontsize{7.25}{9}\selectfont]
    at (104,\mapCenter) {#1};
  \node[anchor=west,font=\fontsize{7.45}{9}\selectfont]
    at (222,\mapCenter) {#2};
  \pgfmathsetmacro{\mapY}{\mapY+1}%
  \draw[MapRule,line width=.35pt] (103,\mapY) -- (499,\mapY);
}
\begin{tikzpicture}[x=.001995\linewidth,y=-.0259\textheight,
  every node/.style={text=MapInk,inner sep=0pt,outer sep=0pt},
  branch/.style={draw=Branch!75,line width=.75pt,line cap=round},
  heading/.style={anchor=west,font=\bfseries\fontsize{7}{8}\selectfont}]
  \node[heading] at (1,.38) {PERSPECTIVE};
  \node[heading] at (104,.38) {TOPIC};
  \node[heading] at (222,.38) {REPRESENTATIVE WORKS AND RESEARCH DIRECTIONS};
  \draw[MapInk,line width=.9pt] (0,.94) -- (499,.94);

  \mapgroup{MapBlue}{4}{Foundation}{foundation-visual-programs-and-authoring-capabilities}
  \maprow{Program representation}{\mapwork{pix2code}{pix2code}\mapsep
    \mapwork{Vega-Lite}{vegalite}\mapsep\mapwork{ShapeAssembly}{shapeassembly}\mapsep\mapwork{DeepCAD}{deepcad}}
  \maprow{Construction and editing}{\mapwork{Design2Code}{design2code}\mapsep
    \mapwork{ChartEditBench}{charteditbench}\mapsep\mapwork{DrawAI}{drawai}}
  \maprow{Behavior and observation}{\mapwork{WebVIA}{webvia}\mapsep
    \mapwork{Animation2Code}{animation2code}\mapsep\mapwork{GameCraft}{gamecraft}}
  \maprow{Evaluation resources}{\mapwork{Omni-I2C}{omnii2c}\mapsep
    \mapwork{ArtifactsBench}{artifactsbench}\mapsep
    \href{https://arena.ai/leaderboard/code/webdev}{\textcolor{MapLink}{Code Arena / WebDev\,{\fontsize{8}{9}\selectfont\(\nearrow\)}}}}

  \mapgroup{MapTeal}{3}{Evolution}{evolution-from-program-induction-to-visual-coding-agents}
  \maprow{Program inference}{\mapwork{Graphics Programs}{graphicsprograms}\mapsep
    \mapwork{DreamCoder}{dreamcoder}\mapsep\mapwork{DiffVG}{diffvg}}
  \maprow{Multimodal translation}{\mapwork{StarVector}{starvector}\mapsep
    \mapwork{DeTikZify}{detikzify}\mapsep\mapwork{VisCodex}{viscodex}\mapsep\mapwork{VisCoder2}{viscoder2}}
  \maprow{Execution-guided authoring}{\mapwork{MatPlotAgent}{matplotagent}\mapsep
    \mapwork{BlenderAlchemy}{blenderalchemy}\mapsep\mapwork{CAD-Assistant}{cadassistant}}

  \mapgroup{MapViolet}{6}{Harness}{harness-executable-environments-and-visual-feedback}
  \maprow{Workflows and search}{\mapwork{DeTikZify}{detikzify}\mapsep
    \mapwork{BlenderAlchemy}{blenderalchemy}\mapsep\mapwork{Thinking in Blender}{thinkingblender}}
  \maprow{Context and state}{\mapwork{ChartEditBench}{charteditbench}\mapsep
    \mapwork{VIGA}{inversegraphics}\mapsep\mapwork{ManimAgent}{manimagent}}
  \maprow{Tools and interfaces}{\mapwork{CAD-Assistant}{cadassistant}\mapsep
    \mapwork{aDSL}{adsl}\mapsep\mapwork{SeaSlides}{seaslides}\mapsep\mapwork{SLIDEFORGE}{slideforge}}
  \maprow{Orchestration}{\mapwork{METAL}{metal}\mapsep
    \mapwork{LL3M}{ll3m}\mapsep\mapwork{ArtiCAD}{articad}\mapsep\mapwork{Procedura}{procedura}}
  \maprow{Gates and recovery}{\mapwork{RILA}{rila}\mapsep
    \mapwork{CADSmith}{cadsmith}\mapsep\mapwork{Procedura}{procedura}\mapsep\mapwork{ArtiCAD}{articad}}
  \maprow{Verification and stopping}{\mapwork{CADTests}{cadtests}\mapsep
    \mapwork{IterCAD}{itercad}\mapsep\mapwork{TikZ Verification}{tikzverification}}

  \mapgroup{MapAmber}{7}{Optimization}{optimization-learning-visual-programs-and-editing-policies}
  \maprow{Models and representations}{\mapwork{pix2code}{pix2code}\mapsep
    \mapwork{StarVector}{starvector}\mapsep\mapwork{DeepCAD}{deepcad}\mapsep\mapwork{DeTikZify}{detikzify}}
  \maprow{Executable data}{\mapwork{Infinigen}{infinigen}\mapsep
    \mapwork{VisCoder2}{viscoder2}\mapsep\mapwork{WebVIA}{webvia}\mapsep\mapwork{IterCAD}{itercad}}
  \maprow{Alignment and mixtures}{\mapwork{VisCodex}{viscodex}\mapsep
    \mapwork{StarVector}{starvector}\mapsep\mapwork{DeTikZify}{detikzify}}
  \maprow{Supervised correction}{\mapwork{MM-ReCoder}{mmrecoder}\mapsep
    \mapwork{IterCAD}{itercad}\mapsep\mapwork{DesignAsCode}{designascode}}
  \maprow{Preference and reward}{\mapwork{RRVF}{rrvf}\mapsep
    \mapwork{UI2Code\raisebox{2.5pt}{\fontsize{5.2}{6}\selectfont N}}{ui2coden}\mapsep\mapwork{RefineSVG}{refinesvg}\mapsep\mapwork{OmniDiagram}{omnidiagram}}
  \maprow{Reusable abstractions}{\mapwork{DreamCoder}{dreamcoder}\mapsep
    \mapwork{SceneCraft}{scenecraft}\mapsep\mapwork{SciVisAgentSkills}{scivisskills}}
  \maprow{Experience and adaptation}{\mapwork{ManimAgent}{manimagent}\mapsep
    \mapwork{FailureMem}{failuremem}\mapsep\mapwork{ViCo}{vico}}

  \mapgroup{MapOcean}{6}{Application}{application-visual-coding-across-artifact-domains}
  \maprow{Web interfaces}{\mapwork{DesignCoder}{designcoder}\mapsep
    \mapwork{WebGen-Agent}{webgenagent}\mapsep\mapwork{InteractWeb}{interactweb}\mapsep\mapwork{FronTalk}{frontalk}}
  \maprow{Scientific visualization}{\mapwork{LIDA}{lida}\mapsep
    \mapwork{PlotGen}{plotgen}\mapsep\mapwork{ChartIR}{iterchart}\mapsep\mapwork{SciVisAgentBench}{scivisbench}}
  \maprow{SVG and diagrams}{\mapwork{VectorGym}{vectorgym}\mapsep
    \mapwork{DrawAI}{drawai}\mapsep\mapwork{IntroSVG}{introsvg}\mapsep\mapwork{LiveFigure}{livefigure}}
  \maprow{CAD and procedural scenes}{\mapwork{Son et al.}{feacad}\mapsep
    \mapwork{SceneCraft}{scenecraft}\mapsep\mapwork{CityX}{cityx}\mapsep\mapwork{SceneAssistant}{sceneassistant}}
  \maprow{Animation and games}{\mapwork{OmniManim}{omnimanim}\mapsep
    \mapwork{ManimTrainer}{manimtrain}\mapsep\mapwork{OpenGame}{opengame}\mapsep\mapwork{GameDevBench}{gamedevbench}}
  \maprow{Documents and design}{\mapwork{Paper2Poster}{paper2poster}\mapsep
    \mapwork{PPTArena}{pptarena}\mapsep\mapwork{PosterMELD}{postermeld}\mapsep\mapwork{SeaSlides}{seaslides}}

  \mapgroup{MapRose}{4}{Frontier}{frontier-generalization-reliability-efficiency-and-human-control}
  \maprow{Generalization}{Transfer across representations\mapsep Adaptation to real failures}
  \maprow{Reliability}{Active observation\mapsep Preservation\mapsep Calibrated verification}
  \maprow{Efficiency}{Adaptive computation\mapsep Experience consolidation}
  \maprow{Human control}{Editable controls\mapsep Clarification of user intent}
\end{tikzpicture}%
\endgroup
\caption{\textbf{A taxonomy of visual coding across six perspectives.}
The first five groups connect topics to representative works, while the
final group highlights open research frontiers. Section labels jump to
the corresponding discussions and citation numbers link to the
bibliography. The six-perspective organization adapts Dong et al.
\citep{dong2026longhorizon}.}\label{fig:02_taxonomy}
\end{figure}

\section{Foundation: Visual Programs and Authoring
Capabilities}\label{foundation-visual-programs-and-authoring-capabilities}

The system view in Section~\ref{introduction} contains three objects that should be
distinguished before comparing methods: a task specification, an
executable artifact, and the procedure that constructs or edits it. This
section defines those objects, relates them to three authoring
capabilities, and identifies what evidence each capability requires. The
formalization is a vocabulary for the survey, rather than a claim that
every reviewed system implements the same architecture.

\subsection{Definitions and system
components}\label{definitions-and-system-components}

\subsubsection{Visual programs and execution
environments}\label{visual-programs-and-execution-environments}

\begin{surveybox}{Definition 1. Visual program}
A visual program is an explicit
symbolic specification or construction procedure whose interpretation
materially produces the visual artifact or observable state required by
the task. Its executable meaning is defined relative to an environment
that supplies assets, libraries, rendering behavior, and, where
relevant, an interaction model.
\end{surveybox}

Let \(p\) denote the program, \(a\) its assets and data, and \(e\) the
execution environment. Execution produces an artifact state \(s\) and an
observation under a chosen observation operator \(\mathcal O\):

\[s=\mathcal E(p,a;e), \qquad o=\mathcal O(s;\eta).\]

The observation configuration \(\eta\) includes a camera, viewport,
frame time, interaction prefix, or measurement query. A screenshot is
one choice of \(\mathcal O\); a geometric cross-section, a DOM query, or
a replayed event trace is another. A program can execute correctly while
the chosen observation exposes only a small part of its behavior. For
that reason, we keep the artifact state and its observation separate
throughout the survey.

The word \emph{program} includes more than general-purpose source code.
SVG describes drawing objects, Vega-Lite specifies data encodings, a CAD
sequence constructs geometric features, and a scene language names
objects and relations. These forms offer different abstractions, but all
give an interpreter enough structure to produce an artifact. Their
common scientific interest is the correspondence between symbolic
decisions and visible or measurable consequences
\citep{vegalite, deepcad, shapeassembly, starvector}.
Table~\ref{tab:representations} compares the editable units and
dependencies that determine how each representation can be revised.

\begin{table}[t]
\centering
\caption{\textbf{Representation families and their editing implications.} The
rows describe common interfaces, not capabilities guaranteed by every
file in a format. Representative foundations include Vega-Lite,
ShapeAssembly, DeepCAD, and domain-specific authoring systems
\citep{vegalite, shapeassembly, deepcad, seaslides, slideforge}.}\label{tab:representations}
\footnotesize
\setlength{\tabcolsep}{4pt}
\begin{tabular}{@{}
  >{\raggedright\arraybackslash}p{(\linewidth - 6\tabcolsep) * \real{0.2500}}
  >{\raggedright\arraybackslash}p{(\linewidth - 6\tabcolsep) * \real{0.2500}}
  >{\raggedright\arraybackslash}p{(\linewidth - 6\tabcolsep) * \real{0.2500}}
  >{\raggedright\arraybackslash}p{(\linewidth - 6\tabcolsep) * \real{0.2500}}@{}}
\toprule\noalign{}
\textbf{Representation family} & \textbf{Typical controllable unit} & \textbf{Dependencies exposed to the author} & \textbf{Consequence for revision} \\
\midrule\noalign{}

HTML/CSS/JavaScript & DOM node, style rule, component, event handler &
Layout inheritance, shared styles, event state & A local visual change
can affect several descendants or routes. \\
Plotting code and visualization grammars & Data transform, encoding,
mark, axis & Data-to-mark mappings and shared scales & A data edit
should propagate through the encoding rather than through manual pixel
changes. \\
SVG and TikZ & Primitive, path, group, text object, relation &
Coordinates, transforms, paths, graph topology & Native structure can
support targeted changes, but object semantics may still need
recovery. \\
CAD construction programs & Sketch, constraint, feature, assembly
relation & Feature history and geometric constraints & Later geometry
depends on earlier construction decisions and kernel behavior. \\
Procedural scene programs & Asset, object transform, material, relation
& Scene graph, procedural generators, attachment frames & Composition
and object generation expose distinct scopes of control. \\
Animation and game programs & Timeline event, state, transition,
controller & Temporal ordering, event dependencies, simulation state &
Correctness must be inspected over a trajectory. \\
Document and slide models & Text box, native shape, group, layout
component & Reading order, alignment, theme and content hierarchy & A
visual object should remain accessible through the intended editing
interface. \\
\bottomrule\noalign{}
\end{tabular}
\end{table}

\subsubsection{Tasks and constraints}\label{tasks-and-constraints}

\begin{surveybox}{Definition 2. Visual authoring task}
A visual authoring task
specifies a desired artifact or change, the information available to the
authoring system, the permitted actions, and the requirements used to
assess the result.
\end{surveybox}

We write a task as

\[q=(u,v,d,p_0,K,\mathcal A,B),\]

where \(u\) is a language instruction, \(v\) the visual references,
\(d\) supplied data or assets, \(p_0\) an optional starting program,
\(K\) the retained requirements, \(\mathcal A\) the available action
interface, and \(B\) the resource budget. Missing fields are meaningful.
Without a starting program, reconstruction must infer a construction.
With a starting program, the editor may preserve existing objects and
dependencies. With supplied chart data, numerical recovery can be
checked against a known source; without it, the same visual task
contains an additional inference problem.

This formulation makes input access a design dimension. A
source-conditioned editor and an image-only reconstructor may produce
similar outputs while solving different problems. VisEditBench, for
example, separates feedback-guided code repair from reference-guided
restyling, whereas ChartMimic distinguishes direct chart reconstruction
from customized reconstruction \citep{viseditbench, chartmimic}. The
meaningful comparison preserves these information conditions or states
exactly which additional information was supplied.

\subsubsection{Policies and runtime
support}\label{policies-and-runtime-support}

\begin{surveybox}{Definition 3. Visual coding system}
A visual coding system
couples a generation or editing policy with an executable representation
and a runtime that manages actions, observations, and artifact state.
\end{surveybox}

At step \(t\), a policy selects an action from its available context:

\[a_t \sim \pi_\theta(\cdot\mid q,x_t), \qquad
x_{t+1}=T_{\mathcal H}(x_t,a_t).\]

Here \(x_t\) is the authoring state: it retains the program, assets,
environment, active requirements, observations, and useful history,
including pending source changes that have not yet been executed. The
symbol \(\mathcal H\) denotes the runtime. When execution and
observation are requested, they produce \(s_t\) and \(o_t\) from the
corresponding version of this state. An action may create code, edit an
object, execute a candidate, request an observation, or stop. The
transition function includes interpreter behavior, tool effects, and
recovery policy. A direct generator uses a short trajectory with few
decisions; an agent may interleave construction, execution, and
observation many times. Section~\ref{harness-executable-environments-and-visual-feedback} expands the retained runtime state,
while Section~\ref{optimization-learning-visual-programs-and-editing-policies} abbreviates the execution--observation composition when
defining learning objectives.

The distinction between \(\theta\) and \(\mathcal H\) is useful for
attribution. Updating weights changes the policy. Adding a renderer, a
geometric measurement, or a checkpoint changes the runtime. Choosing a
new DSL changes the action space and often the policy's learning problem
as well. Joint agent-program design, semantic slide interfaces, and
named assembly relations make these couplings explicit
\citep{adsl, seaslides, procedura}. Thus the interface is a substantive
part of a method, not just an implementation wrapper around an otherwise
fixed model.

\subsection{Three authoring
capabilities}\label{three-authoring-capabilities}

\begin{figure}[t]
\centering
\pandocbounded{\includegraphics[width=\linewidth]{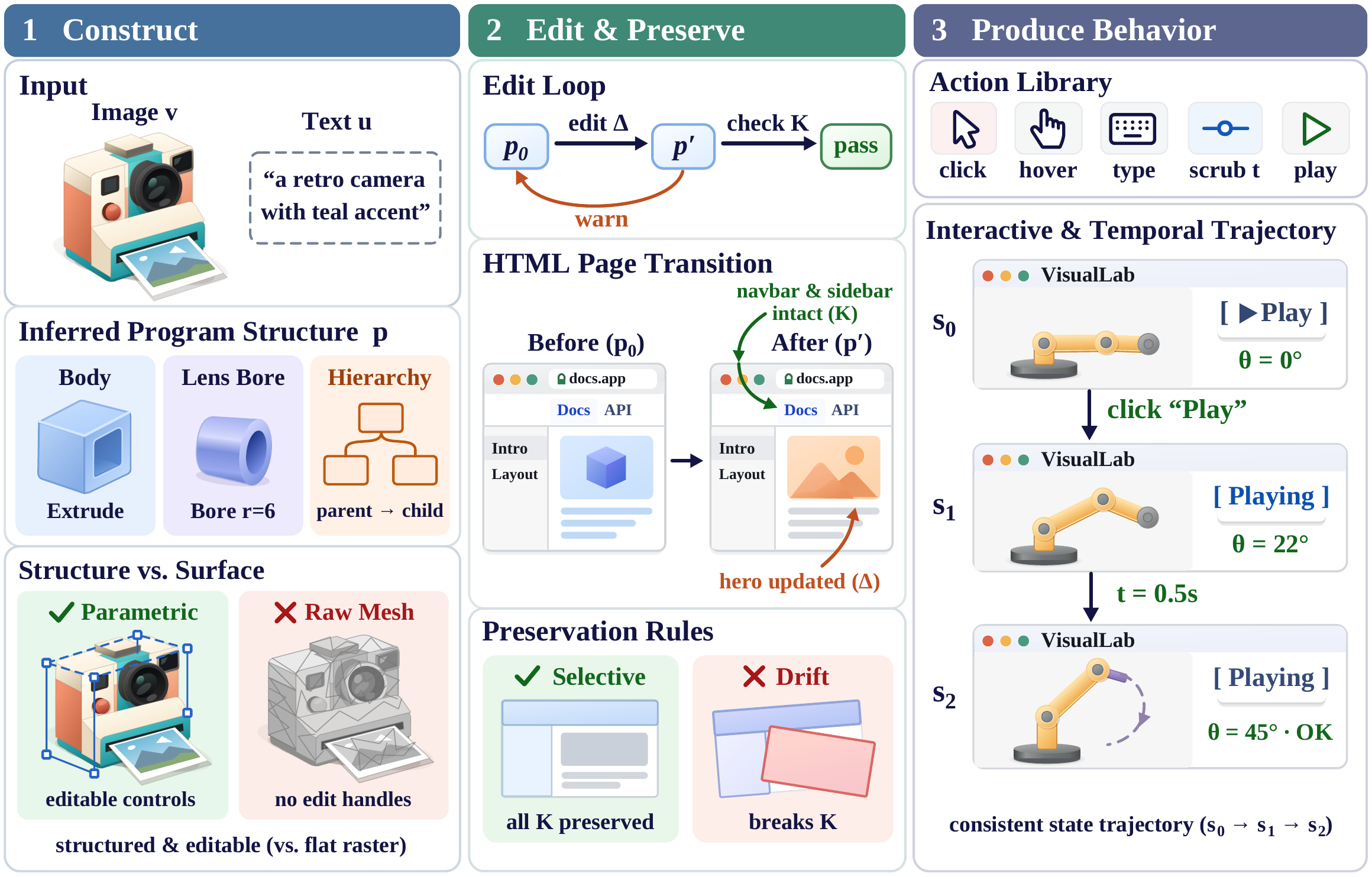}}
\caption{\textbf{Three complementary visual-authoring capabilities:} constructing
an executable artifact, editing a requested property while preserving
other requirements, and producing behavior across actions or time. The
panels are conceptual examples, not a universal difficulty hierarchy.
Reconstruction, native editing, and interaction-aware generation
instantiate different obligations
\citep{pix2code, starvector, charteditbench, slideforge, webvia, animation2code}.}\label{fig:03_capabilities}
\end{figure}

Figure~\ref{fig:03_capabilities} organizes tasks by the obligation placed on the resulting
artifact. The three profiles often occur together, but they are not a
universal difficulty ladder. A small interactive widget may be easier to
construct than a complex static CAD model; a strict local edit can be
harder than regenerating a simple page. Difficulty depends on the
specification, representation, available evidence, and budget.

\subsubsection{Construction: recover a useful executable
explanation}\label{construction-recover-a-useful-executable-explanation}

Construction produces a visual program from a description, reference, or
data. Screenshot-to-code systems recover interface structure,
chart-to-code systems infer encodings and plotting instructions, and
image-to-SVG systems identify vector constructions. Examples include
pix2code, Design2Code, ChartMimic, and StarVector
\citep{pix2code, design2code, chartmimic, starvector}. The immediate
requirement is that execution produces a suitable artifact. The harder
requirement is that the construction captures useful relationships
rather than only a close surface appearance.

Classical graphics-program inference illustrates this distinction
particularly clearly. Recovering drawing primitives describes the image
at one level; recovering loops and variable bindings explains regularity
in its construction \citep{graphicsprograms}. In three dimensions,
ShapeAssembly similarly exposes attachments and hierarchical part
structure, while DeepCAD represents a sequence of construction commands
\citep{shapeassembly, deepcad}. These abstractions constrain the
solution space and determine which later changes can be expressed
economically.

Construction also includes open-ended generation. A requested scientific
plot or scene need not have a unique target image. In such cases the
system must satisfy a semantic specification, such as displaying a
relation in the data or placing objects under spatial constraints. A
reference-image metric alone cannot define success when several layouts
or visual styles would be valid. The task must instead identify which
properties are fixed and which are design choices.

\subsubsection{Editing: change one property while retaining
others}\label{editing-change-one-property-while-retaining-others}

Editing begins from an existing state and a requested change. Its
central challenge is selectivity: the new artifact should satisfy the
new instruction while retaining relevant properties of the previous
state. ChartEditBench exposes this issue through multi-turn continuation
from model-produced states, MT-Web2Code distinguishes regional
reconstruction from localized modification, and SLIDEFORGE studies
controlled operations on native slide objects
\citep{charteditbench, mtweb2code, slideforge}.

We express an editing contract as \((\Delta,K,\mathcal A,B)\), where
\(\Delta\) describes the intended change, \(K\) contains retained
requirements, and the action interface and budget are fixed. Let \(p'\)
be the program returned by a policy/runtime rollout beginning from \(p\)
under interface \(\mathcal A\) and budget \(B\). A strict success event
is

\[\begin{aligned}
\operatorname{Success}(p,p',\Delta,K)
&=\operatorname{Valid}(p')\\
&\quad\land\operatorname{Change}(p,p',\Delta)\\
&\quad\land\bigwedge_{k\in K}\operatorname{Retain}_k(p,p').
\end{aligned}\]

The notation does not require all judgments to be binary in practice.
Perceptual similarity and subjective quality can be reported as graded
outcomes. It does require the evaluation to identify the obligations
separately before aggregating them. A high appearance score should not
silently compensate for an incorrect data transformation when numerical
correctness is a hard requirement.

Consider a bar chart with three categories and values \([2,4,6]\). A
bitmap, three independent rectangles, and a data-bound plotting program
can initially show the same picture. Requesting values \([3,6,9]\) under
a fixed scale exposes the difference. The data-bound program can update
its source values and rerender; independent rectangles require a correct
mapping from values to heights; the bitmap lacks an internal bar object
unless an external editor reconstructs it. The example is analytical
rather than a benchmark result. Its purpose is to show why editability
must be stated relative to the operation and editing interface.

Even native structure is not sufficient by itself. Text may be converted
to outlines; several semantically related objects may be unrelated
primitives; a global style change may require editing many duplicated
values. Useful editability combines accessible units with appropriate
relationships and an editor able to use them. DrawAI and editable
document systems make these structural questions visible alongside image
fidelity \citep{drawai, livefigure, editabledesign}.

\subsubsection{Behavior: construct and maintain state
transitions}\label{behavior-construct-and-maintain-state-transitions}

Interactive and temporal artifacts add a requirement over multiple
states. A webpage must respond to actions, an animation must preserve
temporal relations, and a game must support playable behavior. The
relevant object is a trajectory

\[s_0 \xrightarrow{a_0} s_1 \xrightarrow{a_1}\cdots\xrightarrow{a_{T-1}}s_T,\]

observed through screenshots, event records, numerical state, or replay.
A single frame can establish layout at one instant but cannot show
whether a button submits the intended data or whether a later animation
event preserves an invariant.

WebVIA and RILA use interaction as a source of construction and
verification evidence \citep{webvia, rila}. Animation2Code assesses
visual and temporal correspondence in video-to-code reconstruction
\citep{animation2code}. GameCraft-Bench and InteractScience bring
execution into real game engines or scientific demonstrations, where
actions have domain-specific consequences
\citep{gamecraft, interactscience}. These settings place observation
policy alongside code generation: the system must decide which action or
time point would reveal whether the implementation is correct.

\subsection{Visual coding and neighboring
concepts}\label{visual-coding-and-neighboring-concepts}

\begin{figure}[t]
\centering
{\setlength{\fboxsep}{0pt}%
\colorbox[HTML]{4691C9}{\makebox[\linewidth]{%
\rule[-5bp]{0pt}{19bp}\color{white}\sffamily\bfseries\fontsize{12}{14}\selectfont
Visual Coding --- Programs Create and Modify Editable Visual Artifacts}}\par}
\nointerlineskip
\includegraphics[width=\linewidth,trim=0 0 0 59bp,clip]{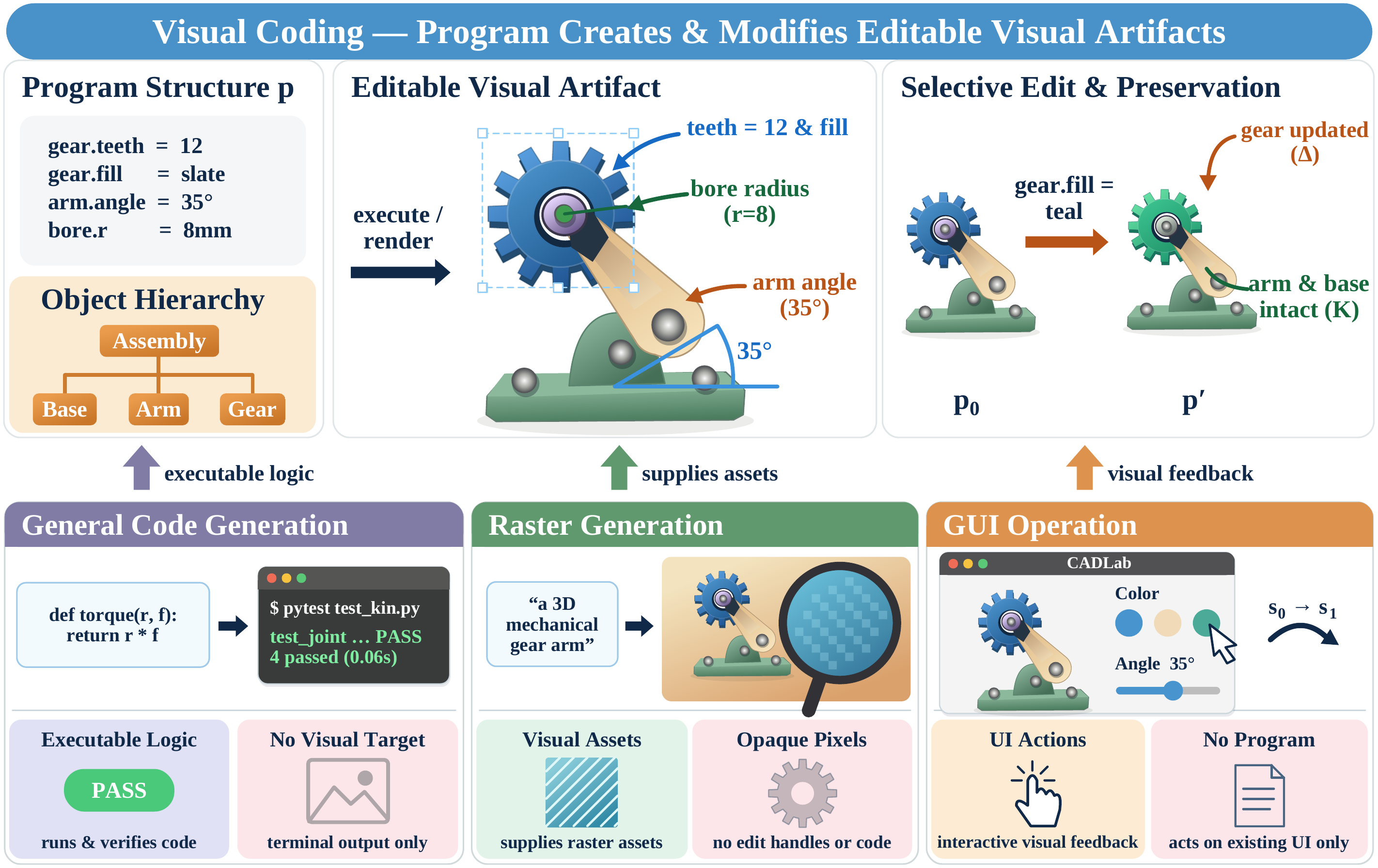}
\caption{\textbf{Visual coding and neighboring tasks.} Raster generation may
supply assets; general code generation supplies executable behavior; GUI
operation may provide visual observations and actions. Visual coding
specifically requires a program or structured construction that
materially creates or modifies the task-defining visual artifact. The
gear-arm assembly illustrates parameter changes. The angle and dimensions
are schematic and are not drawn to scale. Adjacent
interface- and world-reasoning studies help locate these boundaries
\citep{programmingpixels, visculpt, codeasworlds, tycho}.}\label{fig:05_boundaries}
\end{figure}

Figure~\ref{fig:05_boundaries} separates three neighboring activities that share models or
tools with visual coding but pose different scientific questions.

\subsubsection{Visual coding and direct raster
generation}\label{visual-coding-and-direct-raster-generation}

Direct raster generation optimizes an image representation. Visual
coding constructs a program whose execution produces an artifact. The
overlap is substantial in hybrid design: generated images can serve as
textures, illustrations, or backgrounds inside an editable page.
DesignAsCode and Editable Visual Design illustrate the use of
programmatic composition around visual assets
\citep{designascode, editabledesign}. The relevant boundary is internal
control. An imported illustration can be moved, cropped, or resized as a
layer, while its painted objects may remain inaccessible to a native
object editor. A useful system should expose that distinction to
downstream editing and evaluation.

\subsubsection{Visual coding and general code
generation}\label{visual-coding-and-general-code-generation}

Both activities generate executable instructions, use code models, and
benefit from testing. In visual coding, however, the visual artifact and
its perceptual, geometric, or interactive properties are central to the
specification. Code can compile and pass a narrow unit test while
producing an unsuitable layout or an incorrect picture. Conversely, a
visually close output can hide wrong data or behavior. The distinctive
methodological need is to connect source-level decisions to observations
of the generated artifact. This focus is narrower than all multimodal
programming tasks and more specific than code produced by a model with
vision capability \citep{beyondnl2code, viscodex}.

\subsubsection{Visual coding and GUI
operation}\label{visual-coding-and-gui-operation}

GUI agents act through visible interfaces. They may create or edit
visual content, but operating an application does not necessarily yield
an explicit generated program. Programming with Pixels is a useful
comparison of software-engineering interfaces, and ViSculpt studies
visual geometry editing through a GUI
\citep{programmingpixels, visculpt}. Their relevance lies in observation
and action design. We treat them as adjacent evidence when a task lacks
the explicit construction representation required by the core
definition. This keeps the survey open to shared mechanisms while
preserving a clear object of study.

The foundation established here will recur throughout the paper. A
method chooses a representation and action interface; a task supplies
information and obligations; a runtime reveals selected consequences;
and a learning process shapes the policy that acts within those
conditions. Section~\ref{evolution-from-program-induction-to-visual-coding-agents} now follows how these components became available
and how their roles changed across the development of visual coding.

\section{Evolution: From Program Induction to Visual Coding
Agents}\label{evolution-from-program-induction-to-visual-coding-agents}

Visual code generation and editing has developed through three
accumulating technical routes: specialized program inference, multimodal
translation, and execution-guided authoring. Each changes where the
system obtains its construction knowledge and how it controls the
resulting artifact. Specialized systems encode that knowledge in a
restricted language, a search procedure, or a learned distribution over
programs. Multimodal models connect visual observations and instructions
to code using learned representations and programming knowledge.
Authoring agents extend prediction into a process that inspects
execution, maintains an artifact, and chooses subsequent modifications.

\begin{figure}[t]
\centering
\makebox[\linewidth][c]{\includegraphics[width=1.10\linewidth,trim=38pt 28pt 38pt 20pt,clip]{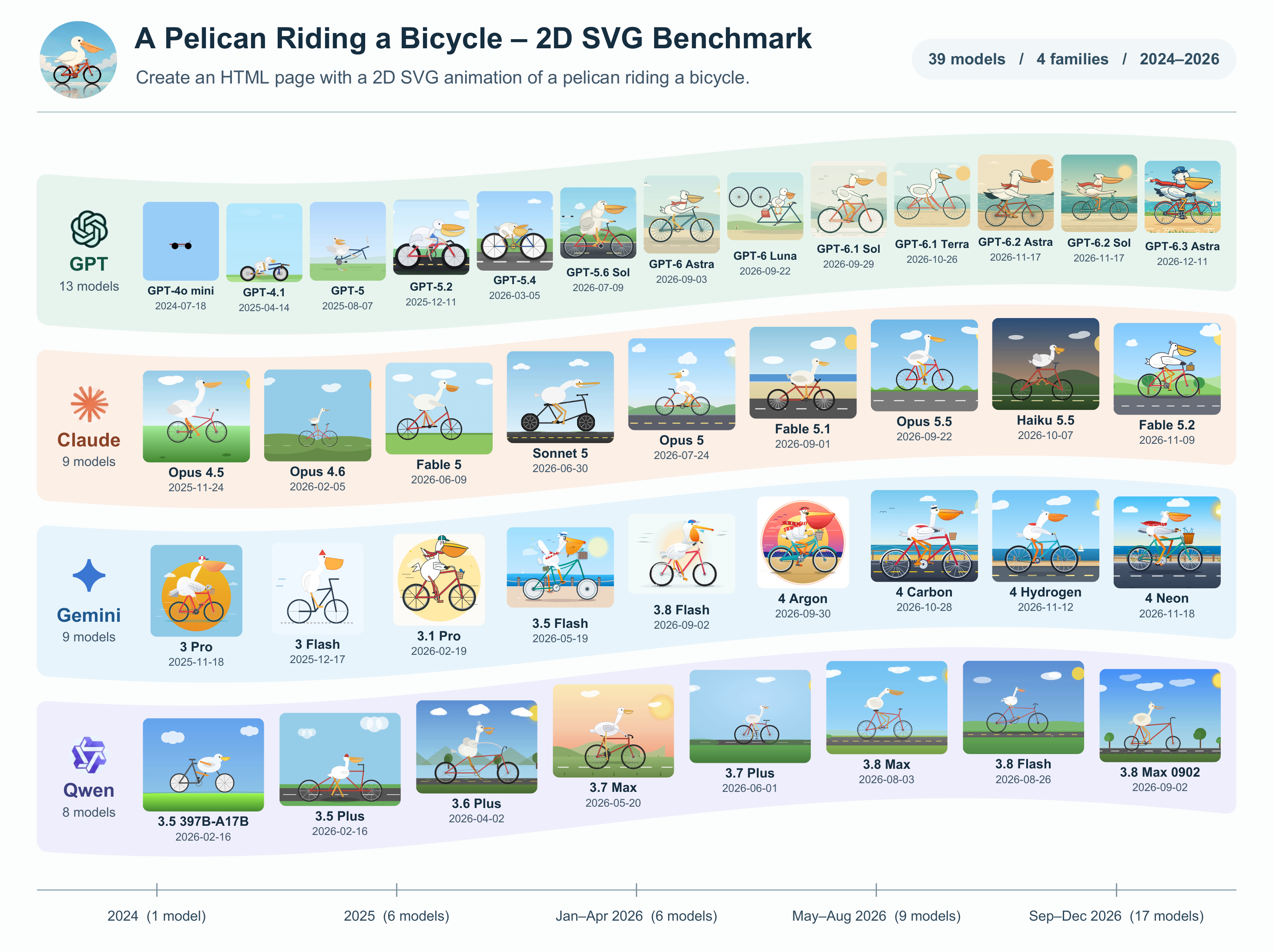}}
\caption{\textbf{Evolution of SVG visual coding across four model
families on a shared animation prompt (``a pelican riding a bicycle'').}
Each panel shows a frame from a 2D SVG animation embedded in HTML and
generated by one of 39 models. From top to bottom, the rows show GPT (13),
Claude (9), Gemini (9), and Qwen (8). Within each row, models are ordered
by release date from left to right.}
\label{fig:pelican_timeline}
\end{figure}

These routes overlap in both time and mechanism. pix2code already
translates images into tokens, DiffVG obtains corrective signals through
rendering, and DeTikZify combines multimodal generation with program
search \citep{pix2code, diffvg, detikzify}. The organization below
describes technical continuities rather than claiming that one route
replaced another or that every conceptual connection reflects direct
historical influence. The main progression concerns three coupled
questions: what representation carries the design, what mechanism
chooses its changes, and what evidence informs those choices.
Table~\ref{tab:routes} compares the characteristic control structures of
these routes. As a concrete illustration of rapid progress in direct
visual coding, Figure~\ref{fig:pelican_timeline} compares four frontier
model families on a shared 2D SVG animation prompt (``a pelican riding a
bicycle''): whereas weaker generations misplace wheels relative to the
frame (for example, GPT-6 Luna places both wheels above the frame),
stronger generations align the frame, fork, and hubs coherently (such as
GPT-6.1 Sol), while verifying whether the feet follow the pedals still
requires observing motion across a full cycle.

\subsection{Specialized program inference: recovering structure and
learning construction
languages}\label{specialized-program-inference-recovering-structure-and-learning-construction-languages}

\subsubsection{From visible primitives to reusable
programs}\label{from-visible-primitives-to-reusable-programs}

The specialized route makes the construction language part of the
solution. In \emph{Learning to Infer Graphics Programs from Hand-Drawn
Images}, a convolutional network proposes drawing primitives, which
become a specification for a separate program-synthesis component
\citep{graphicsprograms}. The synthesis stage recovers constructs such
as variable bindings, loops, and simple conditionals. This division
distinguishes recognizing the objects in a drawing from explaining the
regularities among them. Detecting repeated circles supplies a list of
elements; recovering a loop explains their arrangement and provides a
means to extend it.

The representation therefore changes the available operations. A drawing
encoded as independent primitives can be adjusted element by element,
whereas a program expressing repetition or shared variables can change
an entire family coherently. The cited system uses recovered programs
for correcting perceptual errors, comparing high-level drawing
structure, and extrapolating drawings \citep{graphicsprograms}. Its
contribution is not simply converting pixels into another file format.
It recovers an executable explanation whose organization supports
operations that are difficult to express over pixels alone.

pix2code takes a different path through a restricted output space. It
combines convolutional visual encoding with recurrent language modeling
to generate a lightweight GUI domain-specific language, then compiles
that sequence into the target platform language \citep{pix2code}. The
DSL represents layout, graphical components, and their relationships;
the paper's formulation excludes the actual textual values of labels.
Compared with explicit primitive detection followed by symbolic
synthesis, more of the visual-to-program mapping is learned jointly. The
compiler still supplies domain knowledge that the neural predictor does
not have to rediscover. This makes pix2code both a specialized
program-generation system and a precursor to broader multimodal code
translation.

\subsubsection{Learning the language and its generative
prior}\label{learning-the-language-and-its-generative-prior}

DreamCoder moves part of the design effort from choosing a fixed
language to learning reusable abstractions \citep{dreamcoder}. It
couples recognition-guided program search with library learning:
discovered abstractions shorten solutions and change the language
available to subsequent search. Its drawing and scene-building
applications connect this general program-learning framework to visual
construction. Section~\ref{optimization-learning-visual-programs-and-editing-policies} develops the learning cycle and its transfer of
search experience into reusable knowledge.

This introduces a distinction that remains relevant to visual agents:
learning which program to propose and learning which operations should
be available are different problems. A model can become more fluent in a
fixed API, or its environment can acquire reusable procedures that
change the effective action space. DreamCoder couples abstraction
discovery to program search and recognition-model learning. Later
external skill libraries share the ambition of reuse, but need not
implement that same learning mechanism. The continuity lies in making
successful construction structure available to future tasks.

ShapeAssembly places stronger geometric assumptions directly in its
language \citep{shapeassembly}. Programs declare cuboid part proxies and
attach them into hierarchical structures, with macros for relationships
such as symmetry. Position and orientation arise through attachment
operations rather than independent placement commands. A hierarchical
sequence variational autoencoder learns to generate these programs, and
continuous parameters describe families of related shapes. The resulting
control is relational: changing an attachment or a part parameter
modifies the assembly through its construction semantics. Because the
primitives are part proxies, this representation concentrates on shape
structure rather than encoding every detail of a final surface.

DeepCAD instead represents shapes through sequences of CAD operations
and learns a Transformer-based autoencoder over command types,
parameters, and order \citep{deepcad}. Its target is a construction
sequence rather than a boundary representation or polygon mesh. This
preserves a different kind of structure from ShapeAssembly: a sequence
of modeling operations records how a solid is built, while an assembly
language records how component proxies connect. Both offer interpretable
control, but at different levels. Their comparison shows that ``program
representation'' is not a single design choice; it determines whether
subsequent edits operate on geometric features, component relations, or
higher-level repetition.

\subsubsection{Rendering as an optimization
interface}\label{rendering-as-an-optimization-interface}

DiffVG adds a complementary mechanism by making vector rasterization
differentiable after pixel prefiltering \citep{diffvg}. Raster losses
can then guide optimization of vector parameters, supporting
applications such as fitting curves to images and editing vector content
through image-space objectives. Here execution supplies a gradient
rather than a textual error or semantic critique. The program remains an
explicit vector construction, while continuous optimization adjusts its
parameters according to rendered consequences.

Together, these systems establish several enduring ingredients:
restricted executable languages, neural proposals, symbolic search,
reusable abstractions, construction-aware generative priors, and
feedback through rendering. Their strengths arise from specifying where
structure resides and how it can be manipulated. A gradient on a curve
parameter, a search over loops, and a learned CAD-command sequence solve
different parts of the inference problem. Broader models can reuse these
ideas, but expanding the vocabulary alone does not eliminate the need
for meaningful construction units.

\subsection{Multimodal translation: connecting visual semantics with
programming
knowledge}\label{multimodal-translation-connecting-visual-semantics-with-programming-knowledge}

\subsubsection{From task-specific encoders to visual coding
models}\label{from-task-specific-encoders-to-visual-coding-models}

The multimodal route expands the relationship between visual
understanding and code generation. Instead of learning only the
vocabulary of a compact task-specific DSL, a model can combine visual
representations with a language model's knowledge of code and
instructions. The output remains governed by an executable format, but
the learned mapping can exploit richer semantic associations: a chart
title is text with a communicative role, a diagram contains related
objects, and an interface combines layout with conventional components.
This shifts more construction knowledge into the model while retaining
the interpreter as the final arbiter of what the code does.

StarVector illustrates this transition within SVG \citep{starvector}.
Its image encoder produces visual tokens, and a Transformer language
model connects visual features or text instructions to SVG sequences.
The model uses SVG primitives such as ellipses, polygons, and text
rather than treating every image as a collection of path curves. In
comparison with curve-parameter optimization, it can choose a symbolic
primitive based on the depicted content. In comparison with a small
handwritten DSL, it works within a broadly used graphics format. These
differences concern both prediction and control: the chosen primitive
determines which attributes and operations the resulting artifact
exposes.

The contrast with DiffVG is particularly informative. DiffVG makes the
renderer usable for optimization from image-space objectives; StarVector
learns to select and emit SVG code from visual or textual inputs
\citep{diffvg, starvector}. One supplies a numerical correction
mechanism, the other a learned construction prior. Their roles are
complementary in the design space: a semantically appropriate primitive
can still require geometric adjustment, while optimizing a poor
primitive choice may preserve the wrong decomposition. Multimodal
translation broadens the space of plausible constructions without making
the relation between structure and appearance disappear.

\subsubsection{Combining vision and coding
competence}\label{combining-vision-and-coding-competence}

VisCodex approaches the problem through model composition
\citep{viscodex}. Task-vector-based merging integrates coding-model
capability into a vision-language backbone, followed by training on a
mixture of visual and general coding tasks. The mechanism differs from
designing a new visual DSL: it combines visual comprehension and
programming competence within a common model, with HTML and chart
construction among its applications. Section~\ref{optimization-learning-visual-programs-and-editing-policies} examines the parameter
transfer and training mixture.

VisCoder2 broadens executable visualization coding across programming
languages and incorporates multi-turn correction dialogues into training
\citep{viscoder2}. General Code-Feedback dialogues supply
execution-feedback and revision supervision; these are mixed with
single-turn visualization and coding samples. The visualization samples
undergo runtime validation, while the general dialogues teach repair
from runtime signals rather than supplying visualization-specific
correction supervision. This combination connects code translation to
iterative authoring through learned repair behavior: execution shapes
both the reliability of generation examples and the revisions
demonstrated during training. Section~\ref{optimization-learning-visual-programs-and-editing-policies} distinguishes these supervision
sources and their roles.

The evidential role of a render consequently varies across models. It
can be paired with code to teach a visual-to-symbolic mapping, used to
reject malformed training samples, or returned after a candidate is
generated. These uses should be distinguished because they teach or
support different decisions. Image--code supervision associates an
observation with a construction; executable filtering improves the
reliability of examples; correction dialogues expose transitions from a
faulty construction to a revised one. Their combination begins to model
an authoring process rather than only its final output.

\subsubsection{Translation and search can
coexist}\label{translation-and-search-can-coexist}

DeTikZify connects multimodal translation to specialized inference by
coupling a TikZ generator with MCTS-based continuation search
\citep{detikzify}. The model proposes code from figures or sketches;
search uses compilation and rendered similarity to guide exploration and
selection. Section~\ref{harness-executable-environments-and-visual-feedback} details this division between proposal, execution,
and evaluation.

This revisits the separation between proposal and evaluation found in
program synthesis, now with a multimodal language model as the proposal
mechanism. It also connects directly to execution-guided authoring:
candidates are compared through their executable consequences. The
important distinction is the unit being controlled. DeTikZify searches
program continuations; a persistent editing agent can instead retain an
existing project, gather new observations, and patch selected
components. Both go beyond a single translation, but they externalize
different decisions.

\subsection{Execution-guided authoring: maintaining and revising visual
artifacts}\label{execution-guided-authoring-maintaining-and-revising-visual-artifacts}

\begin{table}[t]
\centering
\caption{\textbf{Three accumulating technical routes.} The categories
describe mechanisms rather than exclusive periods; bridge systems
combine capabilities from several rows.}\label{tab:routes}
\footnotesize
\setlength{\tabcolsep}{4pt}
\begin{tabular}{@{}
  >{\raggedright\arraybackslash}p{(\linewidth - 8\tabcolsep) * \real{0.2000}}
  >{\raggedright\arraybackslash}p{(\linewidth - 8\tabcolsep) * \real{0.2000}}
  >{\raggedright\arraybackslash}p{(\linewidth - 8\tabcolsep) * \real{0.2000}}
  >{\raggedright\arraybackslash}p{(\linewidth - 8\tabcolsep) * \real{0.2000}}
  >{\raggedright\arraybackslash}p{(\linewidth - 8\tabcolsep) * \real{0.2000}}@{}}
\toprule\noalign{}
\textbf{Technical route} & \textbf{Representation and construction knowledge} & \textbf{Control mechanism} & \textbf{Evidence used} & \textbf{Representative connections} \\
\midrule\noalign{}

Specialized program inference & Drawing languages, GUI DSLs, learned
libraries, part assemblies, CAD sequences & Neural proposals, symbolic
search, latent generation, parameter optimization & Primitive
specifications, task examples, geometry, raster losses &
Graphics-program induction, pix2code, DreamCoder, ShapeAssembly,
DeepCAD, DiffVG
\citep{graphicsprograms, pix2code, dreamcoder, shapeassembly, deepcad, diffvg} \\
Multimodal translation & Visual tokens linked to code and instruction
knowledge & Conditional generation, model merging, learned repair,
optional continuation search & Image--code pairs, executable examples,
correction dialogues, rollout renders & StarVector, VisCodex, VisCoder2,
DeTikZify \citep{starvector, viscodex, viscoder2, detikzify} \\
Execution-guided authoring & Persistent source, assets, application
state, and editable components & Tool execution, planning, candidate
comparison, localized revision & Diagnostics, rendered states, geometric
observations, interaction outcomes & MatPlotAgent, BlenderAlchemy,
CAD-Assistant, SceneCraft, WebVIA, SLIDEFORGE
\citep{matplotagent, blenderalchemy, cadassistant, scenecraft, webvia, slideforge} \\
\bottomrule\noalign{}
\end{tabular}
\end{table}

\subsubsection{From predicting a construction to controlling its
consequences}\label{from-predicting-a-construction-to-controlling-its-consequences}

Execution-guided authoring makes the evolving artifact part of the
system's state. A model proposes code, an environment executes it, and
subsequent actions depend on the resulting observations. The output of
one step becomes the starting point for the next. Compared with direct
translation, the system must decide not only what to generate but also
what to inspect, which discrepancy to address, and how much of the
existing construction to preserve.

MatPlotAgent separates query understanding, code generation with
iterative debugging, and visual feedback \citep{matplotagent}. The code
component processes data and constructs a plot; execution errors and
rendered defects provide distinct correction signals. A program may
execute successfully yet omit a requested visual element, so debugging
and visual review serve different purposes. Relative to an image-to-code
predictor, this workflow also incorporates a data-dependent
specification: the desired result is determined jointly by the user's
query and the supplied data, not solely by resemblance to a reference
picture.

BlenderAlchemy treats editing as search over executable changes to an
existing Blender environment \citep{blenderalchemy}. It factors the
initial state into a base scene and programs responsible for aspects of
the design, then couples an edit generator with a visual state
evaluator. Candidate scripts are executed and their rendered
consequences compared. This differs from DeTikZify's search over
incomplete program prefixes: the central object is a modification of an
established scene. The base state preserves context, while the edited
program defines the intervention. The arrangement supports material,
geometry, and lighting changes without requiring each candidate to
reconstruct every aspect of the environment.

\subsubsection{Tools expose structure that an image cannot
supply}\label{tools-expose-structure-that-an-image-cannot-supply}

CAD-Assistant expands feedback beyond the rendered surface
\citep{cadassistant}. A vision-language planner generates code actions
executed through FreeCAD's Python API, then adapts subsequent actions to
the evolving CAD state. Rendering modules, parameter serialization,
geometric-constraint tools, and cross-sectional observations supply
complementary views of that state. The shift from DeepCAD is therefore
both representational and procedural: learned construction sequences are
joined by open-ended interaction with a CAD application's operations and
observations. Precise or hidden geometry can be queried rather than
repeatedly inferred from one image.

SceneCraft combines language-based planning with constrained spatial
optimization \citep{scenecraft}. It retrieves assets, decomposes a
scene, constructs relational scene graphs, and translates relations into
numerical layout constraints. Rendering then supports revision of the
graph, constraint arguments, or relation-scoring functions. Its reusable
function library connects this process to the abstraction theme in
DreamCoder, but the mechanisms differ: SceneCraft accumulates external
script functions without requiring the same wake-sleep learning
procedure. Its generated code principally organizes retrieved assets and
spatial relationships; the construction task is not equivalent to
synthesizing every mesh from scratch.

These examples show why execution-guided authoring is more than
appending a critic to a generator. CAD tools can supply measurements or
sections; a scene optimizer can enforce relations; a visual evaluator
can compare alternative material configurations. The runtime changes
which questions the model must answer through prediction and which it
can answer through action. Effective control depends on the
correspondence between the observation and the editable object
responsible for it.

\subsubsection{From static appearance to behavior and
preservation}\label{from-static-appearance-to-behavior-and-preservation}

WebVIA extends interface reconstruction from a single visual state to a
collection of states obtained through exploration \citep{webvia}. Its
exploration agent interacts with an HTML environment, a UI-to-code model
uses the resulting screenshots to generate an interactive
implementation, and a validation module assesses interactivity. Compared
with pix2code's layout-oriented DSL prediction, this makes behavior part
of the specification and the evidence. An initial screen is only one
observation of a system whose appearance can change after clicking,
typing, or navigation.

\begin{figure}[t]
\centering
\makebox[\linewidth][c]{\includegraphics[width=1.12\linewidth]{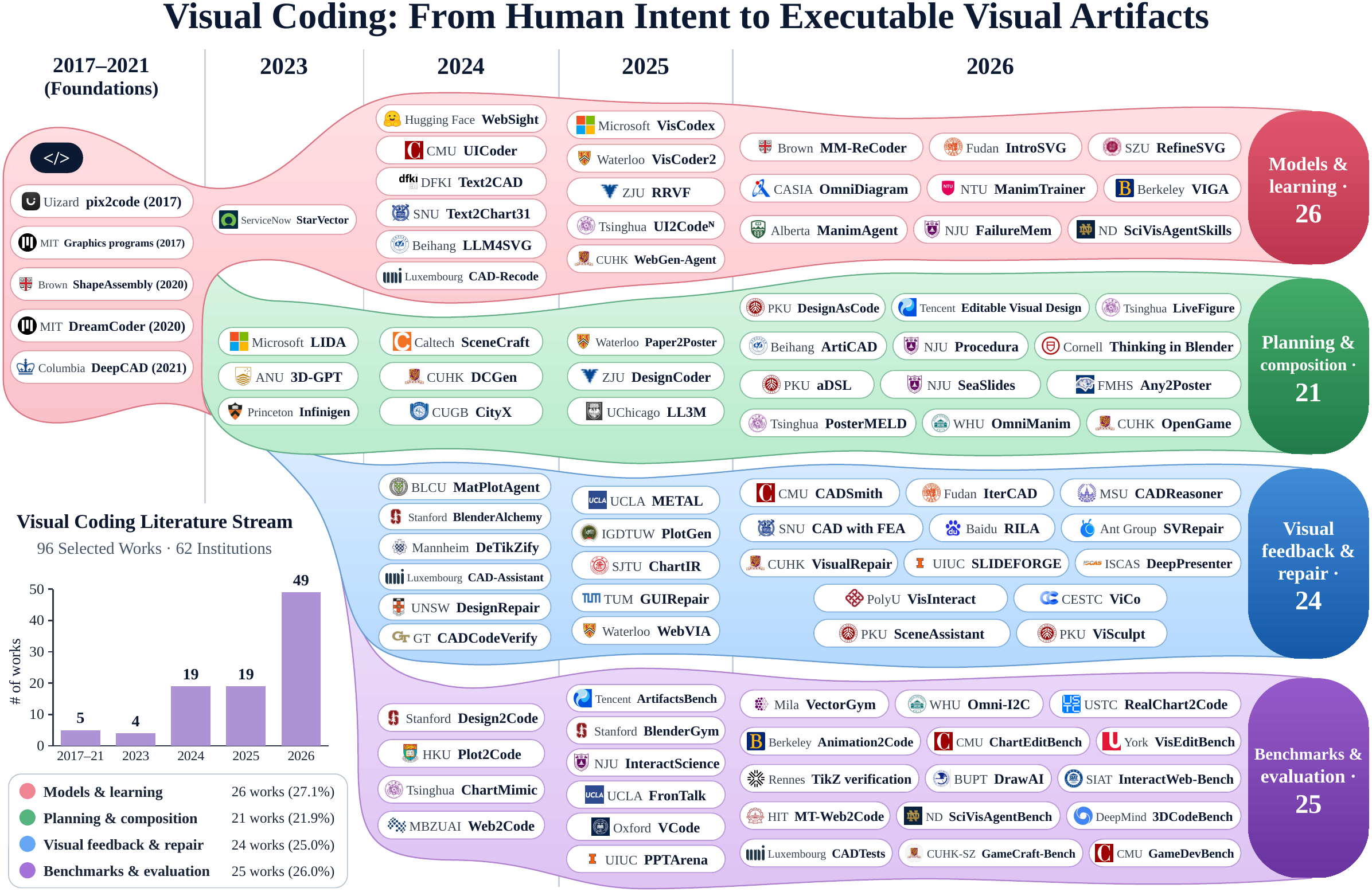}}
\caption{\textbf{Chronological and institutional literature stream of 96
selected visual coding works across 62 institutions.} Works are grouped
into four broad research streams---models and learning (26 works,
27.1\%), planning and composition (21 works, 21.9\%), visual feedback
and repair (24 works, 25.0\%), and benchmarks and evaluation (25 works,
26.0\%)---and ordered by first public release from 2017 to 2026 (bottom
left: annual release counts). Institutional emblems denote the first
author's primary affiliation in the reviewed edition. This chronological
literature stream complements the mechanism taxonomy in
Figure~\ref{fig:02_taxonomy} and the technical-route comparison in
Table~\ref{tab:routes}.}
\label{fig:atlas}
\end{figure}

SLIDEFORGE extends the same reasoning toward controlled transformation
of existing documents \citep{slideforge}. Its Deck State Graph links
rendered components, native PPTX objects, and human-referable editing
units. The system can then perform slide-native operations and verify
the rendered result while retaining editable structure. Here the central
problem is not generating a new image from an instruction, but
identifying what an instruction refers to and changing it while
preserving other content. Recovering component structure recalls
specialized program inference, while language-guided operations and
rendered-state verification place that structure inside an authoring
workflow.

\subsection{Chronological trajectory and institutional
landscape}\label{chronological-trajectory-and-institutional-landscape}

Figure~\ref{fig:atlas} groups 96 selected works from 62 institutions
by year of first public release. Across the full 2017--2026 sample,
each of the four research streams accounts for 21.9\% to 27.1\% of the
works. The sample includes five works from 2017--2021, four from 2023,
19 each from 2024 and 2025, and 49 from 2026. The works released through
2023 focused on specialized program induction, representation
learning, and initial procedural planners \citep{pix2code,
graphicsprograms, shapeassembly, dreamcoder, deepcad, starvector, lida,
gpt3d, infinigen}. In 2024, multimodal visual-code training expanded
across web interfaces, charts, SVG, and CAD \citep{laurencon2024websight,
wu2024uicoder, khan2024text2cad, pesaranzadeh2024text2chart31,
xing2024llm4svg, rukhovich2024cadrecode}. Compositional planners added
divide-and-conquer UI synthesis alongside 3D scene planning
\citep{scenecraft, wan2024dcgen, cityx}. Visual feedback and repair
systems emerged as a dedicated stream \citep{matplotagent,
blenderalchemy, detikzify, cadassistant, designrepair, cadcodevlm}, and
systematic evaluation suites took shape \citep{design2code,
wu2024plot2code, chartmimic, yun2024web2code}. Of the 68 works first
released in 2025--2026, 18 focused on visual feedback and repair and 21
on benchmarks and evaluation. Together, these streams accounted for 39
of 68 works (57.4\%), highlighting the attention paid to checking and
revising visual artifacts after execution.

The institutional breadth in Figure~\ref{fig:atlas} also shows that
visual coding has converged from multiple research communities---spanning
computer vision, graphics, human--computer interaction, programming
languages, and multimodal language models---across 62 academic and
industrial groups. Its grouping intentionally differs from the mechanism
taxonomy in Figure~\ref{fig:02_taxonomy}: whereas
Figure~\ref{fig:02_taxonomy} organizes works by analytical roles across
our six perspectives and Table~\ref{tab:routes} distills their control
structures, Figure~\ref{fig:atlas} provides a release-ordered entry
point into individual systems and benchmarks. Together, these views
underscore that accumulated capability is a joint design of policy,
representation, and runtime. Specialized inference supplies structural
explanations and reusable operations; multimodal translation supplies
broader proposal mechanisms; execution-guided authoring supplies a way
to test and revise their consequences. A capable visual coding agent
still needs controllable construction units, a policy that can select
appropriate operations, and observations that reveal whether an edit
worked. The next section examines the harness that maintains these
relationships during execution.

\section{Harness: Executable Environments and Visual
Feedback}\label{harness-executable-environments-and-visual-feedback}

A visual-code model proposes a construction; its harness determines
whether that construction becomes an observable, revisable artifact. The
harness loads source and assets, invokes an execution engine, selects
views or interaction states, returns diagnostics, and decides which
revision survives. These decisions change the problem presented to the
model. Reconstructing a chart from one image, editing its plotting
script after inspecting a render, and repairing it against data
assertions expose different information and permit different
interventions. Likewise, a browser screenshot, an action replay, and a
native document object graph answer different questions about the same
apparent design.

We organize this runtime machinery into six functions: workflows,
context and state, tools and representation interfaces, orchestration,
validation gates and recovery, and verification. The distinction between
the last two is operational: verification produces evidence about a
candidate; a gate uses that evidence to admit, reject, retry, or restore
it. Named mechanisms describe the cited systems; cross-domain design
principles, illustrative failure cases, and proposed state contracts are
our analytical synthesis. The central comparison is how a system
connects an observed discrepancy to a controllable program change.

\begin{figure}[t]
\centering
\pandocbounded{\includegraphics[width=\linewidth]{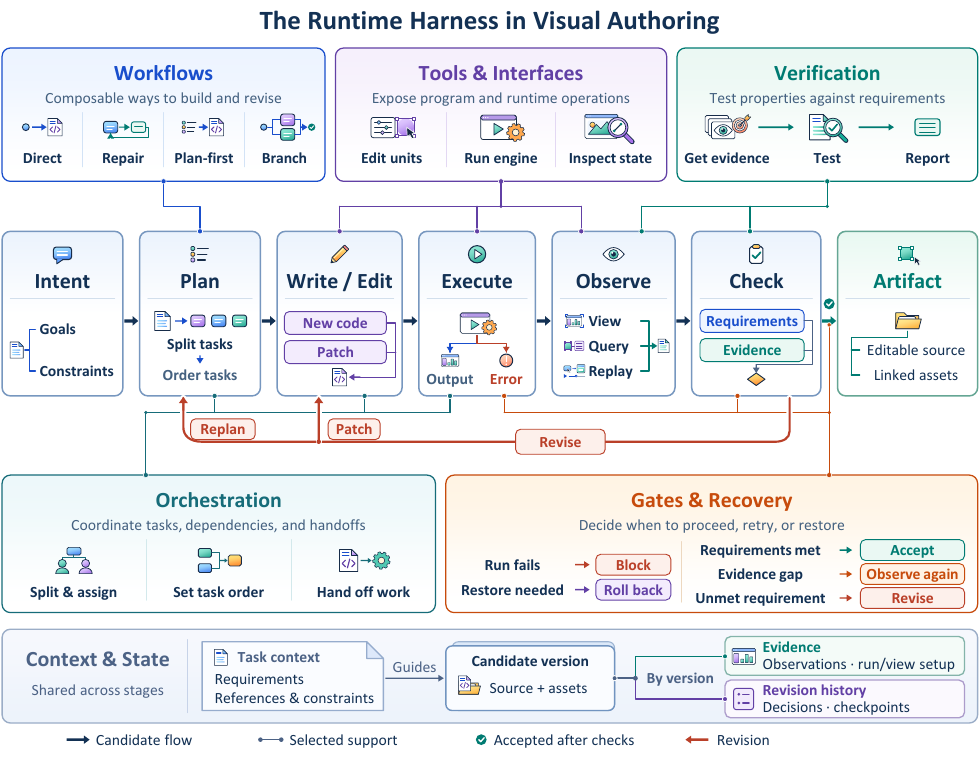}}
\caption{\textbf{Six functions of a visual authoring runtime around a
construction--observation--revision loop.} Workflows choose how
candidates advance; state connects requirements to source and evidence;
tools expose operations and measurements; orchestration coordinates
dependencies; gates control acceptance and recovery; verification
assesses properties. The diagram is a synthesis of complementary
mechanisms, not one existing system
\citep{matplotagent, rila, cadassistant, ll3m, procedura, cadtests}.}\label{fig:07_harness}
\end{figure}

Figure~\ref{fig:07_harness} summarizes the runtime functions and their relationship to the
authoring loop.

\subsection{Workflows: direct construction, plan--execute, and branching
search}\label{workflows-direct-construction-planexecute-and-branching-search}

\subsubsection{Direct construction and serial
feedback}\label{direct-construction-and-serial-feedback}

Direct prediction remains an important endpoint of the design space.
pix2code maps a GUI screenshot to interface code, while StarVector's
generator predicts SVG from visual or textual input using primitives
beyond paths, including geometric shapes and text
\citep{pix2code, starvector}. In the direct generator component, the
main construction decision precedes any feedback from that candidate's
execution. This gives a short decision path but concentrates commitment:
an incorrect interpretation of grouping, scale, or layering can
propagate through the complete output. StarVector also reports
sample-and-rank inference using rendered DinoScore comparisons.
Candidate selection in that configuration is distinct from a sequential
editor that consumes a prior candidate's critique and revises its
source.

A serial feedback workflow exposes those consequences and revises one
evolving candidate. MatPlotAgent separates query understanding, code
generation with iterative debugging, and visual feedback
\citep{matplotagent}. The separation matters because a plotting
exception and a visually incorrect plot demand different repairs. An
exception can identify an invalid call or missing variable; a rendered
chart can reveal omitted marks, wrong arrangement, or a mismatch with
the requested visualization. Treating both as one undifferentiated
instruction to ``improve the code'' discards the diagnostic information
supplied by execution.

VIGA makes the alternation itself the reasoning interface: code
generation, rendering, and inspection are interleaved, with semantic
tools for observations and scene modifications \citep{inversegraphics}.
The workflow can therefore change what it observes as well as what it
builds. A camera adjustment can resolve uncertainty about overlap before
a geometry edit is attempted. In contrast, RILA follows an
execution--critique--edit cycle for webpages in which replayed reference
interactions produce screenshots and action logs, a critic generates
structured fixes, and a tool-assisted coding module patches the
implementation \citep{rila}. Serial refinement consequently spans both
active investigation and prescribed diagnostic replay; these are
distinct sources of feedback.

\subsubsection{Plan--execute workflows}\label{planexecute-workflows}

Planning is most useful when it produces intermediate objects that
constrain execution. DesignAsCode creates a variable-depth semantic
element hierarchy, implements it in HTML/CSS with retrieved or generated
assets, and then performs visual-aware reflection \citep{designascode}.
Its reflection mechanism is unusually concrete: an image-editing model
improves the rendered design, and the code refiner uses the improved
image, original render, and current HTML to revise the editable
implementation. The plan supplies grouping and content; the visual
target supplies an appearance correction. This separates semantic
composition from subsequent aesthetic adjustment, while introducing a
correspondence problem between an improved raster and the source
elements that must realize it.

Thinking in Blender decomposes inverse graphics into scene
initialization, geometry, materials and textures, composition, and
lighting, with stage-specific contexts \citep{thinkingblender}. Its
hierarchical scene graph and stable object names give later stages
referable targets. It also samples alternative scene graphs and coarse
scaffolds during initialization before selecting one for subsequent
refinement. Planning and search are therefore compatible: branching can
protect a consequential structural decision, while later execution
proceeds through a staged sequence. The tradeoff is dependency
commitment. A missing object in the scaffold is a different error from a
poor material on an existing object and may require revisiting the
decomposition.

LIDA supplies another kind of plan: data summarization precedes
visualization-goal exploration and code generation, execution, and
filtering \citep{lida}. Here the system must decide what to visualize
before deciding how to draw it. A layout plan cannot substitute for this
semantic work. Across these examples, useful plans expose different
invariants: element hierarchy in design, object coverage in scenes, and
data-grounded goals in visualization. Their value comes from preserving
those invariants across subsequent operations, rather than from adding
an extra verbal reasoning stage.

\subsubsection{Branching and commitment}\label{branching-and-commitment}

DeTikZify searches over program continuations using Monte Carlo tree
search. A node represents a prefix of TikZ lines, rollouts complete
programs, and rewards derive from compiler diagnostics or perceptual
similarity; backtracking nodes allow further alternatives to be explored
\citep{detikzify}. BlenderAlchemy instead searches edits to executable
visual programs. It separates a base Blender state from scripts
responsible for parts of the design, generates candidate edits, renders
their consequences, and compares states through a visual evaluator and
tournament selection \citep{blenderalchemy}. The former branches over
how to complete a construction; the latter branches over how to change
an existing one. Both need completed executable consequences to assess
alternatives, even though their search states differ.

Search is particularly valuable when errors concern discrete structure:
selecting a different decomposition or construction strategy can escape
a poor initial commitment that parameter adjustment cannot repair.
However, more candidates amplify the importance of selection. BlenderGym
explicitly studies how generation and verification queries divide a
graphics-editing budget; in its reported InternLlama experiment on
blend-shape and lighting tasks, preferred allocations change with total
query budget \citep{blendergym}. The practical lesson is to distinguish
proposal diversity from selection accuracy. A harness that generates
many near-identical programs and repeatedly asks an insensitive critic
to rank them spends computation without expanding useful alternatives.

Table~\ref{tab:workflows} compares workflow mechanisms by the objects they manipulate. A
single system can occupy several rows: a staged planner may branch
during initialization and use a serial repair loop within each stage.

\begin{table}[t]
\centering
\caption{\textbf{Workflow mechanisms and the decisions externalized by
the harness.} ``Exposure'' describes the point where a mechanism can
lose information or commit prematurely; it is an analytical comparison,
not a cross-benchmark ranking.}\label{tab:workflows}
\footnotesize
\setlength{\tabcolsep}{4pt}
\begin{tabular}{@{}
  >{\raggedright\arraybackslash}p{(\linewidth - 8\tabcolsep) * \real{0.2000}}
  >{\raggedright\arraybackslash}p{(\linewidth - 8\tabcolsep) * \real{0.2000}}
  >{\raggedright\arraybackslash}p{(\linewidth - 8\tabcolsep) * \real{0.2000}}
  >{\raggedright\arraybackslash}p{(\linewidth - 8\tabcolsep) * \real{0.2000}}
  >{\raggedright\arraybackslash}p{(\linewidth - 8\tabcolsep) * \real{0.2000}}@{}}
\toprule\noalign{}
\textbf{Mechanism and examples} & \textbf{Unit advanced or searched} & \textbf{Evidence returned} & \textbf{Commitment policy} & \textbf{Characteristic exposure} \\
\midrule\noalign{}

Direct prediction: pix2code, StarVector \citep{pix2code, starvector} &
Complete interface or SVG code & Input screenshot, image, or text &
Construction precedes output feedback & Early structural interpretation
controls the whole result \\
Serial repair: MatPlotAgent \citep{matplotagent} & Plotting program &
Execution diagnostics and rendered draft & Debug code, then use visual
feedback & A plausible chart can still encode the wrong data
operation \\
Plan--implement--reflect: DesignAsCode \citep{designascode} & Semantic
hierarchy, then HTML/CSS & Original and image-edited render & Translate
visual improvement back into code & Raster correction may lack a clear
editable-element correspondence \\
Staged inverse graphics: Thinking in Blender \citep{thinkingblender} &
Scene scaffold and successive factors & Stage-specific rendered evidence
& Select initialization, then refine stages & Omitted structure can
survive later local refinement \\
Prefix search: DeTikZify \citep{detikzify} & TikZ line prefix and
completed rollout & Compiler or perceptual reward & Tree selection and
backtracking & Expensive rollouts; reward may favor appearance over
structure \\
Edit search: BlenderAlchemy \citep{blenderalchemy} & Script applied to a
base scene & Rendered candidate states & Visual tournament and iterative
selection & A misleading comparison can prune a useful edit \\
Replay-driven repair: RILA \citep{rila} & Web implementation and
localized patches & Action outcomes and reached-state images & Retain
historically best scored candidate & Unreached downstream states remain
unobserved \\
\bottomrule\noalign{}
\end{tabular}
\end{table}

\subsection{Context and state: source, visual evidence, and persistent
experience}\label{context-and-state-source-visual-evidence-and-persistent-experience}

\begin{figure}[t]
\centering
\pandocbounded{\includegraphics[width=\linewidth]{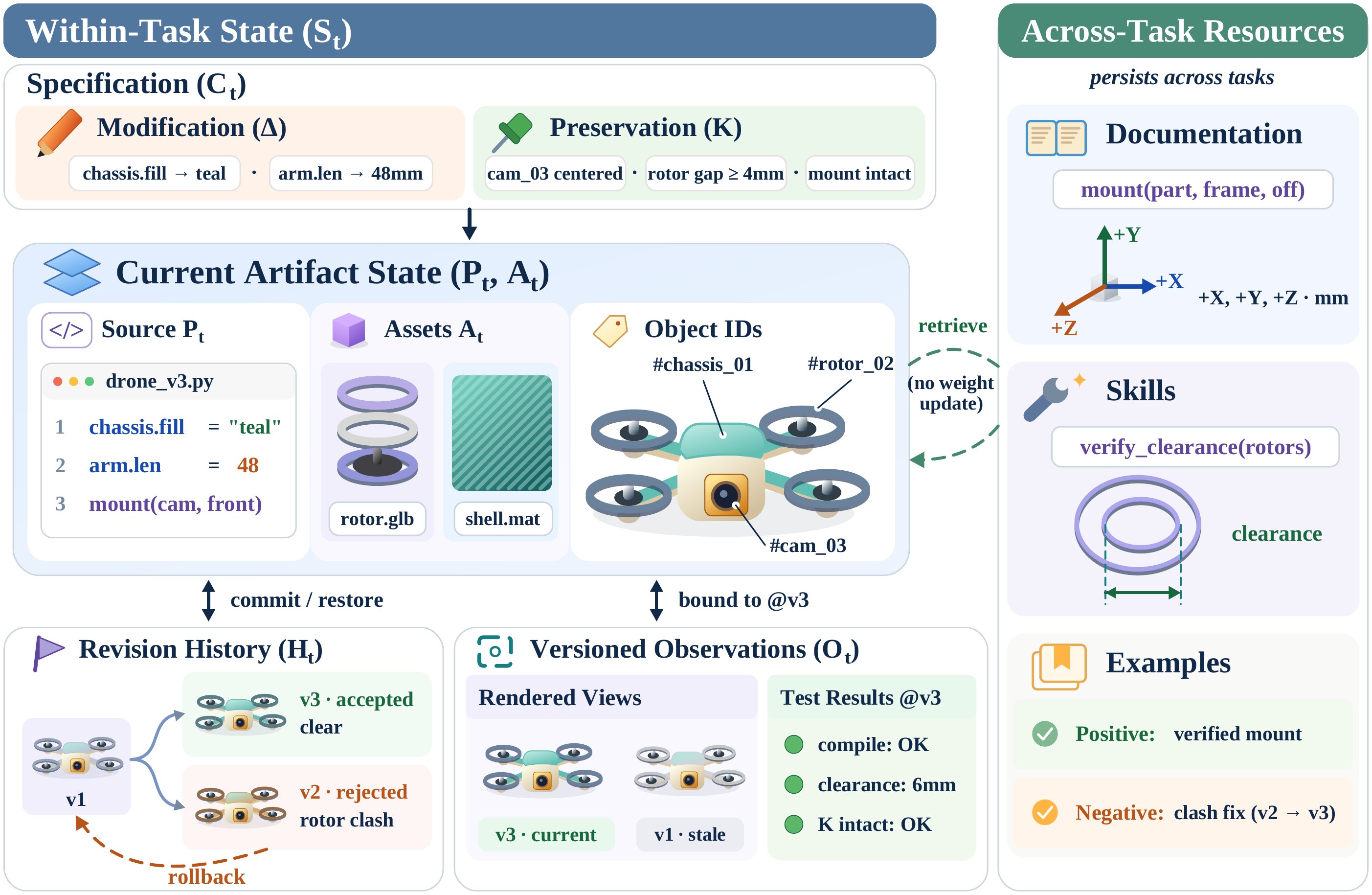}}
\caption{\textbf{State organization for reproducible revision.} Current source,
assets, and object identities must remain connected to specifications,
versioned observations, and accepted or rejected edits. Reusable
documentation, skills, and examples can persist across tasks, whereas
their retrieval does not itself update model weights. The diagram
summarizes state-management concerns illustrated by BlenderAlchemy,
VIGA, SLIDEFORGE, Procedura, and ManimAgent
\citep{blenderalchemy, inversegraphics, slideforge, procedura, manimagent}.}\label{fig:08_state}
\end{figure}

Figure~\ref{fig:08_state} separates the current artifact, its task-specific history, and
reusable resources.

\subsubsection{Source and assets as recoverable
state}\label{source-and-assets-as-recoverable-state}

The artifact is a substantial part of the agent's working state. A
plotting script depends on its dataset; a webpage depends on images and
fonts; a scene depends on imported assets and application state. A
screenshot records one execution outcome but cannot by itself
reconstruct these dependencies. A useful harness therefore needs two
complementary records: the construction that can be executed again and
the observations that explain why it should change. In editing, it also
needs the original requirements that must survive the requested
modification.

BlenderAlchemy makes the distinction explicit by representing the
editable environment as a base state plus executable scripts
\citep{blenderalchemy}. LL3M shares modular Blender code among its
agents so that planning, criticism, and verification refer to a common
implementation \citep{ll3m}. SLIDEFORGE addresses a different mismatch:
perceptually coherent slide components need not coincide with individual
native objects. Its Deck State Graph links visual decomposition,
editable PPTX structure, and perceptual organization, enabling
slide-native transformations of human-referable components
\citep{slideforge}. These are alternative answers to the same
state-design question: which representation lets a request such as
``move this component'' identify a stable object rather than an
approximate region of pixels?

For comparison, we can describe a working state as

\[
S_t=(P_t,A_t,E_t,O_t,C_t,H_t),
\]

where \(P_t\) is the current program or native object structure, \(A_t\)
its assets and data, \(E_t\) the execution configuration, \(O_t\) the
observations associated with that version, \(C_t\) the active
constraints, and \(H_t\) the useful edit history. This is a bookkeeping
model for the survey. It highlights a frequent ambiguity in reports of
``shared context'': sharing a conversation, sharing source files, and
sharing a reproducible application state offer different guarantees. A
colleague or critic needs the state relevant to its decision, not
necessarily the complete transcript.

\subsubsection{Visual evidence must retain its
provenance}\label{visual-evidence-must-retain-its-provenance}

Observations should be associated with the program version and viewing
condition that produced them. A crop can expose text overflow while
removing the surrounding layout; a changed camera can reveal a collision
while altering apparent proportions. Procedura addresses the first part
of this problem directly: its refinement tools refuse diagnosis on
rendered views that are stale relative to the current program
\citep{procedura}. This makes freshness an enforced relationship between
code and evidence. Without such a relationship, a correct criticism of
yesterday's render can trigger an incorrect patch to today's artifact.

VIGA stores reasoning, executable actions, and rendered states as an
interleaved multimodal trajectory, then limits active history with a
sliding window \citep{inversegraphics}. The latest program retains the
accumulated construction, while recent action--observation pairs retain
evidence about unsuccessful or partially successful changes. These
records serve different purposes. The source can preserve the current
object position; the history can preserve the fact that an earlier
position caused an overlap. Compressing history into a success narrative
can erase precisely the negative evidence needed to avoid oscillation.

Procedura uses a more construction-specific context during building: the
reference and relevant plan slice, the complete already-compiling
program, and part-colored views of the current assembly
\citep{procedura}. The coloring makes component identity visible, while
the source supplies exact parameters and interface frames. This suggests
a general context principle: preserve precision in symbolic state and
expose ambiguity through selected observations. Repeating every
screenshot is less useful than supplying the view that discriminates
between the remaining hypotheses about a defect.

\subsubsection{Within-task continuity and cross-task
memory}\label{within-task-continuity-and-cross-task-memory}

Multi-turn editing makes state retention measurable. ChartEditBench
feeds a model its own previous predicted code and rendered chart at
subsequent turns; if execution fails, it falls back to the last
successfully rendered state \citep{charteditbench}. This protocol
couples the next request to the actual quality of the preceding
artifact. An independent-turn protocol would instead conceal accumulated
errors by repeatedly restoring a clean starting point. For harness
design, the distinction determines whether the system must recover from
its own history or merely solve a sequence of isolated edits.

Cross-task memory serves a different function. ManimAgent maintains
separate positive and negative episodic channels: successful examples
supply reusable rationales and code, while failure lessons are distilled
from repair transitions \citep{manimagent}. Its write rules distinguish
crash-to-success transitions from improvements between two renderable
versions, using improvement evidence to filter visual failure lessons.
This is more selective than recording every critique as a fact. A
complaint becomes useful experience when it is linked to a repair
outcome; otherwise an erroneous critic can contaminate future tasks.

Reusable procedures sit between memory and tools. SceneCraft retains
relation-scoring functions in a skill library and revises scene
constraints or the functions themselves through visual feedback
\citep{scenecraft}. A stored function can directly affect future
layouts, whereas a remembered screenshot merely informs reasoning. The
resulting design tension is between reuse and applicability: a procedure
can shorten construction, but its assumptions about axes, units, assets,
or spatial relations must remain compatible with the new scene.
Persistent memory should therefore preserve the conditions under which a
lesson or procedure worked, alongside its successful result.

\subsection{Tools and representation
interfaces}\label{tools-and-representation-interfaces}

\subsubsection{Observation interfaces determine what can be
diagnosed}\label{observation-interfaces-determine-what-can-be-diagnosed}

The execution engine is an instrument, not just an output device.
Browser tools expose rendered layout and interaction state; plotting
libraries expose data transformations and marks; CAD kernels expose
geometric entities; document APIs expose editable objects. Choosing an
interface determines which errors can be localized before the model is
asked to repair them.
Table~\ref{tab:interfaces} summarizes what each interface reveals
and which checks still require additional evidence.

WebVIA explores an existing HTML environment to collect screenshots from
multiple interface states, then uses these observations for interactive
code generation and validation \citep{webvia}. RILA emphasizes replay on
the generated implementation: Playwright grounds reference actions to
targets, records successful transitions, and stops later actions when an
earlier one fails \citep{rila}. Exploration discovers the behavioral
specification, while replay tests a candidate against a trajectory. This
distinction is especially important when two interfaces share an initial
screenshot but implement different menu, form, or navigation behavior.

For charts, source and data access can complement image comparison.
MatPlotAgent's code-generation component preprocesses raw data as well
as drawing figures, and LIDA makes data summaries and visualization
goals explicit \citep{matplotagent, lida}. A visual defect might
originate in aggregation, sorting, axis configuration, or styling. These
causes can produce similar-looking symptoms but require different tools.
The interface should expose the relevant dataframe or plotting objects
when the requested change concerns data semantics, rather than force
every diagnostic through a raster image.

\subsubsection{Representation interfaces redistribute
reasoning}\label{representation-interfaces-redistribute-reasoning}

SVG and TikZ illustrate two executable representations with different
control surfaces. StarVector's use of SVG primitives preserves explicit
choices such as text, ellipses, and polygons \citep{starvector}.
DeTikZify couples a textual graphics language to compilation and
perceptual search \citep{detikzify}. DiffVG offers a complementary
interface: differentiable rasterization permits vector parameters to be
optimized from raster losses \citep{diffvg}. A code critic can propose a
discrete structural change, whereas a differentiable renderer supplies a
direction for continuous parameter adjustment. The useful contrast is
the kind of corrective action available, not simply whether a system
``uses rendering.''

CAD-Assistant executes code through FreeCAD's Python API and augments
the planner with rendering, parameter serialization,
geometric-constraint analysis, and cross-sectional observations for
scans \citep{cadassistant}. These tools turn questions about hidden or
precise geometry into observable quantities. CADSmith similarly combines
execution repair with OpenCASCADE measurements of dimensions, volume,
and solid validity, plus visual assessment \citep{cadsmith}. The
measurement channel and visual channel are complementary: exact
dimensions can coexist with the wrong overall shape, while convincing
appearance can hide an incorrect dimension.

Agent-oriented languages change how much numerical reasoning the model
must perform. aDSL supplies named part hierarchies, geometric
primitives, Boolean operations, and declarative spatial operators such
as anchor and center alignment \citep{adsl}. Procedura encodes named
parametric parts and typed mates; placement is solved from the
participating frames rather than emitted as a guessed assembly transform
\citep{procedura}. SceneCraft instead constructs relational scene
constraints and optimizes their scoring functions \citep{scenecraft}.
All three transfer some spatial coordination from free-form coordinate
prediction into an executable relationship. They differ in whether that
relationship expresses asset layout, component alignment, or assembly
mating.

\subsubsection{Document and animation
interfaces}\label{document-and-animation-interfaces}

SeaSlides separates semantic authoring from backend layout and
rendering. The model writes structured content through reusable
components; HTML and Typst implementations retain distinct contracts,
while specialized renderers handle equations, code, and charts
\citep{seaslides}. SLIDEFORGE starts from existing slides and recovers
components tied to native PPTX objects \citep{slideforge}. The former
restricts how new content is authored; the latter reconstructs where
edits should act. Their common benefit is an interface that makes
content-bearing objects explicit, but they solve different entry
conditions.

OmniManim uses sparse keyframe layouts as an intermediate visual plan,
with shared scene state, post-render diagnostics, and localized repair
\citep{omnimanim}. This extends representation design from objects to
trajectories. An animation's endpoints can be well arranged while
interpolation produces overlap between them. Consequently, the tool
interface must expose time-indexed observations and controllable motion,
just as a web harness exposes action-indexed states. Merely adding more
frames to the prompt is less useful than linking an observed failure to
the corresponding scene element and interval.

\begin{table}[t]
\centering
\caption{\textbf{Representation interfaces as contracts between intent,
action, and observation.} The final column identifies a property
requiring additional evidence beyond the listed
observation.}\label{tab:interfaces}
\footnotesize
\setlength{\tabcolsep}{4pt}
\begin{tabular}{@{}
  >{\raggedright\arraybackslash}p{(\linewidth - 8\tabcolsep) * \real{0.2000}}
  >{\raggedright\arraybackslash}p{(\linewidth - 8\tabcolsep) * \real{0.2000}}
  >{\raggedright\arraybackslash}p{(\linewidth - 8\tabcolsep) * \real{0.2000}}
  >{\raggedright\arraybackslash}p{(\linewidth - 8\tabcolsep) * \real{0.2000}}
  >{\raggedright\arraybackslash}p{(\linewidth - 8\tabcolsep) * \real{0.2000}}@{}}
\toprule\noalign{}
\textbf{Interface} & \textbf{Exposed construction unit} & \textbf{Observation or diagnostic} & \textbf{Representative systems} & \textbf{Additional property to inspect} \\
\midrule\noalign{}

Browser and project tools & DOM, CSS, JavaScript, and assets &
Screenshots, action outcomes, logs & WebVIA; RILA \citep{webvia, rila} &
Behavior on unvisited states and paths \\
Plotting program and data & Data operations, axes, marks, labels &
Exceptions and rendered figures & MatPlotAgent; LIDA
\citep{matplotagent, lida} & Whether the encoded data operation matches
intent \\
SVG/TikZ and renderer & Primitives, text, paths, graphics code & Compile
diagnostics, raster similarity, gradients where available & StarVector;
DeTikZify; DiffVG \citep{starvector, detikzify, diffvg} & Semantic
grouping and suitability for future edits \\
CAD API and kernel & Features, parameters, boundary geometry &
Dimensions, validity, views, sections & CAD-Assistant; CADSmith
\citep{cadassistant, cadsmith} & Prompt requirements omitted from
measured predicates \\
Scene or assembly interface & Assets, parts, relations, mates & Rendered
views and relation checks & SceneCraft; aDSL; Procedura
\citep{scenecraft, adsl, procedura} & Whether decomposition matches the
intended object \\
Semantic document/native slide API & Content components or editable
slide objects & Build reports, rendered slides, native structure &
SeaSlides; SLIDEFORGE \citep{seaslides, slideforge} & Content
preservation and editability after export \\
Animation program and scene state & Objects, keyframes, motion intervals
& Post-render spatial and temporal evidence & OmniManim
\citep{omnimanim} & Failures occurring between inspected frames \\
\bottomrule\noalign{}
\end{tabular}
\end{table}

The strongest interface is not always the lowest-level API. High-level
operations can encode reliable invariants and reduce repeated
implementation work. Conversely, an abstraction that omits a necessary
operation can force brittle workarounds. Interface design should
therefore be judged jointly by expressiveness, diagnostic precision, and
the locality of the edits it enables.

\subsection{Orchestration: decomposition, dependencies, and coordinated
roles}\label{orchestration-decomposition-dependencies-and-coordinated-roles}

\begin{figure}[t]
\centering
\makebox[\linewidth][c]{\includegraphics[width=1.10\linewidth]{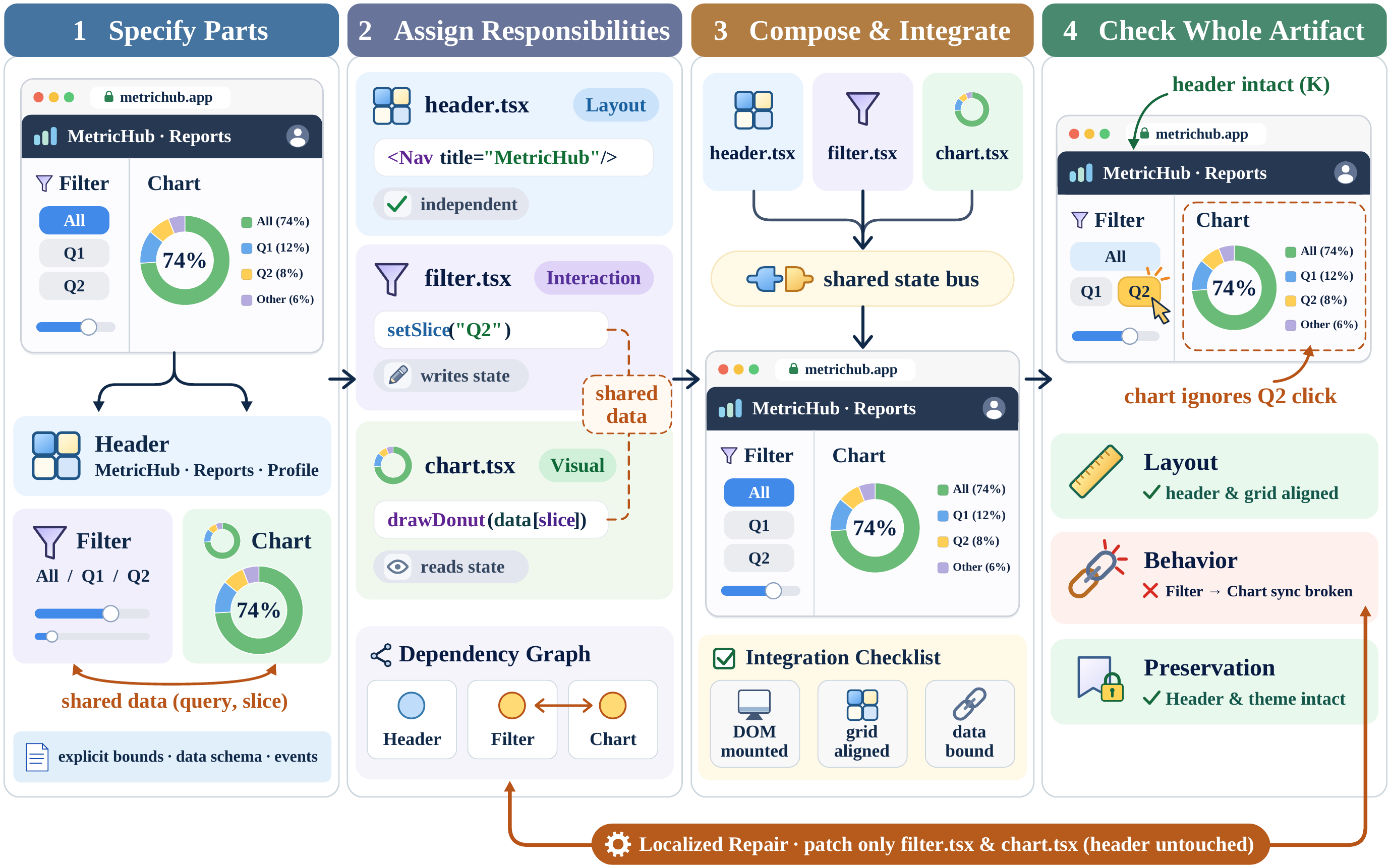}}
\caption{\textbf{Decomposition with explicit dependencies.} Parts and roles are
useful when their names, coordinates, data, and interfaces support
consistent integration and localized repair. Whole-artifact checks must
still assess layout, behavior, and preservation. The web dashboard is
illustrative, and the arrangement is not a prescribed multi-agent
architecture
\citep{metal, ll3m, articad, procedura, slideforge}.}\label{fig:09_orchestration}
\end{figure}

Figure~\ref{fig:09_orchestration} illustrates how shared interfaces connect decomposition to
integration and repair.

\subsubsection{Decompose by dependencies and corrective
authority}\label{decompose-by-dependencies-and-corrective-authority}

Orchestration determines which component owns a decision and how its
result constrains the next component. The most useful divisions follow
dependencies or evidence types. Thinking in Blender assigns different
scene factors to successive stages with their own contexts
\citep{thinkingblender}. DeepPresenter separates information research
from presentation design: the Researcher persists a structured
manuscript with associated assets, and the Presenter uses it to generate
HTML slides under a global design plan \citep{deeppresenter}. In both
cases, the handoff is an artifact that another stage can inspect, rather
than only a conversational assertion that the previous stage has
finished.

These dependencies constrain parallelism. Objects can be modeled
separately only after units, interfaces, and identities are agreed;
slides can be authored separately only after shared content and design
decisions are available. Procedura makes this explicit by ordering parts
so each attaches to a previously placed part, and by carrying mate
declarations into building \citep{procedura}. An independent worker
cannot freely change a mating dimension after another part has been
built against it. The natural scheduling unit is therefore a
dependency-bounded subproblem, not an arbitrary paragraph, object, or
file.

\subsubsection{Separate complementary evidence
channels}\label{separate-complementary-evidence-channels}

METAL assigns chart generation, visual critique, code critique, and
revision to specialized agents, with a separate multi-criteria verifier
\citep{metal}. The code critic inspects the program; the visual critic
compares the rendered chart with the reference; the revision agent
integrates both signals. This division gives each critic a distinct
evidential responsibility. It also creates a reconciliation problem:
changing code for clarity, correcting text, and changing geometry may
interfere, so the revision step must preserve the common target rather
than concatenate suggestions mechanically.

LL3M combines a planner and coder with a visual critic and a
verification agent, and supports later user-guided refinement through
shared modular code \citep{ll3m}. CADSmith separates planning, coding,
execution, validation, and refinement, with an inner execution-repair
loop and an outer geometry-oriented loop \citep{cadsmith}. Here
specialization follows failure type: an interpreter error is resolved
before a validator judges dimensions and shape. The benefit of multiple
roles is most concrete when they receive different observations or
possess different corrective authority. Merely asking several copies of
a model to express opinions about the same image leaves the underlying
evidence unchanged.

\subsubsection{Coordinate through inspectable
artifacts}\label{coordinate-through-inspectable-artifacts}

A useful critique handoff identifies the affected component, the
observed discrepancy, the expected condition, and the permitted change.
RILA's critique includes issues, supporting execution evidence, and
actionable suggestions \citep{rila}. Procedura's critic produces
prioritized issues naming responsible modules, and the next repair is
bounded to a single module edit \citep{procedura}. These interfaces make
criticism executable without requiring the critic itself to rewrite the
artifact. They also make conflicting recommendations visible: two
suggested changes to one module can be resolved before either mutates
the shared state.

Context isolation is another coordination choice. Procedura uses the
same underlying model for its separate critic call but gives it a
distinct prompt and context \citep{procedura}. This separates roles
without implying independent model knowledge. DeepPresenter uses an
isolated extrinsic critic during verification-guided trajectory
synthesis; that training-data procedure should be distinguished from its
runtime inspect-and-reflect mechanism \citep{deeppresenter}. Across
these examples, independent evidence, independent context, and different
model weights are three separate design decisions. A system description
should specify which separation it actually implements.

Orchestration failures often arise at interfaces between otherwise
competent components. A planner can choose an impossible grouping, a
coder can silently substitute an asset, or a critic can request a change
outside the current stage's scope. A practical remedy is to carry
unresolved dependencies with each handoff and revalidate affected
downstream artifacts when a shared decision changes. This is especially
important for global parameters such as typography, chart scales,
assembly dimensions, or camera calibration: their consequences cross
local ownership boundaries.

\subsection{Validation gates and
recovery}\label{validation-gates-and-recovery}

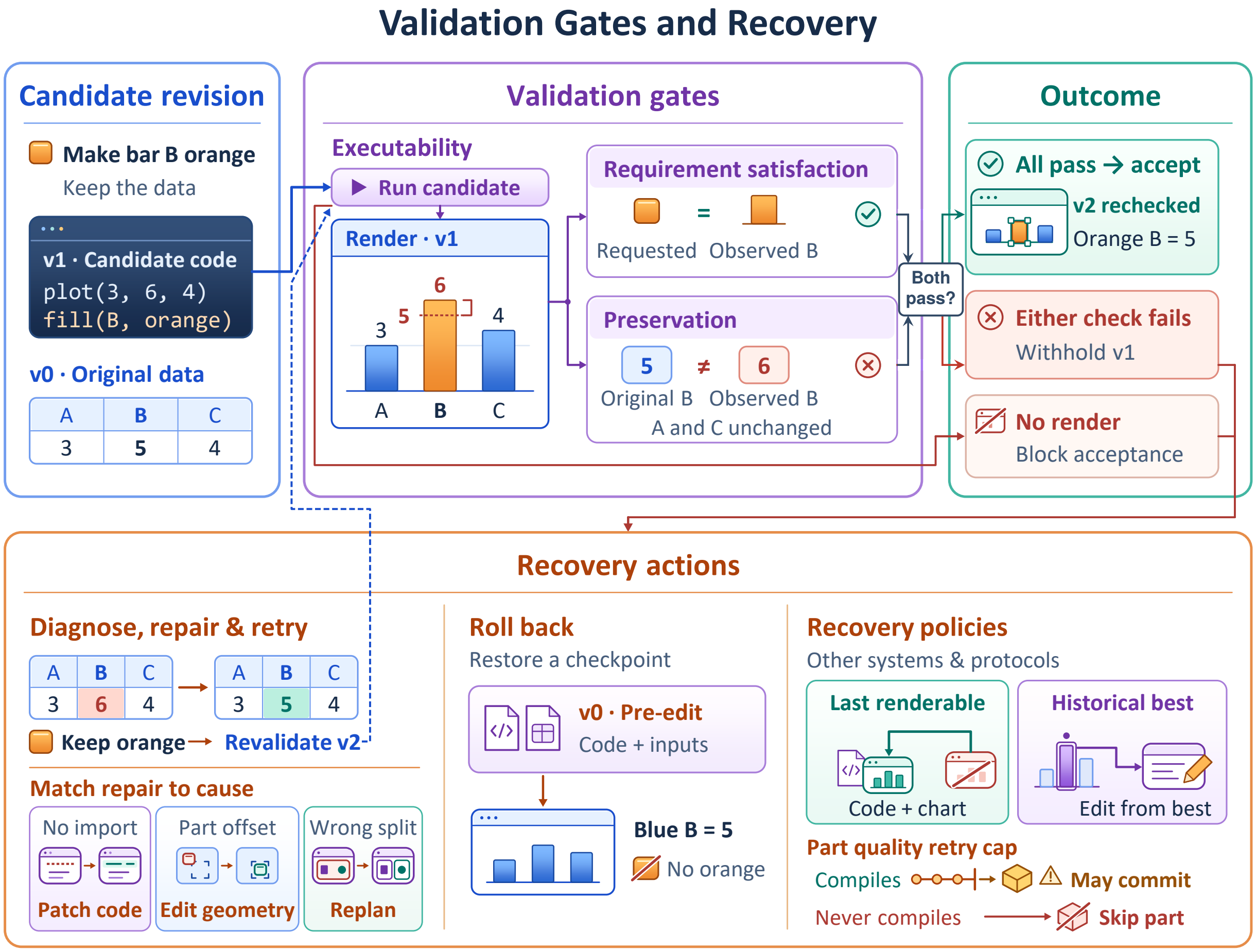
\begin{figure}[t]
\centering
\resizebox{\linewidth}{!}{%
\begin{tikzpicture}[x=1bp,y=-1bp,>=stealth,line width=.7bp]
  \node[anchor=north west,inner sep=0pt,outer sep=0pt] at (0,0)
    {\includegraphics[width=470.28bp]{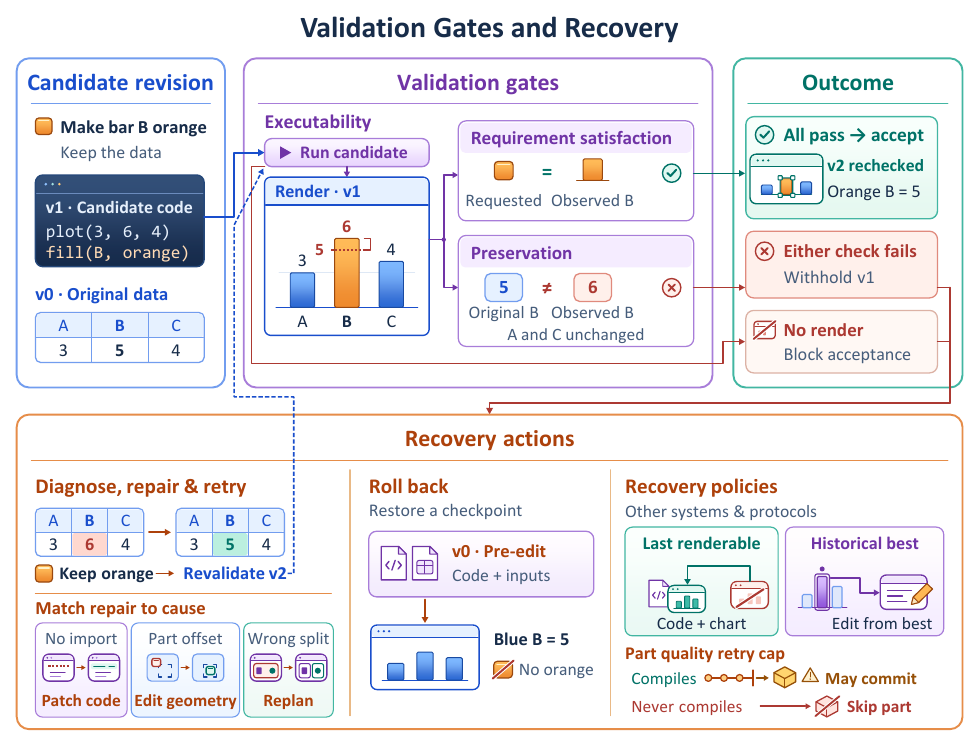}};
  \definecolor{gateInk}{HTML}{304864}
  \definecolor{gateYes}{HTML}{007568}
  \definecolor{gateNo}{HTML}{BF3628}
  \foreach \y in {83.2,138} {
    \fill[white] (333.25,\y-2) rectangle (357.55,\y+2);
  }
  \definecolor{gateFrame}{HTML}{A779F0}
  \definecolor{outcomeFrame}{HTML}{38B5A1}
  \foreach \y in {83.2,138} {
    \draw[gateFrame,line width=.84bp] (342,\y-2.1) -- (342,\y+2.1);
    \draw[outcomeFrame,line width=.84bp] (352,\y-2.1) -- (352,\y+2.1);
  }
  \draw[gateInk,->] (333,83.2) -| (337,101);
  \draw[gateInk,->] (333,138) -| (337,120);
  \draw[gateYes,->] (349.5,101) |- (357.65,83.2);
  \draw[gateNo,->] (349.5,120) |- (357.65,138);
  \draw[gateInk,fill=white,rounded corners=2bp] (333.7,101) rectangle (356.9,120);
  \node[gateInk,align=center,inner sep=0pt,
    font=\sffamily\bfseries\fontsize{7.2}{7.6}\selectfont] at (345.3,110.5) {Both\\pass?};
\end{tikzpicture}}
\caption{\textbf{A conceptual validation-and-recovery design.}
After a successful render, both the requested change and preservation
of the original data must be verified. Version~1 turns bar~B orange
but changes its value from 5 to 6. Version~2 restores the value and
passes both checks. Recovery policies vary across systems. For example, retaining
the last renderable state differs from retaining the highest-scoring
state, and Procedura permits bounded fallback with quality warnings
\citep{charteditbench, rila, cadsmith, procedura, articad}.}\label{fig:10_gates}
\end{figure}

Figure~\ref{fig:10_gates} organizes distinct acceptance conditions and
possible recovery actions across execution, requirement satisfaction,
and preservation checks.
Table~\ref{tab:gates} compares the triggers for each recovery policy,
what it preserves, and which failures remain unresolved.

\subsubsection{Gate execution before spending visual
judgment}\label{gate-execution-before-spending-visual-judgment}

A gate is useful when it converts a diagnostic into a control decision.
SeaSlides orders feedback into build diagnostics, project-constraint
checks, and visual review \citep{seaslides}. This ordering avoids asking
a visual reviewer to explain a failure already localized by a compiler
or scripted check. CADSmith's nested loops implement a related
separation between execution errors and geometric refinement
\citep{cadsmith}. An executable candidate is necessary for meaningful
rendering, but passing that gate should advance the candidate to further
inspection rather than automatically accept it.

The strength of a gate depends on the property encoded. CADTests
expresses geometric and structural requirements as executable Boolean
predicates over a CAD boundary representation, using selectors and
geometric queries \citep{cadtests}. Such tests can check a required
feature directly instead of asking a vision model to infer it from a
view. Test validity and coverage still require attention: the CADTests
synthesis procedure uses deliberately mutated programs and
validity-preserving variations to assess and refine tests. The harness
therefore has two objects to validate---the generated artifact and the
tests that claim to characterize it.

Procedura moves validation into the construction boundary through
compile, mate, and connectivity-related checks \citep{procedura}. Its
detailed policy distinguishes hard execution failure from bounded
quality repair: a part that never compiles is skipped, whereas a
compiling part can be committed with a warning after exhausting its
quality attempts. During refinement, fresh diagnosis authorizes one
subsequent edit. This one-use gate prevents repeated modifications from
relying on an increasingly stale critique. The contrast is instructive:
construction balances completeness against unresolved quality, while the
diagnosis gate enforces observation freshness. Both decisions are
represented in control flow rather than left to a reminder in the
prompt.

\subsubsection{Checkpoints and rollback preserve useful
progress}\label{checkpoints-and-rollback-preserve-useful-progress}

Recovery policies should distinguish executable continuity from task
quality. ChartEditBench restores the last successfully rendered code and
chart when a turn fails to render \citep{charteditbench}. That preserves
a usable input for the next request, but the restored version may
predate the requested modification. RILA instead retains the
historically best implementation under its execution-aware rendering
score and edits from that candidate \citep{rila}. The first policy
restores feasibility; the second preserves the best observed score.
Neither should be described simply as ``self-correction,'' because their
selection criteria differ.

VIGA exposes undo as a trajectory-control operation, while
BlenderAlchemy's base-state-plus-program formulation provides a way to
compare executable alternatives against a common starting environment
\citep{inversegraphics, blenderalchemy}. These mechanisms support a
transactional view of editing: prepare a candidate, execute and observe
it, then commit or restore. For a complete visual artifact, a checkpoint
should include dependencies as well as source. Restoring a script
without restoring the assets, data, or application state it expects can
produce a different visual result.

Recovery also needs an appropriate repair scope. A missing import
invites a local code fix; a misplaced part invites a geometric edit; an
incorrect scene decomposition invites replanning. Repeatedly patching
the wrong level can produce compensating errors---for example, moving a
camera to conceal a bad object placement. Stage-specific contexts and
named components make local repair possible, but the harness must retain
a route back to a higher-level decision when local changes stop
addressing the cause.

\begin{table}[t]
\centering
\caption{\textbf{Gates and recovery policies: what triggers control,
what survives, and what remains unresolved.} The rows separate
mechanisms implemented by methods from continuation rules supplied by an
evaluation protocol.}\label{tab:gates}
\footnotesize
\setlength{\tabcolsep}{4pt}
\begin{tabular}{@{}
  >{\raggedright\arraybackslash}p{(\linewidth - 8\tabcolsep) * \real{0.2000}}
  >{\raggedright\arraybackslash}p{(\linewidth - 8\tabcolsep) * \real{0.2000}}
  >{\raggedright\arraybackslash}p{(\linewidth - 8\tabcolsep) * \real{0.2000}}
  >{\raggedright\arraybackslash}p{(\linewidth - 8\tabcolsep) * \real{0.2000}}
  >{\raggedright\arraybackslash}p{(\linewidth - 8\tabcolsep) * \real{0.2000}}@{}}
\toprule\noalign{}
\textbf{System or protocol} & \textbf{Trigger/evidence} & \textbf{Control action} & \textbf{Preserved object} & \textbf{Residual issue} \\
\midrule\noalign{}

SeaSlides \citep{seaslides} & Build errors, scripted constraints, visual
defects & Staged diagnosis and repair & Content under backend contracts
& A passed build can still contain visual defects \\
CADSmith \citep{cadsmith} & Runtime errors; kernel and visual
discrepancies & Inner debugging, outer geometric refinement & Executable
CAD candidate & Measurements cover only the properties queried \\
Procedura \citep{procedura} & Compilation, mate, and connectivity
checks; fresh diagnosis & Skip noncompiling parts; bounded quality
retries; gate edits & Compiling assembly, potentially with quality
warnings & Quality fallback can admit unresolved defects \\
ChartEditBench protocol \citep{charteditbench} & Failure to render a
predicted turn & Fall back to last renderable state & Executable
conversational context & A requested modification can remain
unapplied \\
RILA \citep{rila} & Execution-aware rendering score & Continue from
historical best & Best scored web implementation & Selection inherits
the score's coverage \\
VIGA \citep{inversegraphics} & Agent chooses trajectory control & Undo
an erroneous action & Earlier scene state & Undo requires recognizing
which action was harmful \\
METAL \citep{metal} & Color, text, and structure thresholds & Stop
refinement or revise & Current chart program & Threshold satisfaction is
metric-specific \\
\bottomrule\noalign{}
\end{tabular}
\end{table}

The main design lesson is to make recovery policy explicit. Latest
candidate, latest executable candidate, and highest-scoring candidate
are different outputs. Reporting which one is returned is necessary to
understand how a refinement loop behaves when improvements are
non-monotonic.

\subsection{Verification: targets, observations, critics, and
stopping}\label{verification-targets-observations-critics-and-stopping}

\subsubsection{Define what evidence is intended to
verify}\label{define-what-evidence-is-intended-to-verify}

Visual-code verification spans at least five targets: execution, visible
appearance, semantic requirements, dynamic behavior, and retained
editability. These targets require complementary observations.
Design2Code combines rendering similarity with element-oriented evidence
and human judgment; ChartMimic distinguishes direct and customized
reconstruction and uses high- and low-level chart metrics
\citep{design2code, chartmimic}. Their evaluations illustrate why an
overall visual score benefits from more specific checks of what was
reconstructed. For localized editing, MT-Web2Code separately examines
fidelity inside the requested region and preservation outside it
\citep{mtweb2code}. A successful change should therefore be assessed
together with the properties that were supposed to remain unchanged.

Native structure creates another target. SLIDEFORGE evaluates both
recovered components and transformed slides, including content
preservation and native editability \citep{slideforge}. An output can
retain a convincing image while losing editable text or chart structure.
Conversely, a rich object graph can preserve structure while producing a
poor rendering. Verification must inspect the delivered representation
and its rendered consequence together; inspecting only an intermediate
HTML preview or only the final screenshot leaves part of that contract
untested.

Behavior expands verification beyond a single output image. RILA checks
action-conditioned states, while ArtifactsBench uses staged screenshots
and checklist judging and discusses limitations for long or
state-dependent interactions \citep{rila, artifactsbench}.
Animation2Code separately evaluates appearance and temporal similarity
in video-to-code reconstruction \citep{animation2code}. The common issue
is observation coverage. A passed check at one state or time applies to
that observation; a broader behavioral claim requires a trajectory or
sampling strategy chosen to exercise the relevant transitions.

\subsubsection{Observation selection is part of
verification}\label{observation-selection-is-part-of-verification}

More images do not necessarily supply more useful evidence.
CAD-Assistant's cross-sections and geometric tools can answer questions
hidden from a surface rendering \citep{cadassistant}. VIGA's observation
skills include camera changes, structural queries, and visibility
control \citep{inversegraphics}. Procedura allows its refinement agent
to choose views that expose the diagnosed defect \citep{procedura}.
These mechanisms make observation selection an action: the verifier can
seek information before proposing a repair. This is especially important
when appearance is ambiguous, as with material-versus-lighting errors or
occluded assembly contacts.

A useful verification sequence therefore moves from the suspected
failure to the observation that can distinguish its causes. For an
overlapping label, inspect the local render and corresponding text
bounds; for an incorrect chart trend, inspect data and transformations;
for a hidden cavity, request geometry or a section; for a nonfunctional
dialog, replay the triggering action. These are diagnostic examples
rather than a single prescribed algorithm. Their shared principle is to
select evidence according to the property being checked instead of
repeatedly applying the same global image critic.

\subsubsection{Critics must produce usable correction
signals}\label{critics-must-produce-usable-correction-signals}

Critic quality includes both judgment accuracy and repair usefulness.
The TikZ verification study analyzes refinement tuples and distinguishes
incorrect feedback from correct feedback that is imprecise,
insufficiently actionable, incomplete, or forgetful of the original
instruction \citep{tikzverification}. This distinction explains why an
apparently capable visual judge can still support a weak editing loop.
Detecting a defect is only one step; the generator must interpret the
feedback, locate the responsible code, and make a change that preserves
the rest of the specification.

Different systems expose different critic outputs. BlenderAlchemy uses
comparative judgment to select among already-rendered alternatives
\citep{blenderalchemy}. METAL supplies visual and code critiques plus
metric-based verification \citep{metal}. DesignAsCode supplies an
improved image as a visual correction target \citep{designascode}. RILA
supplies structured execution-grounded fix instructions \citep{rila}.
Pairwise judgment primarily solves selection; prose critique must
support localization and correction; an image target must be translated
back into structure. Calling all of these ``visual feedback'' hides
their different informational burdens.

Their failure modes are correspondingly different. Pairwise ranking can
prefer a candidate with an attractive but irrelevant change. Prose can
name a real problem without identifying its source. A raster target can
imply a redesign that violates a preservation requirement. A
deterministic predicate can faithfully enforce an incomplete
specification. Combining signals is useful when they address
complementary uncertainty: kernel checks with rendered shape, code
critique with chart appearance, or action outcomes with reached-state
screenshots. Repeating equivalent opinions adds less diagnostic
coverage.

\subsubsection{Decide when to inspect again, revise, or
stop}\label{decide-when-to-inspect-again-revise-or-stop}

Stopping is part of the construction policy. METAL uses color, text, and
overall-structure criteria to trigger early stopping \citep{metal}.
IterCAD predicts explicit REVISE or STOP decisions from target
orthographic views and interaction history containing prior reasoning,
decisions, and code, with a maximum refinement-round limit
\citep{itercad}. The latter is a learned repair-and-termination policy;
its stated decision inputs should not be conflated with fresh rendered
observations after every revision. Procedura uses its critic's remaining
issue severity and repeated lack of progress to distinguish completion
from giving up \citep{procedura}. These policies embody different
notions of sufficiency: measured similarity, learned adequacy, and
resolved diagnostic issues.

The allocation of verification effort is equally consequential.
BlenderGym's budget study shows, within its tested settings, that the
balance between generating alternatives and verifying them changes as
more queries become available \citep{blendergym}. RILA's best-candidate
retention provides a complementary safeguard when later edits regress
\citep{rila}. Together they motivate a budget-sensitive question: is the
next unit of computation better spent proposing a different
construction, obtaining a more discriminating observation, or testing
the current candidate? A fixed number of critique rounds answers none of
these questions by itself.

An effective harness closes three linked correspondences: intent to
editable program units, program versions to observations, and diagnosed
errors to controlled revisions. Workflows govern when those
correspondences are revisited; state preserves them; tools make them
executable; orchestration distributes responsibility; gates protect
accumulated progress; and verification supplies the evidence for
continuing or stopping. Across the surveyed methods, the most
informative advances make one of these correspondences more precise, so
that feedback changes the artifact for an identifiable reason.

\addtocontents{toc}{\protect\newpage}
\section{Optimization: Learning Visual Programs and Editing
Policies}\label{optimization-learning-visual-programs-and-editing-policies}

Visual program generation requires learning two related mappings: from
observations or requirements to an executable construction, and from an
imperfect construction to a useful revision. The first mapping supplies
an initial artifact; the second determines whether additional evidence
can improve it. Their supervision differs. A screenshot--code pair
identifies one construction compatible with an image, whereas a
correction example must specify the current state, the discrepancy, the
permitted operation, and the desired successor. A model trained only on
successful final programs has little direct evidence about diagnosing an
intermediate failure or deciding that further modification is
unnecessary.

This section examines how these capabilities are acquired, from
representation design and executable data construction to alignment,
supervised learning, reinforcement learning, and experience reuse. The
progression is functional rather than a mandatory training recipe.
DeepCAD learns a latent distribution over construction sequences;
StarVector learns image- or text-conditioned SVG; MM-ReCoder trains
chart correction; and SceneCraft updates a library of spatial functions
\citep{deepcad, starvector, mmrecoder, scenecraft}. These systems
optimize different objects. A useful account must identify whether an
update changes model parameters, a generated program, a reusable
library, or retrieved context.

For a common notation, let \(x\) contain the task specification and
available observations, \(p\) denote a visual program, and
\(\mathcal R(p;e,z)\) its execution under environment \(e\) and
observation condition \(z\). Assets and data are included in \(e\). A
generation policy predicts \(p\sim\pi_\theta(\cdot\mid x)\); an editing
policy predicts an action \(a_t\sim\pi_\theta(\cdot\mid x,p_t,h_t)\),
where \(h_t\) contains available feedback and history. Applying \(a_t\)
produces \(p_{t+1}\). An action may replace the whole program, modify a
structured field, or stop. This notation is our analytical framework,
not a claim that every surveyed method implements the same interface.

\begin{figure}[t]
\centering
\pandocbounded{\includegraphics[width=\linewidth]{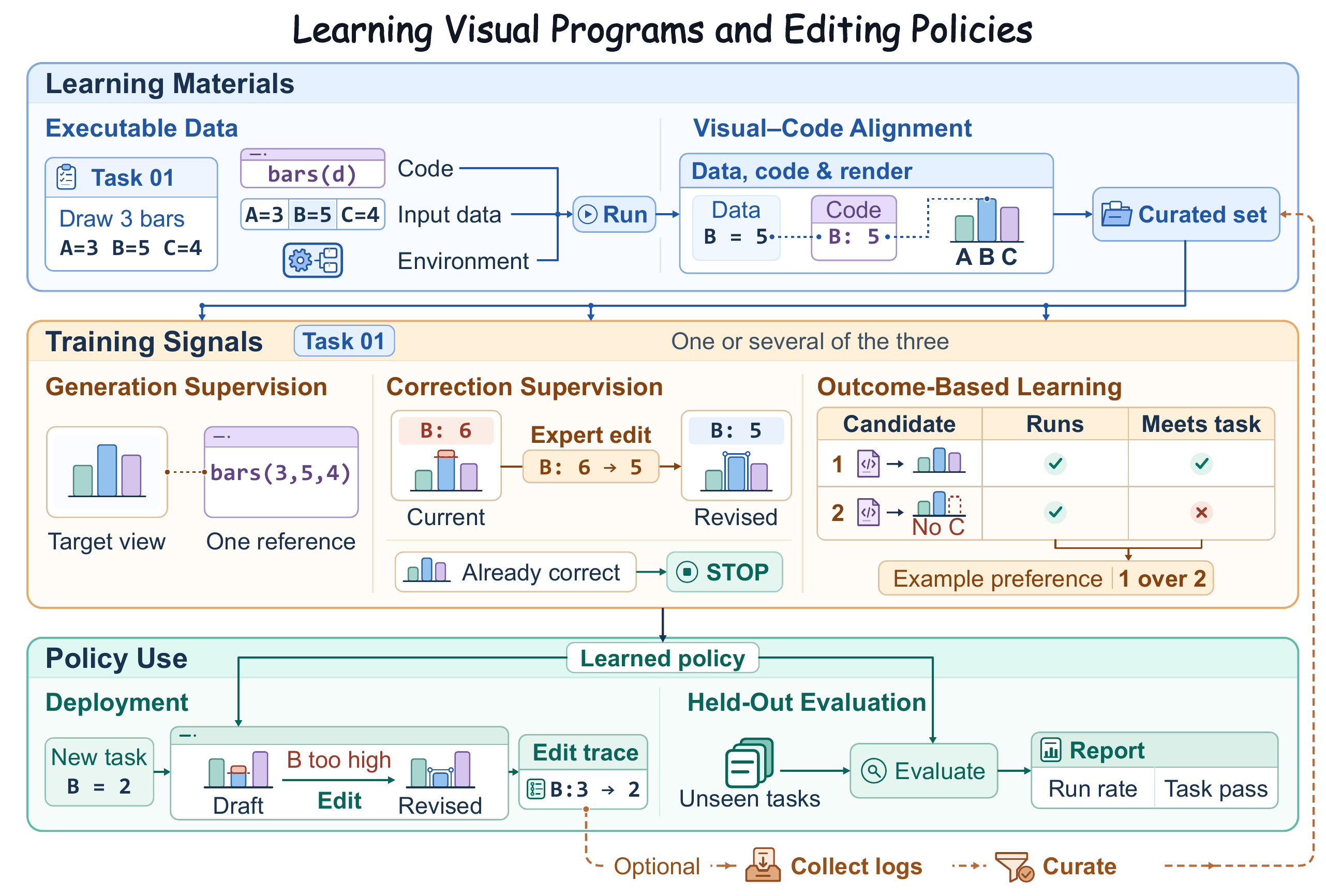}}
\caption{\textbf{Learning visual programs and editing policies.} Executable data,
visual--code alignment, initial generation, correction, and
outcome-based learning provide different supervision. The return arrow
refers to separately collected deployment experience; held-out
evaluation remains separate from future training data. The stages
organize a design space rather than a mandatory recipe
\citep{starvector, detikzify, viscoder2, viscodex, mmrecoder, itercad}.}\label{fig:11_optimization}
\end{figure}

Figure~\ref{fig:11_optimization} locates the different supervision stages relative to
executable examples and deployment.

\subsection{Architectural and representation
choices}\label{architectural-and-representation-choices}

The output language determines both the hypothesis space and the errors
a learner must resolve. In pix2code, a convolutional image encoder and
recurrent language components predict a compact interface DSL, which a
compiler translates into platform-specific code. The DSL models layout,
components, and their relationships while excluding actual label text.
This restriction makes screenshot-to-sequence learning tractable, but
also defines what its learned mapping can recover \citep{pix2code}.
By contrast, Learning to Infer Graphics Programs separates image
interpretation from higher-level synthesis: a neural model proposes
drawing primitives, and a synthesis procedure recovers loops, variable
bindings, and conditionals. The distinction between a primitive
specification and the program that generates it allows repeated visual
structure to become repeated computation
\citep{graphicsprograms}.

ShapeAssembly and DeepCAD expose different three-dimensional
construction biases. ShapeAssembly represents hierarchical arrangements
of cuboid proxies using attachment, reflection, and translation
operations. Programs extracted from part graphs train a hierarchical
sequence variational autoencoder; its decoder recursively constructs
subprograms and predicts commands and their arguments. DeepCAD instead
normalizes and quantizes sketch-and-extrude command parameters into a
common sequence representation, trains a Transformer autoencoder with
command and parameter reconstruction losses, and learns a generative
distribution in its latent space. ShapeAssembly emphasizes part
relations and hierarchy; DeepCAD emphasizes ordered modeling operations.
Neither representation is simply a serialization of arbitrary Blender
code, and their learned latent spaces should be interpreted relative to
the operations they support
\citep{shapeassembly, deepcad}.

Modern image-to-code models reuse pretrained visual and language
representations, but their interfaces still matter. StarVector maps
image features through an adapter into a code language model and
predicts SVG tokens directly, including primitives beyond generic paths.
Image and text conditioning provide two routes to the same output
language. DeTikZify similarly joins a vision encoder to a code model,
but its text-rich scientific figures motivate OCR-capable visual
features and its TikZ output requires knowledge of a macro language. It
concatenates adjacent patch embeddings to shorten the visual prompt
before projecting them into the language embedding space
\citep{starvector, detikzify}. These
choices trade spatial information, input length, and prior code
competence; the source studies do not establish a universal best
architecture across visual languages.

Table~\ref{tab:opt_interfaces} compares the resulting optimization interfaces. Representation
is consequential even when no model is trained. aDSL supplies geometric
primitives, Boolean operations, hierarchical assets, and relational
placement operators to a training-free agent. Specifying anchor
alignment can replace repeated numerical coordinate reasoning. Thinking
in Blender instead stages inverse graphics into scene initialization,
object modeling, materials, composition, and lighting, using
generator--verifier interaction within stages. Its experiments retain
the same underlying VLM without task-specific fine-tuning
\citep{adsl, thinkingblender}. Both
systems illustrate how a representation or execution workflow can reduce
the burden placed on a learned policy. Their refinement should not be
counted as additional parameter training.

\begin{table}[t]
\centering
\caption{\textbf{Representation determines the optimization interface.}
The table distinguishes learned generators from designed interfaces and
inference procedures; it is not a performance ranking.}\label{tab:opt_interfaces}
\footnotesize
\setlength{\tabcolsep}{4pt}
\begin{tabular}{@{}
  >{\raggedright\arraybackslash}p{(\linewidth - 6\tabcolsep) * \real{0.2500}}
  >{\raggedright\arraybackslash}p{(\linewidth - 6\tabcolsep) * \real{0.2500}}
  >{\raggedright\arraybackslash}p{(\linewidth - 6\tabcolsep) * \real{0.2500}}
  >{\raggedright\arraybackslash}p{(\linewidth - 6\tabcolsep) * \real{0.2500}}@{}}
\toprule\noalign{}
\textbf{Method and domain} & \textbf{Predicted or optimized object} & \textbf{Learning or search mechanism} & \textbf{Consequence for subsequent modification} \\
\midrule\noalign{}

pix2code; interfaces \citep{pix2code} & Tokens in a restricted layout
DSL & End-to-end image-conditioned next-token supervision & Components
and nesting are represented; actual label strings are outside the
modeled target. \\
Graphics-program inference; drawings \citep{graphicsprograms} &
Primitive specification followed by a higher-level program & Neural
perception, stochastic inference, and learned synthesis search & Loops
and shared structure support coherent extrapolation. \\
ShapeAssembly; shape structures \citep{shapeassembly} & Hierarchical
part-assembly programs & Hierarchical sequence VAE trained on extracted
programs & Attachments and symmetry expose relational controls over
proxy geometry. \\
DeepCAD; solid modeling \citep{deepcad} & Normalized command and
parameter sequences & Transformer autoencoding followed by latent
generative modeling & Editing operates within the supported construction
vocabulary. \\
StarVector; SVG \citep{starvector} & SVG source tokens & Conditional
autoregressive learning from image/code and text/code pairs & Multiple
SVG primitive types remain expressible in source. \\
DeTikZify; scientific figures \citep{detikzify} & TikZ programs &
Multimodal alignment and supervised code learning; separate inference
search & Compilation and rendered similarity guide candidate
exploration. \\
OmniManim; animation \citep{omnimanim} & Object boxes across sparse
keyframes & Learned layout denoising with spatial and interpolation
constraints & Spatial plans provide an intermediate target for code
generation and repair. \\
aDSL; procedural assets \citep{adsl} & Hierarchical geometry with
relational operators & Designed language plus training-free agent
refinement & Spatial constraints can be edited as relations rather than
isolated coordinates. \\
\bottomrule\noalign{}
\end{tabular}
\end{table}

Differentiable rendering supplies another interface. DiffVG propagates
raster-space objectives to vector parameters after appropriate pixel
prefiltering, enabling curve fitting, image-guided vector editing, and
generative learning from raster supervision \citep{diffvg}. For a fixed
differentiable parameterization \(p(\phi)\), a reconstruction objective
can take the form

\[\begin{aligned}
\mathcal L_{\mathrm{render}}(\phi)
&=\mathbb E_{z\sim q}\!\left[d\!\left(\mathcal R(p(\phi);e,z),y_z\right)\right]\\
&\quad+\lambda\Omega(\phi).
\end{aligned}\]

Here \(y_z\) is the target observation and \(\Omega\) a chosen
regularizer. This generic formulation separates fitting continuous
parameters from discovering discrete program structure. A gradient can
reposition an existing curve; introducing a missing loop, data binding,
or semantic group requires an appropriate structural mechanism.
Consequently, raster supervision and source supervision are
complementary choices about what is observable and what is editable.

The rendering boundary also determines how a generated structure is
checked. DeTikZify's inference search treats partial TikZ programs as
tree states, completes candidates, and uses compilation and rendered
evidence to guide further exploration. StarVector samples alternative
SVG outputs and ranks them using rendered similarity
\citep{detikzify, starvector}. These
procedures can improve the delivered artifact without changing the
conditional generator. They also create potential future training
examples, but a selected program becomes training evidence only after it
is retained, assigned an appropriate target or reward, and used in an
update. This distinction prevents search budget from being mistaken for
acquired competence.

\subsection{Data and executable environment
synthesis}\label{data-and-executable-environment-synthesis}

Executable representations offer a direct route to paired data: obtain a
program, execute it, and retain the resulting observation. The difficult
decisions concern which programs enter the collection, which
dependencies are reconstructed, and which failures are filtered away.
Table~\ref{tab:data_routes} links each construction route to the
supervision it provides and the provenance information needed to
check for data leakage.
pix2code synthesizes interface examples within its DSL, making source
targets available by construction \citep{pix2code}, while WebSight
scales synthetic HTML--screenshot pairing for multimodal web models and
UICoder filters generated UI code through automated compilation and
visual-feedback loops during finetuning
\citep{laurencon2024websight, wu2024uicoder}. StarVector
harvests SVG source, removes duplicates and unsuitable renderings,
creates textual descriptions, and performs transformations during
rasterization. Its image--source pairs preserve the connection between
geometric changes and the rendered input \citep{starvector}.
Synthetic coverage is therefore partly a property of the generator or
collection grammar, not merely the number of images.

DeTikZify uses a different combination of evidence. DaTikZ contains
compilable figure programs from repositories, TeX community material,
and scientific papers. MetaFig supplies figure--text associations for
alignment even when source code is unavailable. SketchFig supplies human
figure--sketch pairs used to adapt an image transformation model, which
produces synthetic sketches during code training. The study also
withholds the associated answer code for a subset of evaluation sketches
\citep{detikzify}. This construction separates three supervision
roles: visual semantics, executable reconstruction, and robustness to
imperfect drawings. Combining them does not make their labels
interchangeable.

VisCoder2 illustrates the work required to turn repository code into
usable execution supervision. It filters for visualization libraries,
extracts standalone blocks, introduces mock inputs where needed, and
executes candidates in isolated notebook environments. Retained examples
must execute and produce acceptable image files. Instructions describe
the programming setup, data or visual elements, output, and style. The
training corpus also includes general multi-turn coding dialogues with
execution feedback \citep{viscoder2}. This produces broad language
coverage, but the reconstructed data must be tracked: a runnable plot
with substituted inputs supports learning a plotting pattern, whereas
reproducing the original scientific computation would require the
original data and transformations.

Filtering also determines which errors a learner encounters. StarVector
removes blank renderings, and VisCoder2 retains successful executable
examples after runtime validation
\citep{starvector, viscoder2}. Such
filtering is appropriate for learning valid initial outputs. A
correction corpus has a different requirement: some unsuccessful states
must remain, together with their diagnostics and successful successors.
IterCAD deliberately constructs executable geometric errors, while
MM-ReCoder includes the distinction between an error response and a
rendered chart
\citep{itercad, mmrecoder}. The
relevant unit is therefore a state transition with a reason for change,
rather than a clean example plus arbitrary textual corruption.

Environment synthesis becomes more explicit when the target is
interactive. WebVIA constructs controlled webpages from templates and
specifications. An exploration agent observes screenshots and DOM trees,
proposes actions, and verifies whether those actions induce meaningful
state changes. The resulting interaction graphs condition code
generation. The exploration policy is trained on action-generation and
transition-verification examples, while its UI2Code model is trained on
graph--code pairs \citep{webvia}. A screenshot collection alone
could omit the action that connects two states; this pipeline retains
that causal interface as supervision. Coverage nevertheless follows the
interactions discovered and verified by the exploration process.

In three dimensions, Infinigen provides procedural rules, assets,
rendering, and access to geometric annotations, including depth and
instance information. It also transpiles Blender node graphs into Python
\citep{infinigen}. These are concrete ingredients for
executable environment construction. Using them to train a visual-code
editor on controlled interventions is a research opportunity, rather
than a result established by Infinigen's stereo-vision experiments. A
proposed intervention dataset could vary one procedural parameter,
preserve the others, and store the source change together with multiple
views and geometric annotations.

\begin{table}[t]
\centering
\caption{\textbf{Executable data construction routes.} Construction and
supervision columns describe source methods. The final column gives this
paper's recommended provenance controls, not controls asserted to be
implemented by every source.}\label{tab:data_routes}
\footnotesize
\setlength{\tabcolsep}{4pt}
\begin{tabular}{@{}
  >{\raggedright\arraybackslash}p{(\linewidth - 6\tabcolsep) * \real{0.2500}}
  >{\raggedright\arraybackslash}p{(\linewidth - 6\tabcolsep) * \real{0.2500}}
  >{\raggedright\arraybackslash}p{(\linewidth - 6\tabcolsep) * \real{0.2500}}
  >{\raggedright\arraybackslash}p{(\linewidth - 6\tabcolsep) * \real{0.2500}}@{}}
\toprule\noalign{}
\textbf{Data route} & \textbf{Concrete construction} & \textbf{Supervision actually available} & \textbf{Essential provenance boundary} \\
\midrule\noalign{}

Program-first rendering & pix2code synthesis; StarVector source
rasterization \citep{pix2code, starvector} & Source plus rendered
appearance; augmented image/code pairs & Split by source families and
retain augmentation ancestry, not only final image hashes. \\
Mixed figure resources & DeTikZify's figure/text, figure/code, and
sketch resources \citep{detikzify} & Different resources supervise
alignment, decoding, and sketch robustness & Trace paper, repository,
and question/answer lineage across resources. \\
Executable repository reconstruction & VisCoder2's extraction, mock-data
insertion, execution, and instruction generation \citep{viscoder2} &
Runnable code, rendered output, and synthesized instruction & Record
substituted inputs and distinguish recovered code from teacher
rewriting. \\
Interactive environment exploration & WebVIA's synthetic pages and
verified interaction graphs \citep{webvia} & States, action transitions,
and teacher-produced implementation targets & Separate templates and
interaction families across development and evaluation. \\
Semantic corruption & IterCAD's ShapeSpec perturbations and stopping
examples \citep{itercad} & Executable wrong states, repair descriptions,
corrected targets, and STOP labels & Keep all corruptions of one
underlying design within a split. \\
Teacher-guided design planning & DesignAsCode's design metadata and
teacher-generated plans \citep{designascode} & Instructions, grouping,
typography, and asset descriptions & Track originating designs and
teacher outputs independently of rendered variants. \\
\bottomrule\noalign{}
\end{tabular}
\end{table}

Leakage can arise through several distinct paths. Re-rendering,
recoloring, or sketchifying one source does not create an independent
test design. A teacher can regenerate code whose layout remains close to
its seed. Model-selection feedback can also couple a benchmark to
training decisions even without copying its examples. RRVF explicitly
uses part of ChartMimic's original test collection for training and
evaluates on the retained smaller subset; this must accompany
comparisons with systems evaluated under other splits
\citep{rrvf}. VisCodex reports selecting its smaller
model's merge coefficient using MMCode performance \citep{viscodex}.
These are protocol facts, not evidence of undisclosed contamination.
They motivate source-family separation, declared development sets, and
records of both sample ancestry and selection decisions.

\subsection{Pretraining, multimodal alignment, and
mixtures}\label{pretraining-multimodal-alignment-and-mixtures}

Visual-code specialization starts with the competence already present in
the backbone. A model may recognize a diagram yet lack TikZ syntax, or
generate valid Python while missing a small axis label. DeTikZify
addresses this division through staged alignment: it first trains the
connector on figure--text data with the visual encoder and language
model frozen, then unfreezes the language model for figure-to-TikZ
learning while retaining the frozen visual encoder
\citep{detikzify}. Its use of code models with TeX exposure makes
the prior program distribution relevant before task-specific supervision
begins. The alignment stage teaches the language model's interface to
accept visual evidence; the later stage teaches what executable response
that evidence should induce.

StarVector uses conditional next-token learning to connect image or text
prefixes to SVG sequences. The same output objective accommodates
different conditioning modalities while retaining the SVG vocabulary,
rather than reducing every graphic to an undifferentiated curve list
\citep{starvector}. In a simplified shared notation,

\[\mathcal L_{\mathrm{code}}(\theta)=-\mathbb E_{(x,p)\sim D}\sum_{j=1}^{|p|}\log\pi_\theta(p_j\mid p_{<j},x).\]

This objective rewards the observed source sequence. It does not
marginalize over all programs with the same rendering. Consequently,
equivalent construction orders, alternative grouping, and redundant
style declarations can yield different token losses despite similar
visual outcomes. Canonicalization can reduce accidental variation, but
aggressive normalization can remove precisely the reusable structures an
author wishes to preserve. ShapeAssembly's canonical program extraction
and DeepCAD's common command representation show how representation
engineering can make this supervision more consistent
\citep{shapeassembly, deepcad}.

VisCodex offers a parameter-transfer alternative to building the
multimodal mapping from scratch. It combines task vectors from a
vision-language backbone and a coding model in the language component
while retaining the visual encoder and projector. In the paper's
notation, the initialization has the form

\[\begin{aligned}
\theta_{\mathrm{merge}}
&=\theta_{\mathrm{base}}+\lambda(\theta_{\mathrm{vlm}}-\theta_{\mathrm{base}})\\
&\quad+(1-\lambda)(\theta_{\mathrm{code}}-\theta_{\mathrm{base}}).
\end{aligned}\]

The merged model is subsequently instruction-tuned on McD, which mixes
enhanced webpage examples, chart--code pairs, image-augmented
programming questions, and algorithmic code \citep{viscodex}.
This is a concrete attempt to retain coding competence while acquiring
visual-code specialization. Its ablations compare merging with omission
of merging and with backbone replacement; those comparisons are more
informative about the initialization than a cross-paper comparison
against unrelated architectures.

Mixtures also determine which behaviors remain likely. VisCoder2
combines visualization examples with multi-turn code-feedback dialogues,
whereas VisCodex includes algorithmic tasks alongside visual tasks
\citep{viscoder2, viscodex}. These
choices target different retention problems: responding to runtime
feedback and preserving general coding ability. A useful abstract
objective is
\(\mathcal L_{\mathrm{mix}}=\sum_d\alpha_d\mathbb E_{D_d}[\mathcal L_d]\),
with explicit domain weights \(\alpha_d\). The formula describes a
design space; it does not imply that either paper learns optimal mixture
weights. For visual editing, mixture analysis should additionally
distinguish initial synthesis, modification of valid code, crash repair,
and preservation of unaffected requirements. A corpus dominated by
reconstruction can conceal weak correction behavior even when its
average token loss improves.

\subsection{Supervised instruction, editing, and correction
training}\label{supervised-instruction-editing-and-correction-training}

The key change from generation supervision to editing supervision is the
distribution of input states. An editor receives a program that may
already satisfy most requirements. A suitable training tuple therefore
contains \((x,p_t,f_t,a_t^*)\), with feedback \(f_t\) and an expert
successor action. A generic supervised objective is

\[\mathcal L_{\mathrm{edit}}=-\mathbb E_D\log\pi_\theta(a_t^*\mid x,p_t,f_t,h_t).\]

The action space must make termination representable if stopping is part
of deployment. Supervising only corrected final code leaves the policy
without explicit positive examples of preserving an already adequate
state. Furthermore, a teacher's successful correction does not expose
the student to every erroneous state the student will create.

IterCAD addresses the first issue through structured state synthesis. It
converts correct CadQuery programs into ShapeSpec representations and
perturbs body- and modifier-level attributes to obtain executable but
geometrically inconsistent states. Validity filtering removes degenerate
or unchanged cases. These states are paired with repair descriptions and
correct targets; correct or semantically equivalent states supply STOP
supervision. Training proceeds from initial drafts, to revise-or-stop
examples, to trajectory-level reinforcement learning
\citep{itercad}. Importantly, the inference state described
in the paper contains target orthographic views and previous reasoning,
decisions, and code. It should not be described as a system that
necessarily receives a fresh rendered comparison after every revision.

MM-ReCoder exposes a complementary failure of single-turn
specialization. After chart--code SFT, its model frequently repeats the
first answer when asked to correct it. The authors therefore generate
two-turn teacher trajectories and retain those with sufficient measured
improvement for a second cold-start stage. At execution time, a
successful program returns its rendered chart; an unsuccessful one
returns an error. Both become contexts for the next response
\citep{mmrecoder}. This construction teaches the response
format and corrective behavior before RL. It also makes clear why crash
repair and visual refinement need separate analysis: an execution error
identifies a different problem from a valid chart with wrong values or
overlapping labels.

WebVIA's supervision places some of this burden upstream. Its
exploration model learns both to propose interactions and to recognize
meaningful transitions, while the implementation model learns from
multiple states and their graph. The target code is generated by a
teacher from the exploration traces rather than copied directly from the
original template \citep{webvia}. This is a form of
observation-conditioned reconstruction supervision: the training target
is aligned to what the model actually sees. Yet unobserved interactions
remain underdetermined, so testing a new workflow is distinct from
matching the supplied states.

DesignAsCode transfers a different intermediate competence. Teacher
models inspect design renderings and metadata to produce user
instructions, layout reasoning, element groupings, typography
specifications, and image-layer prompts. A smaller planner is fine-tuned
on these targets. Its plan then guides asset acquisition and HTML/CSS
composition, followed by visual reflection
\citep{designascode}. Thus the trained module learns how to
organize a design before implementation. Treating the entire pipeline as
either fully trained or entirely prompting-based would obscure the
actual allocation of learning.

OmniManim demonstrates that supervised improvement need not be confined
to language-model weights. Its Vision Agent predicts sparse keyframe
layouts with a learned denoising model conditioned on object information
and a coarse spatial prior. Training combines denoising and box
regression with overlap, relation, boundary, and interpolation
constraints. The interpolation term penalizes collisions between
adjacent keyframes, including cases in which both endpoints are
acceptable \citep{omnimanim}. This directly encodes a temporal
property into an intermediate spatial objective. The code generator
subsequently realizes the layout; faithful realization and coverage of
all animation frames remain separate concerns.

Together these methods identify concrete curriculum units: learn an
initial construction, learn to recognize a deficient state, learn an
appropriate revision, and learn when to stop. They also show why ``more
instruction data'' is underspecified. Additional correct programs,
teacher repair dialogues, explicit stopping examples, and geometric
layout constraints each alter a different conditional distribution.

\subsection{Preference, reward, and reinforcement
learning}\label{preference-reward-and-reinforcement-learning}

\begin{figure}[t]
\centering
\pandocbounded{\includegraphics[width=\linewidth]{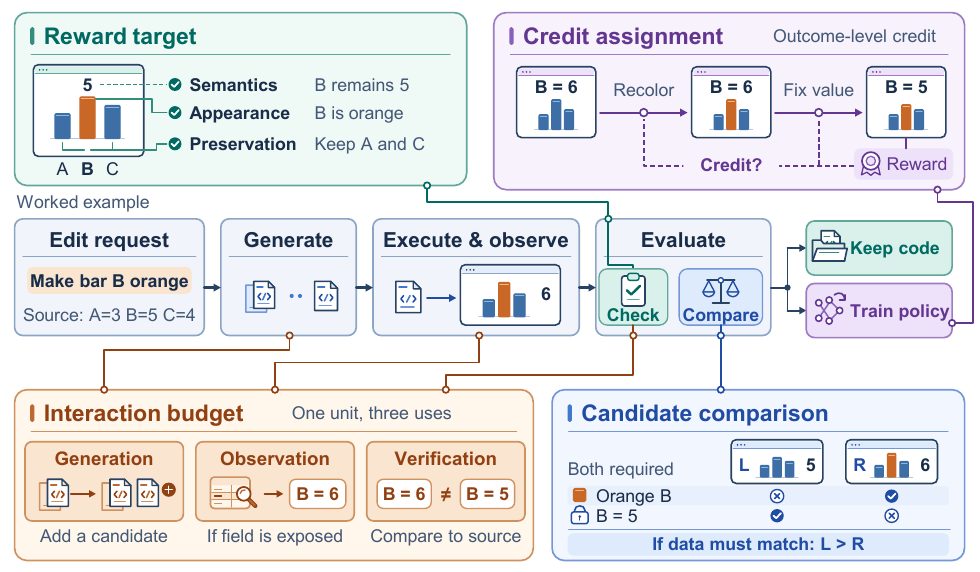}}
\caption{\textbf{Four coupled choices when learning or selecting from rendered
outcomes:} the reward target, assignment of credit, comparison of
candidates, and allocation of interaction budget. Neither candidate
satisfies both requirements. When the data must be preserved, L is the
better starting point for repair because it retains the value of bar~B.
The cited methods illustrate individual choices. The drawings and
budget segments are schematic
\citep{refinesvg, omnidiagram, mmrecoder, webgenagent, ui2coden, blendergym}.}\label{fig:12_learning_signals}
\end{figure}

Figure~\ref{fig:12_learning_signals} separates the reward, credit, selection, and budget choices
that shape learning from visual outcomes.

Execution makes candidate outcomes available for both inference
selection and parameter learning. BlenderAlchemy generates program
edits, executes candidates, and uses a visual evaluator in a tournament
that also includes the current best state. It alternates local numerical
tweaks with larger structural changes \citep{blenderalchemy}. The
comparison unit is a pair of rendered candidate states judged against
the user's intent and available reference imagery. The outcome
determines which state survives the search; it updates the working
program and search state, not generator or evaluator parameters. The
preference therefore improves the current artifact through
inference-time selection.

IntroSVG instead turns rendered outcomes into an offline preference
dataset for parameter learning. It first supervises a unified model on
direct SVG generation, correction of failed drafts, and
image-conditioned critique. Its SFT model then generates several SVG
candidates for each text prompt. GPT-4o scores the rendered outputs, and
pair construction prioritizes renderable candidates over failures; among
renderable candidates, a sufficiently higher evaluator score determines
the winner \citep{introsvg}. The supervisory unit is a
tuple \((x,p_w,p_l)\) containing one generation prompt and the preferred
and dispreferred SVG programs. The rendering supplies the preference
label, while the update changes the likelihoods of the corresponding
source sequences.

Writing
\(\ell_\theta(p\mid x)=\log\pi_\theta(p\mid x)-\log\pi_{\mathrm{ref}}(p\mid x)\),
IntroSVG's DPO objective is

\[\begin{aligned}
\delta_\theta&=\ell_\theta(p_w\mid x)-\ell_\theta(p_l\mid x),\\
\mathcal L_{\mathrm{DPO}}
&=-\mathbb E_{(x,p_w,p_l)\sim D_{\mathrm{pref}}}\log\sigma(\beta\delta_\theta).
\end{aligned}\]

Both the trainable policy and frozen reference start from the SFT model.
DPO targets generation prompts and updates the policy parameters; it
does not introduce a separate critique-training objective at this stage.
Because generation and critique share a model, their parameters are not
isolated by this prompt-level distinction. During subsequent inference,
the resulting model alternates generation, rendered critique, and
correction through different prompts \citep{introsvg}.
Offline preference learning and online refinement are thus separate
mechanisms within one system.

UI2Code\(^N\) uses relative comparisons to construct
reinforcement-learning rewards. For a shared UI input context, its
Relative Visual Policy Optimization (RVPO) samples a group of code
candidates, renders them, and compares their visual outcomes against the
target UI. Candidate win counts become scalar rewards, with
failed-render penalties and, during polishing, a comparison against the
previous reference candidate before tournament admission \citep{ui2coden}. The supervisory unit is a sampled candidate
group and its per-candidate rewards, rather than a fixed dataset of
preferred/dispreferred source pairs. GRPO normalizes rewards within the
group and updates the code-generation policy through a clipped surrogate
objective; the reported formulation omits KL regularization \citep{ui2coden}. The reward uses target and candidate renderings
rather than a paired reference implementation.

These methods place visual preference at three different points:
BlenderAlchemy selects an artifact, IntroSVG fits relative source
likelihoods against a frozen reference, and UI2Code\(^N\) turns
tournament outcomes into policy-gradient advantages. Relative ranking
reduces dependence on an absolute scoring scale, but its meaning still
depends on the candidate pool and the evaluator's visual access. In
particular, selecting the better rendering does not identify the source
operation that caused the improvement; correction learning must connect
that outcome to the actions available in the representation.

A trajectory formulation expresses what RL adds:

\[\begin{aligned}
J(\theta)&=\mathbb E_{\tau\sim\pi_\theta}[R(\tau)],\\
\tau&=(p_0,a_0,f_1,p_1,\ldots,p_T).
\end{aligned}\]

The reward can evaluate the terminal artifact, intermediate progress,
execution validity, or stopping behavior. These choices change credit
assignment. Final similarity alone does not distinguish a strong initial
draft from a trajectory that first makes, then repairs, severe mistakes;
rewarding every tool call can encourage unnecessary interaction. The
environment determines which trajectories can be sampled and how
expensive each judgment is.

RRVF trains a reasoning--rendering--feedback loop using GRPO. The policy
generates code for a tool call, receives natural-language discrepancies
from a separate visual assessor, and eventually produces a final answer.
Its reward combines a visual judge's similarity score, format and
executability terms, and a capped incentive for successful tool use.
Chart code is rendered through plotting libraries; webpages are rendered
in a browser \citep{rrvf}. The claim of learning from images
concerns the absence of paired reference-code labels for the principal
task supervision. The system still relies on pretrained models, a visual
feedback provider, executable tools, and a cold-start procedure. These
resources are part of the learning mechanism.

MM-ReCoder makes reward composition and rollout structure explicit. Its
rule-based chart reward extracts chart type, layout, text, and color by
instrumenting plotting operations and compares them with reference-code
outputs. A model-based reward separately judges visual and semantic
similarity, including data and clarity. Figure 3 in MM-ReCoder gives a
concrete reason to combine them: overlapping text can still obtain the
maximum rule-based score \citep{mmrecoder}. An element inventory
therefore provides precise supervision for selected attributes while
missing their spatial adequacy. A visual judge broadens coverage, but
introduces learned preferences and additional computational cost.

RRVF and MM-ReCoder consequently differ in more than their optimizers.
RRVF can derive its main similarity signal from a target image and a
generated rendering. MM-ReCoder's instrumented reward additionally uses
the reference implementation to recover comparable chart attributes
\citep{rrvf, mmrecoder}. The
latter offers a more structured signal when source code exists, while
the former applies to image collections without paired implementation
labels. A fair comparison must account for this information difference
as well as the feedback model and rendering budget. Replacing a
source-dependent reward with a visual judge changes both the available
supervision and the errors that training can detect.

For correction credit assignment, MM-ReCoder first samples one shared
initial answer and generates several revisions from that same state.
Only the revision is optimized during this stage. It subsequently
optimizes complete two-turn trajectories. Group-relative advantages can
be summarized as

\[A_i=\frac{R_i-\overline R}{\operatorname{std}(R_1,\ldots,R_G)+\epsilon}.\]

The expression is a stabilized schematic of the relative normalization
used in these GRPO-based methods. Holding the initial answer fixed makes
the comparison among revisions more directly about correction quality;
independently sampled full trajectories also vary initial-draft quality.
MM-ReCoder evaluates these rollout choices and reports using final-turn
reward in its selected configuration \citep{mmrecoder}. This is
a specific response to credit assignment in short visual-code
trajectories, rather than evidence that arbitrary long-horizon authoring
has been solved.

ManimTrainer, the training pipeline of Silva et al., combines SFT with
GRPO using code similarity and temporally aligned visual similarity to
reference animations. Its updates train LoRA adapters while the
quantized base model remains frozen \citep{manimtrain}. The same study calls its separate inference
pipeline ManimAgent: renderer feedback and optional API documentation
guide code repair during deployment \citep{manimtrain}. This
distinction locates acquired behavior in adapter parameters and
runtime-assisted correction in the inference procedure; it also
separates both from the episodic-memory ManimAgent discussed below.

IterCAD extends the decision space to learned termination. Its reward
combines terminal geometric quality with format, syntax, and decision
terms, and evaluates the effective final code even when a terminal STOP
action supplies no replacement program \citep{itercad}. That
definition matters: otherwise a correct stopping action could be scored
as an empty output. Table~\ref{tab:opt_contrasts} collects within-paper contrasts that
constrain how training benefits should be interpreted.

\begin{table}[t]
\centering
\caption{\textbf{Within-study contrasts relevant to optimization.}
Values retain each paper's reported scale; IterCAD reports IoU and
execution as percentages.}\label{tab:opt_contrasts}
\footnotesize
\setlength{\tabcolsep}{4pt}
\begin{tabular}{@{}
  >{\raggedright\arraybackslash}p{(\linewidth - 4\tabcolsep) * \real{0.3333}}
  >{\raggedright\arraybackslash}p{(\linewidth - 4\tabcolsep) * \real{0.3333}}
  >{\raggedright\arraybackslash}p{(\linewidth - 4\tabcolsep) * \real{0.3333}}@{}}
\toprule\noalign{}
\textbf{Source and controlled setting} & \textbf{Source-checked contrast} & \textbf{Interpretation supported by the comparison} \\
\midrule\noalign{}

VisCodex-8B; merging ablation, Table 2 \citep{viscodex} & ChartMimic
low-/high-level scores are 74.8/74.1 with merging and 73.4/70.6 without
it; Design2Code scores are 90.1/90.9 and 89.6/90.7. & Merging
contributes under this training setup, with different effect sizes
across reported metrics. These are not cross-domain calibrated gains. \\
MM-ReCoder's off-the-shelf Qwen3-VL-8B analysis; §3.2 and Tables 1, 3
\citep{mmrecoder} & From the first to second turn, execution rises from
74.8 to 85.5 and low-level score from 65.1 to 66.6. On cases executable
in both turns, the paper reports a negative mean score change. &
Aggregate improvement can accompany deterioration on already-renderable
charts; execution recovery and visual correction require separate
denominators. \\
IterCAD with Qwen3.5-9B; CADExpert, Table 3 \citep{itercad} & Stage I
alone gives 57.42 IoU; Stages I+II give 54.46 in one turn and 60.40 with
multi-turn inference. & Adding correction supervision does not by itself
ensure better one-pass generation; the deployment mode changes how the
learned behavior is used. \\
IterCAD with Qwen3.5-9B; all three training stages, Table 3
\citep{itercad} & One-turn versus multi-turn inference gives 89.91
versus 91.61 IoU and 98.51 versus 99.33 execution. & The reported final
capability combines parameter training with iterative deployment; its
score is not attributable to either component alone. \\
\bottomrule\noalign{}
\end{tabular}
\end{table}

Reward design also encounters inverse ambiguity. Several programs may
render similarly while encoding different data, object relationships, or
interaction logic. A chart judge cannot reliably recover an unavailable
source dataset from pixels, and one camera does not expose every solid
feature. For editing, a proposed reward should distinguish requested
change from retained requirements, for example
\(R=\alpha R_{\mathrm{target}}+\beta R_{\mathrm{preserve}}+\gamma R_{\mathrm{exec}}-\eta C\).
This is a research formulation, not a reward implemented uniformly by
the cited systems. Hard validity requirements may be better treated as
constraints than compensable terms. Matched preference pairs would
likewise need to hold task state and observation conditions fixed and
explain whether a preference concerns fidelity, readability, edit
locality, or functionality.

\subsection{Distillation and reusable
abstractions}\label{distillation-and-reusable-abstractions}

Distillation can transfer an implementation, an intermediate decision,
or a strategy for finding implementations. These targets have different
information content. DesignAsCode distills planning from design metadata
and rendered examples; WebVIA uses teacher-generated code conditioned on
explored states; MM-ReCoder uses filtered teacher corrections for cold
start
\citep{designascode, webvia, mmrecoder}.
Each yields concrete supervised targets. None should automatically be
relabeled as on-policy distillation: teacher-generated examples need not
follow the student's evolving state distribution.

For visual-code editing, a useful proposed extension is to let the
student generate an intermediate program, ask a teacher to diagnose that
specific state, and train on an accepted correction. The teacher might
supply a replacement, a localized edit, or a stop decision. Its access
must be recorded: reference code, hidden geometry, and original data can
make a teacher's correction easier than the student's inference problem.
A training target remains useful when produced with privileged
information, but the student's observable input must still support the
action being learned. The reviewed methods motivate this direction
without establishing a mature general on-policy distillation pipeline
across visual domains.

DreamCoder supplies a deeper precedent for transferring search into
reusable knowledge. During waking, a recognition model guides synthesis
of programs that solve tasks. One sleep phase abstracts recurring
fragments into library primitives; another trains recognition using
solved tasks and generated ``fantasy'' tasks. The learned library
changes the prior over programs, and the recognition network changes how
that space is searched \citep{dreamcoder}. Its drawing and construction tasks demonstrate
why compression can be functional: an abstraction makes a recurring
structure both shorter to express and easier to rediscover. This is more
specific than merely summarizing a successful conversation.

SceneCraft applies library improvement to spatial relations. It
decomposes a scene into a relational graph, instantiates
constraint-scoring functions, searches for a layout, and uses rendered
feedback to revise the graph, functions, or arguments. An outer loop
reviews function revisions across queries and consolidates them into a
reusable Python library. The paper's parallelism example adds
orientation agreement to a function that previously considered location
alone \citep{scenecraft}. The persistent update is
executable knowledge. Unlike DreamCoder's coupled library and
recognition learning, SceneCraft updates this knowledge without
backpropagating through the LLM.

Reusable abstractions therefore have at least three concrete forms in
this literature: learned symbolic primitives in DreamCoder, revised
constraint functions in SceneCraft, and designed relational operators in
aDSL \citep{dreamcoder, scenecraft, adsl}. Their origins differ, but all
alter how complex construction is expressed. An abstraction can also
hide assumptions about scale, object orientation, or coordinate
conventions. A proposed consolidation protocol should test a revised
function on previous uses and new compositions, recording which
relational requirements it preserves. Shorter source alone cannot
establish that the abstraction remains useful under editing.

The location of an abstraction determines how failures can be repaired.
A SceneCraft constraint function is explicit code that can be inspected
and revised; a DreamCoder recognition preference is partly encoded in
network parameters; an aDSL relation is part of the interface exposed to
the agent. These differences imply distinct maintenance operations:
regression-testing a function, retraining a search model, or revising a
language primitive. For a visual authoring system, reporting only that
it has acquired a ``skill'' hides this operational distinction. The
reusable artifact, its inputs, and its validation conditions should be
named alongside any claimed transfer.

\begin{figure}[t]
\centering
\pandocbounded{\includegraphics[width=\linewidth]{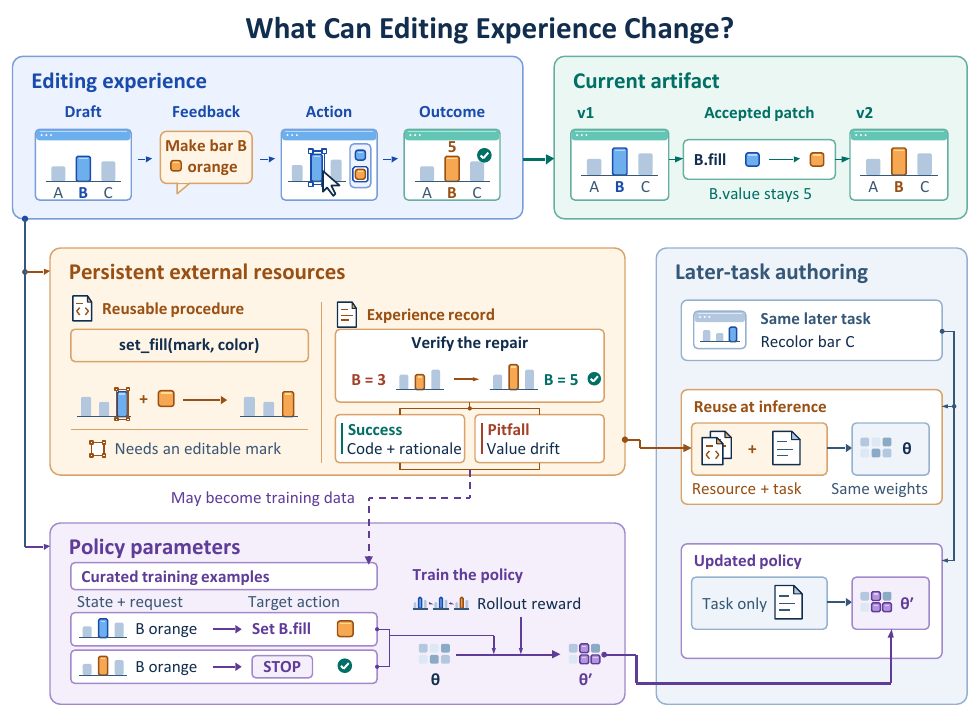}}
\caption{\textbf{Three locations of adaptation:} changing the current artifact,
changing persistent external resources, and changing policy parameters.
A successful repair is not automatically a memory update or a training
update. The dashed connection denotes a possible conversion of curated
experience into training data, rather than a mechanism asserted for
every cited method
\citep{rila, itercad, scenecraft, manimagent, viscoder2, mmrecoder}.}\label{fig:13_experience}
\end{figure}

\subsection{Experience and continual
adaptation}\label{experience-and-continual-adaptation}

Figure~\ref{fig:13_experience} distinguishes changes to the current artifact, persistent
resources, and model parameters.

Experience becomes adaptation only when it changes behavior on later
tasks. Repeatedly revising one artifact is within-task search; retaining
a corrected function, training on a trajectory, or retrieving a prior
lesson can affect subsequent tasks. SceneCraft provides executable
library updates, while DreamCoder combines replay, generated tasks, and
library growth \citep{scenecraft, dreamcoder}. These mechanisms occupy
different points between changing parameters and changing the context or
language available to a policy.

The episodic-memory ManimAgent of Jiang et al., distinct from Silva et
al.'s inference pipeline, offers a particularly explicit nonparametric
design. It separates text-based crash repair from visual reflection,
records execution traces, and stores two kinds of memory. Positive
records contain successful code and distilled rationales. Negative
records summarize lessons from crash-to-success transitions or
sufficiently improved visual revisions. Subsequent generation retrieves
success examples and known pitfalls through separate channels; model
weights remain unchanged \citep{manimagent}. Distilling a lesson
rather than storing only a raw code difference aims to remove incidental
variable names and scene constants while retaining an actionable
pattern.

Its evaluation procedure is also relevant to continual adaptation. The
memory grows on one task stream; frozen snapshots are then evaluated
read-only on disjoint probes. Matched retrieval and shuffled-memory
conditions help distinguish experience content from simply receiving
additional context. The paper uses blind human assessment as headline
evidence because the same VLM supplies visual scores and gates memory
writes \citep{manimagent}. This directly addresses a
feedback loop in which apparent improvement could reflect increasing
conformity to the gatekeeper. The implementation described in the source
has no capacity bound or eviction policy, leaving memory management as
an explicit limitation \citep{manimagent}.

The next research step is to connect these mechanisms under changing
visual-program environments. Browser behavior, plotting defaults, CAD
kernels, and asset libraries can alter whether previously successful
code still executes or preserves its meaning. A useful
continual-learning protocol would separate adaptation to a new
environment from remembering a new design, evaluate retention on older
tasks, and report the costs of accumulated memory, execution, and
retraining. It should also test whether a learned correction generalizes
across representations or only across cosmetic variants of one source.
These are proposed evaluation requirements; the studies discussed here
establish bounded forms of correction learning and experience reuse, not
a unified lifelong visual-code policy.

Across the seven stages, the central optimization question is what
survives beyond the current rendering: a stronger conditional generator,
a correction decision, a geometric prior, an executable abstraction, or
a retrievable lesson. Making that object explicit connects learning
objectives to the construction and editing operations the final system
can actually perform.

\section{Application: Visual Coding across Artifact
Domains}\label{application-visual-coding-across-artifact-domains}

\begin{figure}[!t]
\centering
\pandocbounded{\includegraphics[width=\linewidth]{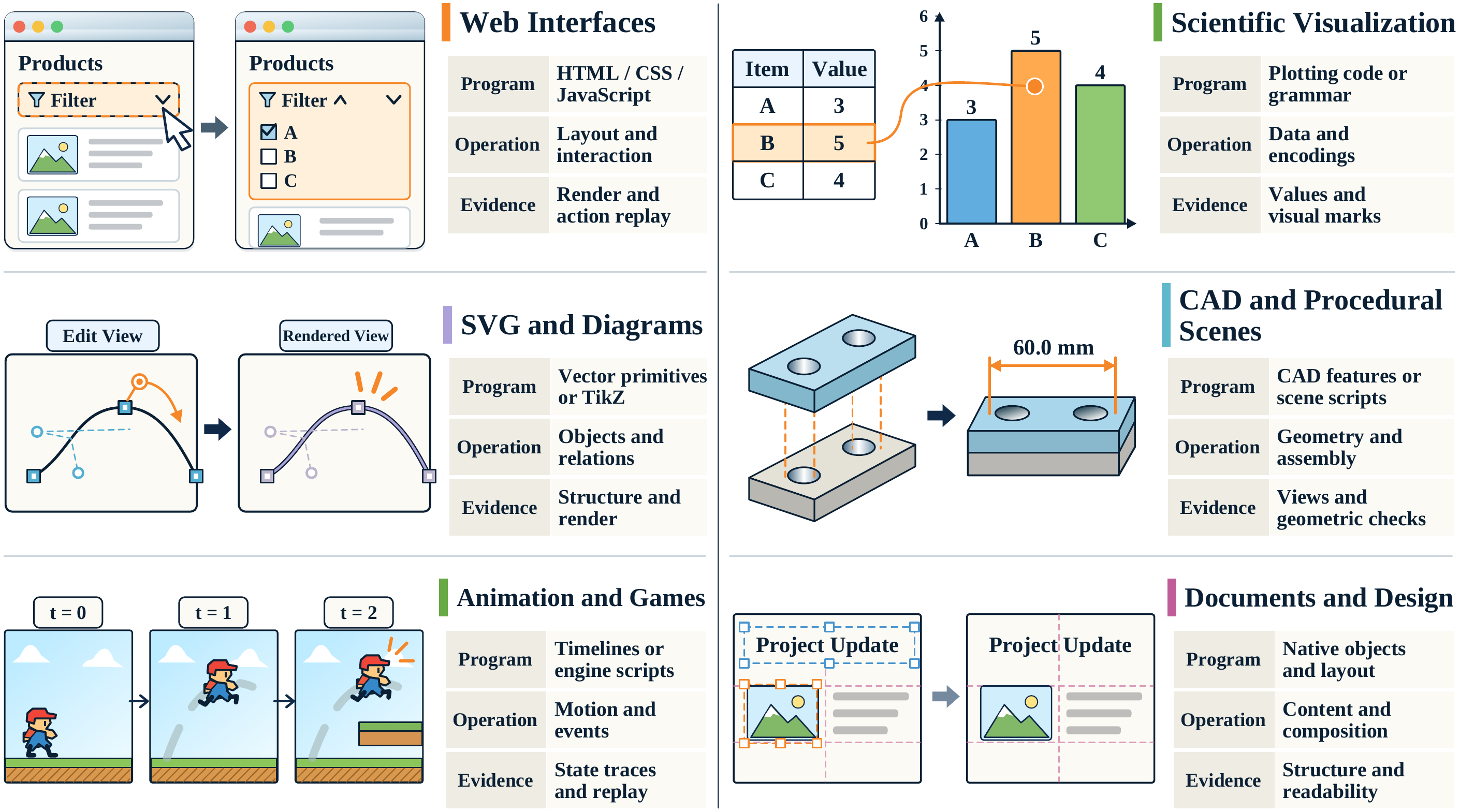}}
\caption{\textbf{Six artifact domains and their program--operation--evidence
interfaces.} A common authoring loop must specialize to data bindings,
geometric constraints, temporal transitions, or document objects. The
miniatures and interface summaries are schematic, not reproduced
benchmark outputs. Each evidence entry is illustrative rather than
exhaustive: domain-specific contracts determine which checks are
required
\citep{design2code, chartmimic, vectorgym, cadtests, animation2code, gamecraft, pptarena}.}\label{fig:14_applications}
\end{figure}

Visual coding spans artifacts that share an executable construction
process but expose very different notions of correctness. A webpage
combines layout with event-driven behavior; a chart binds marks to data;
a CAD assembly encodes geometry and physical relationships; an animation
unfolds over time. The value of a common framework is to reveal
transferable mechanisms while retaining these domain-specific contracts.
In each application, we ask what the program controls, which operations
constitute useful authoring, what observations reveal defects, and how a
finished artifact can be assessed. Figure~\ref{fig:14_applications} organizes these interfaces
across six artifact families.

\subsection{Web interfaces: from page reconstruction to interactive
projects}\label{web-interfaces-from-page-reconstruction-to-interactive-projects}

\subsubsection{Recovering layout and implementation
structure}\label{recovering-layout-and-implementation-structure}

Screenshot-to-web generation begins with a severe ambiguity: pixels show
where elements ended up, but not whether their positions came from
normal flow, flexbox, a grid, or absolute coordinates. They also hide
component boundaries, style inheritance, responsive breakpoints, and
much of the event logic. Consequently, reconstructing a screenshot
requires selecting an implementation compatible with the visible
evidence. The choice becomes consequential when the page is resized,
populated with new content, or edited after generation.

pix2code established an early image-to-interface route through a
restricted DSL. Design2Code subsequently evaluates front-end
reconstruction on 484 curated real webpages, combining rendering-level
evidence with element-level measures and human assessment, while
WebSight and Web2Code scale synthetic and instruction-tuned
webpage-to-code datasets and evaluation suites
\citep{pix2code, design2code, laurencon2024websight, yun2024web2code}.
The evaluation scope expands from a restricted synthetic widget
vocabulary to curated real pages containing text, images, layout, and
style. DCGen adopts a divide-and-conquer strategy that segments complex
screenshots into manageable visual regions before code reassembly, and
DesignCoder introduces hierarchy-aware generation and self-correction,
making the organization of the inferred interface a direct part of
construction \citep{wan2024dcgen, designcoder}. A
hierarchical plan can coordinate repeated regions, but its value depends
on whether those regions remain meaningful in the delivered
implementation.

Local editing makes this dependency observable. In MT-Web2Code, regional
reconstruction and editing are evaluated using different evidence inside
and outside the requested region \citep{mtweb2code}. The distinction
corresponds to two authoring obligations: achieve the requested change
and preserve surrounding content. A whole-page replacement may improve
aggregate screenshot similarity while unnecessarily changing navigation,
typography, or repeated components. Thus reconstruction quality and
editing quality should be examined separately, even when both tasks use
the same browser and image comparison tools.

\subsubsection{Making interaction
observable}\label{making-interaction-observable}

A screenshot cannot identify the outcome of clicking a button. WebVIA
addresses this missing interface through exploration, interaction-aware
generation, and validation; its observations include states connected by
actions \citep{webvia}. RILA similarly uses browser replay to obtain
action and visual evidence and explicitly retains a best-so-far
candidate during revision \citep{rila}. These approaches extend the
target from an isolated page appearance to a set of observable
transitions. The resulting program must implement the route between
states, not merely contain static imitations of both.

InteractWeb-Bench broadens the task through user-agent behavior and imperfect
instructions, while FronTalk distinguishes informed requirement checking
from exploratory usability and rechecks earlier instructions
\citep{interactweb, frontalk}. This distinction matters in a multi-turn
project. A new feature can satisfy the latest instruction while breaking
a previously working flow. Requirement-aware tests can replay known
obligations, whereas exploratory interaction can expose discoverability
and navigation problems not expressed as exact assertions. Neither
channel subsumes the other.

WebGen-Agent connects screenshot and GUI-agent feedback to backtracking,
candidate selection, and step-level learning. UI2Code\(^N\) uses
relative candidate preferences and tournament-based rewards
\citep{webgenagent, ui2coden}. Their contrast concerns the organization
of improvement: one can learn from intermediate outcomes along a
development trajectory, or learn which candidate is preferred relative
to alternatives. A relative preference is useful for selecting a page
but does not itself identify the broken DOM node. Runtime diagnostics
and localized representations remain useful even with a stronger
preference-trained generator.

\subsubsection{Repairing deployed visual
behavior}\label{repairing-deployed-visual-behavior}

Frontend repair begins from an existing implementation, often with a
reproduction procedure or design requirement. DesignRepair combines
source and rendered evidence with design-guideline knowledge. SVRepair
constructs a semantic scene-graph representation and invokes focused
visual segmentation after failed validation. GUIRepair, introduced in
\emph{Seeing is Fixing}, reproduces visual issues and validates
candidate patches through rendered reproductions, with manual runtime
setup and package integration in the reported procedure
\citep{designrepair, svrepair, seeingfixing}. These systems illustrate
how the initial unit of reasoning can shift from a complete page to a
component, a visual relationship, or a reproducible failure.

Failure-aware memory adds another axis. FailureMem distills contrasts
between failed patches and developer fixes into context, cognition, and
code layers \citep{failuremem}. Such retrieval can help distinguish a
symptom from its cause, but a retrieved patch pattern must still fit the
current layout and dependencies. VisualRepair belongs to this wider
repair setting, in which a valid source modification must be tied back
to the visible defect \citep{visualrepair}. Across these approaches, the
central transferable mechanism is a reproducible loop: recover the
relevant state, apply a bounded change, rerun the trigger, and compare
both the intended correction and retained behavior.

For web applications, a useful evaluation bundle therefore contains
source/build success, screenshot evidence at specified viewports, action
traces, and preservation checks.

\subsection{Scientific visualization: data, encodings, and iterative
explanation}\label{scientific-visualization-data-encodings-and-iterative-explanation}

\subsubsection{Constructing a visualization from a
question}\label{constructing-a-visualization-from-a-question}

Chart generation is a joint problem of interpreting a question,
transforming data, selecting an encoding, and implementing a graphic.
LIDA makes this decomposition explicit through data summarization, goal
exploration, visualization generation, and infographic creation
\citep{lida}. MatPlotAgent combines query understanding, code debugging,
and visual feedback \citep{matplotagent}. Their common lesson is that
plotting syntax is only one stage of the task. A program can run
successfully while answering the wrong question, selecting the wrong
variables, or using a visually misleading mapping.

Declarative grammars such as Vega-Lite separate data fields, encodings,
composition, and interactions \citep{vegalite}. General plotting code
offers a broader computational surface, including arbitrary data
transformations, but often distributes the chart's meaning over many
statements. This tradeoff changes the authoring interface. An
encoding-level edit can directly replace the mapped variable, while a
Python edit may need to trace the data frame, transformation, plotting
call, and axis configuration together. The representation determines
which relationships can be inspected and changed as coherent units.

VisCoder2 develops visualization coding across multiple languages and
includes executable examples and correction dialogues, while
Text2Chart31 combines chart instruction tuning with automated execution
and visual feedback \citep{viscoder2, pesaranzadeh2024text2chart31}.
PlotGen separates numerical, lexical, and visual feedback roles, while
METAL uses specialized collaboration and investigates test-time compute
scaling \citep{plotgen, metal}. These systems expose complementary
sources of error. Numerical checks can catch incorrect values even when
the chart is attractive; lexical checks can catch missing labels; visual
feedback can catch occlusion and poor spacing. Their integration is more
informative than treating every failed chart as a generic image
mismatch.

\subsubsection{Reconstruction, repair, and conversational
refinement}\label{reconstruction-repair-and-conversational-refinement}

Plot2Code evaluates multimodal models across 368 diverse scientific
plots with execution pass rate, text matching, and visual judgment
\citep{wu2024plot2code}, while ChartMimic provides 4,800
figure--instruction--code triplets and separates direct reconstruction
from customized generation \citep{chartmimic}. A reference image constrains appearance, but
customization requires identifying the variables that can change while
preserving the chart's organizing structure. RealChart2Code adds
authentic data, complex plots, and conversational refinement, bringing
source-data consistency into the reconstruction setting
\citep{realchart2code}. These tasks share rendering tools but differ in
their available evidence: a screenshot alone may not reveal exact
values, while a supplied data table allows explicit value checks.

ChartIR separates visual understanding from code translation using
structured descriptions of the reference chart and discrepancies between
the reference and generated charts. VisEditBench distinguishes
feedback-guided repair from reference-guided restyling
\citep{iterchart, viseditbench}. This distinction affects the
appropriate correction. Repairing an incorrect legend may require a
local binding change; transferring a visual style can alter several
coordinated properties without changing data. Treating both as
unrestricted regeneration discards the useful constraints already
present in the source.

ChartEditBench makes multi-turn state dependence explicit: later
requests operate on previous predictions, with a documented fallback
when rendering fails, and some quality summaries condition on successful
rendering \citep{charteditbench}. The resulting trajectory measures more
than independent one-turn ability. Earlier mistakes alter the context
and can accumulate. MM-ReCoder trains multi-turn correction through
environment interaction, while ViCo combines reflection trajectories and
outcome-based optimization \citep{mmrecoder, vico}. These methods target
the policy that converts an imperfect current chart into a better next
chart, rather than only improving the initial rendering.

VisInteract studies intent recovery under imperfect visualization
queries \citep{visinteract}. In this setting, the best next action can
be clarification rather than a source edit. The visual artifact
functions as shared evidence: a user can point to a series or region,
and the system can translate that reference into the corresponding
program object. This observation links interface design to learning. An
editor needs not only code knowledge, but also a stable mapping among
user language, visible marks, and source entities.

\subsubsection{Scientific validity beyond
appearance}\label{scientific-validity-beyond-appearance}

Scientific workflows often include loading data, selecting variables,
processing results, and exporting figures. SciVisAgentSkills supplies
reusable tool-specific procedures, and its assessment depends on the
harness that loads and exposes those skills. SciVisAgentBench combines
visual, execution, rule-based, and case-specific outcome checks
\citep{scivisskills, scivisbench}. These resources shift attention
toward the complete workflow that produces a scientific result. A
beautiful image is insufficient if its preprocessing or variable
selection is wrong.

The practical implication is to retain a data-to-mark trace where
possible. For a bar chart, a test can connect each mark to the
corresponding transformed value; for a simulation view, the test can
verify the selected field, time step, and transfer function. Such tests
are proposed evaluation practices, not capabilities automatically
supplied by all plotting agents. They become especially valuable when
visual similarity admits multiple plausible explanations. The most
useful chart systems combine visual feedback with checks on the
quantities that the image is intended to communicate.

\subsection{Structured graphics: SVG, diagrams, and scientific
figures}\label{structured-graphics-svg-diagrams-and-scientific-figures}

\subsubsection{Choosing semantic objects rather than only
curves}\label{choosing-semantic-objects-rather-than-only-curves}

SVG can express paths, text, groups, transformations, fills, and
geometric primitives. StarVector predicts SVG source from images or text
and emphasizes this richer vocabulary, and LLM4SVG introduces learnable
semantic tokens and large-scale instruction tuning to represent complex
multi-primitive vector graphics \citep{starvector, xing2024llm4svg}. DiffVG
supplies a complementary route by differentiating through vector
rasterization, allowing continuous parameters to be fitted to
image-space objectives \citep{diffvg}. The two interfaces address
different parts of reconstruction: source generation can propose a
discrete structure, whereas differentiable optimization can refine
parameters within an available structure.

This distinction is important for editability. An icon represented as
hundreds of unrelated paths may match a raster target, yet be difficult
to recolor or rearrange semantically. A group corresponding to a named
object exposes a useful operation even if both programs render
similarly. VCode uses SVG as a symbolic intermediate representation for
downstream visual questions, illustrating how source structure can also
support reasoning \citep{vcode}. Its downstream question-answering
assessment should be distinguished from a direct guarantee that every
recovered source entity corresponds to the intended object.

IntroSVG combines generation and critique supervision, corrections from
failed drafts, and generation-focused preference optimization. Its
ablation separates learned initialization from iterative deployment:
after mixed supervised training, FID is 30.15; generation DPO reduces it
to 29.76; enabling the iterative loop reduces it further to 26.18 in the
reported evaluation \citep{introsvg}. These within-study
results distinguish a change in the generator from additional
inference-time correction. RefineSVG instead makes the discrepancy
observation explicit through luminance, chrominance, and edge residuals
and includes both visual and code-efficiency signals in its reward
\citep{refinesvg}. This is a comparison of feedback interfaces, not a
controlled comparison of performance between the two systems. The
residual map points to where rendering differs; the source model must
still decide which primitive or relationship to change. A compact
program can be preferable for maintenance, but compactness alone cannot
establish semantic grouping. These are distinct design objectives that
can sometimes align and sometimes conflict.

\subsubsection{From spatial layout to relational
meaning}\label{from-spatial-layout-to-relational-meaning}

Scientific diagrams encode relationships that are not reducible to local
pixel appearance. A misplaced arrowhead can reverse a causal or
dependency claim. DeTikZify maps figures and sketches to TikZ and uses a
search procedure over candidate programs. TikZ verification studies
localized editing under imperfect visual feedback
\citep{detikzify, tikzverification}. Together, they expose two stages of
the problem: recover a plausible program and determine whether a
particular revision actually corrected the intended relation.

OmniDiagram constructs task-specific visual questions as
rendered-outcome rewards, separating question construction from online
answer evaluation \citep{omnidiagram}. This converts some semantic
requirements into questions about the produced diagram. The quality of
that signal depends on what questions are asked and whether the
evaluator can reliably inspect the relevant feature. For example, asking
whether two named nodes are connected is more targeted than asking
whether a diagram looks professional, but it still requires a
sufficiently observable rendering and an accurate answerer.

LiveFigure generates executable figure-construction scripts through
PowerPoint while retaining native vector elements \citep{livefigure}.
This connects visual coding to a common downstream editing environment.
The output language need not be a conventional source file exposed to
the final user: a script can construct a native document whose objects
remain individually editable. What matters is that the construction
preserves an operational relationship between semantic elements and
editable objects.

\subsubsection{Assessing reconstruction and future
use}\label{assessing-reconstruction-and-future-use}

VectorGym includes generation, sketching, editing, and related tasks,
using different metrics across tasks. DrawAI evaluates
raster-to-editable reconstruction through structural rules and visual
rubrics, including 39 evaluation criteria \citep{vectorgym, drawai}.
More broadly, both resources motivate separating rendered fidelity from
structural usefulness. A benchmark can inspect whether text remains
text, whether objects are grouped appropriately, and whether a requested
local change can be completed without reconstructing the entire
artifact.

Reusing figures across papers, slides, and posters makes these
structural differences consequential: size, labels, color, and
composition must change while communicative relations survive.
Section~\ref{frontier-generalization-reliability-efficiency-and-human-control}
develops intervention and handoff designs that test this continuation
capability.

\subsection{CAD and procedural scenes: geometry, constraints, and
observations}\label{cad-and-procedural-scenes-geometry-constraints-and-observations}

\subsubsection{Construction sequences and geometric
obligations}\label{construction-sequences-and-geometric-obligations}

CAD programs encode a construction history rather than a single view.
DeepCAD learns command sequences, Text2CAD generates sequential CAD
constructions from multi-level text prompts, and CAD-Recode
reverse-engineers executable CadQuery programs directly from 3D point
clouds, while CAD-oriented language agents operate through tools that
execute and inspect such constructions
\citep{deepcad, khan2024text2cad, rukhovich2024cadrecode, cadsurvey}. CAD-Assistant uses FreeCAD-based tools with
rendered and cross-sectional observations; CADSmith combines execution
repair with kernel measurements and visual assessment
\citep{cadassistant, cadsmith}. Cross sections and measurements supply
evidence that an exterior image can miss, including internal cavities,
dimensions, and relationships among features.

CADTests makes geometric requirements executable through predicates over
boundary representations and assesses tests through mutations and
validity-preserving transformations \citep{cadtests}. This changes the
feedback from an appearance judgment to a statement about a specified
geometric property. It also requires the requirement to be formalized
correctly. A test for volume does not establish the intended topology,
and a correct diameter does not establish the location of a hole. A
useful suite therefore follows the design contract, rather than treating
one scalar geometric measure as universal quality.

IterCAD reconstructs from orthographic views through a revise-or-stop
policy. CADReasoner uses best-so-far retention and geometry-guided beam
selection, with scan-track ranking tied to observed scan evidence.
CADCodeVerify prompts a VLM to generate and answer validation questions
about a rendered CAD object, then uses the feedback to revise the CAD
code \citep{itercad, cadreasoner, cadcodevlm}. These approaches differ
in how they turn partial observations into candidate selection and
correction. Orthographic views, scans, executable predicates, and
generated questions expose different properties of the same solid.
Combining them is valuable when each resolves an ambiguity left by the
others.

\subsubsection{Parts, assemblies, and physical
requirements}\label{parts-assemblies-and-physical-requirements}

ShapeAssembly exposes part proxies, attachments, hierarchy, and
continuous parameters \citep{shapeassembly}. More recent procedural
assembly interfaces similarly make relations explicit. Procedura uses
named parts and typed mates; ArtiCAD connects planning, generation, and
assembly through named local attachment frames and routes design versus
code errors through rollback \citep{procedura, articad}. The important
mechanism is a shared interface across stages. If a part is generated in
an inconsistent coordinate frame, an otherwise sensible assembly plan
can fail. Named attachment frames make that interface inspectable.

Son et al.~study generation of assembled multi-part STEP artifacts under
geometric and finite-element-analysis requirements, using a text-only
blueprint schema, multiview rendering, and typed simulation feedback
\citep{feacad}. This establishes a distinct application regime: a
visually plausible object may violate the stated physical requirement.
Simulation is therefore part of the relevant environment, with its own
boundary conditions and assumptions. The final artifact must be judged
against the task's specified physical contract, rather than inferred to
be mechanically sound from a rendering.

\subsubsection{Procedural scene construction and inverse
graphics}\label{procedural-scene-construction-and-inverse-graphics}

Scene generation adds assets, materials, lighting, cameras, and spatial
relationships. 3D-GPT translates instructions into parameterized
procedural operations \citep{gpt3d}. CityX coordinates city-generation
plugins from multimodal instructions. Infinigen supplies rule-based
procedural generation of natural scenes and assets
\citep{cityx, infinigen}. These systems illustrate the productive role
of a domain generator: the language policy need not invent every mesh if
it can choose and parameterize appropriate construction procedures.

SceneCraft combines retrieved assets, relational constraints, visual
revision, and a skill library. BlenderAlchemy searches over executable
Blender edits using visual state evaluation. LL3M uses shared context
and API-documentation retrieval during creation and refinement
\citep{scenecraft, blenderalchemy, ll3m}. Their action spaces differ:
selecting an asset, changing a relational layout function, and modifying
arbitrary Blender code impose different burdens on the policy and
validator. A successful scene pipeline often mixes these operations,
retaining specialized tools for low-level geometry and using language
for composition and revision.

VIGA interleaves code execution, rendering, inspection, memory, and
semantic skills. Thinking in Blender stages scene factors, while aDSL
offers relational operators and composable hierarchy. SceneAssistant
combines object generation, atomic scene operations, and rendered
feedback for open-vocabulary scenes
\citep{inversegraphics, thinkingblender, adsl, sceneassistant}. These
methods expose different control interfaces: semantic inspection skills,
staged scene factors, relational operators, and atomic scene operations.
Instead of repeatedly guessing independent coordinates, a system can
edit alignment, attachment, scale relations, or a named stage of scene
construction.

Extending this inverse-graphics loop from static scenes to
physics-enabled environments also connects visual coding to programmatic
\emph{real-to-simulation} (Real2Sim) construction. When a pipeline
recovers real observations into explicit scene scripts, articulated
assemblies, and physical contracts rather than opaque neural fields or
raw meshes, the resulting simulator exposes controllable geometry,
joints, and physical parameters---a regime already prefigured by
inverse-graphics agents, articulated CAD assemblies, physics-guided
simulation feedback, and executable physical world models
\citep{inversegraphics, thinkingblender, articad, feacad, codeasworlds}.
By contrast, purely photometric neural reconstructions (such as radiance
fields or Gaussian splats without an explicit symbolic object model) lie
outside core visual coding for the same reason as direct raster
generation (Section~\ref{visual-coding-and-direct-raster-generation}):
they reproduce appearance without exposing an editable program
structure.

Evaluation must distinguish the observed views from the underlying
scene. BlenderGym studies code-based graphics editing and the allocation
of generation and verification compute. 3DCodeBench combines execution,
geometry, multi-view evidence, and preference, with metric-specific
treatment of failures \citep{blendergym, code3dbench}. In penalized
reporting, failed instances receive zero for higher-is-better similarity
metrics, whereas Chamfer distance uses a run-relative penalty of 1.5
times the maximum distance among successful instances. For practical
authoring, the most useful bundle joins renderability, relevant
geometry, view coverage, and editable structure; no single image
captures all four.

\subsection{Animation, games, and interactive
explanations}\label{animation-games-and-interactive-explanations}

\subsubsection{Programs that unfold over
time}\label{programs-that-unfold-over-time}

Animation source controls object identities, trajectories, timing,
transitions, and composition. Animation2Code reconstructs web animations
from video and evaluates appearance and temporal similarity separately
across 1,069 benchmark videos \citep{animation2code}. Temporal evidence
matters because a correct-looking frame can occur in the wrong order or
at the wrong time. Conversely, matching a coarse sequence can hide
malformed geometry within individual frames. The output program must
explain both what appears and how it changes.

OmniManim uses visual planning, post-render diagnostics, and local
repair for educational animation. The episodic-memory ManimAgent retains
positive and negative reflection experience across tasks without weight
updates \citep{omnimanim, manimagent}. A separate study introduces
ManimTrainer for training and an inference pipeline also named
ManimAgent, comparing renderer-in-the-loop and documentation-augmented
strategies; its visual reward uses dynamic-time-warping alignment
\citep{manimtrain}. These works place improvements at three different
locations: construction and repair, external experience, and parameter
training. ManimTrainer makes the policy--runtime interaction measurable:
mean Visual Similarity is 37.6 after SFT versus 36.8 after GRPO under
vanilla inference, but 42.8 versus 44.2 with renderer-in-the-loop
inference, and 45.0 versus 45.5 when API documentation is also provided
\citep{manimtrain}. The ordering therefore depends on
deployment support in this study. The authors interpret some small-model
failures through context saturation; that explanation is a hypothesis
rather than an isolated causal result. Their shared operational
dependency is an executable timeline that can be inspected after
changes.

Educational animation also carries explanatory obligations. Labels
should track the intended objects, transitions should preserve identity,
and the order of events should support the explanation. A compilation
test can catch invalid code, but not an equation introduced before its
quantities are defined. This motivates observation at semantic
milestones as well as uniformly sampled frames, an active-observation
problem developed in Section~\ref{frontier-generalization-reliability-efficiency-and-human-control}.

\subsubsection{Games as programs, assets, and
behavior}\label{games-as-programs-assets-and-behavior}

Game generation combines source code with scenes, images, audio,
physics, and project configuration. GameDevBench includes changes to
code and multimodal project assets. GameCraft-Bench evaluates generated games
in a real engine using replayed gameplay and rubrics. OpenGame combines
project templates, debugging skills, and a specialized coding model,
while distinguishing build success, usability, and intent fulfillment
\citep{gamedevbench, gamecraft, opengame}. These distinctions are
necessary because a project can build but remain unplayable, or be
playable while implementing the wrong objective.

Replay provides repeatable evidence for a chosen trajectory. It can
expose movement, collisions, scoring, and progression under the tested
actions. It does not enumerate every reachable state. The relevant
authoring challenge is to select trajectories that exercise the
requested mechanic and its interactions with existing systems. For
example, adding a jump mechanic requires more than a visually plausible
airborne frame: the input, state transition, collision response, and
return to control must agree.

Interactive scientific explanations occupy a related regime.
InteractScience combines functional tests with visually grounded checks
\citep{interactscience}. Here a slider or simulation control should
change a meaningful scientific quantity, and the displayed explanation
should reflect that change. The program is both the rendered
presentation and the executable model behind it. Source-level checks can
verify relationships that a static screenshot leaves unresolved.

Code as Worlds and Tycho are useful adjacent examples because they
construct executable hypotheses for physical or game reasoning
\citep{codeasworlds, tycho}. Their objective need not be a polished,
editable visual artifact. We use them to clarify a transferable
mechanism---testing a programmatic hypothesis against
observations---while retaining the distinction between predicting a
world's transitions and authoring a user-facing experience.

\subsection{Documents and design: content, composition, and native
editing}\label{documents-and-design-content-composition-and-native-editing}

\subsubsection{From source material to a designed
artifact}\label{from-source-material-to-a-designed-artifact}

Posters and presentations begin with a content-selection problem. A
system must recover claims, figures, relationships, and audience needs
before allocating space. Paper2Poster combines asset extraction, layout
planning, and visual refinement. Any2Poster accepts multiple source
modalities and combines source-information probes with visual evaluation
\citep{paper2poster, any2poster}. These pipelines show why document
generation cannot be reduced to placing text in boxes: an appealing
composition can omit the main finding or misrepresent the source.

DesignAsCode uses semantic planning and visual-aware reflection to
produce HTML/CSS designs. Editable Visual Design combines generated
visual assets with editable text and composition layers
\citep{designascode, editabledesign}. Hybrid construction is useful
because not every visual element benefits from the same representation.
A photographic background may be a raster asset, while labels, logos,
and data graphics need independent controls. The design remains
meaningfully editable when the important elements retain those controls
and their dependencies are preserved.

PosterMELD reports request-level Print-Ready Rate, conditional
craftsmanship, harmony, and expressiveness (CHE) scores on print-ready
outputs, and native editability separately \citep{postermeld}. That
separation mirrors an actual delivery decision. A beautiful result
available for only a subset of requests is different from a consistently
delivered, print-ready artifact. Quality summaries should preserve the
relevant denominator, especially when failed rendering, missing assets,
or incomplete content prevent delivery.

\subsubsection{Native document state and controlled
transformation}\label{native-document-state-and-controlled-transformation}

SLIDEFORGE recovers a Deck State Graph and applies slide-native
transformations, with preservation and editability included in its
assessment. SeaSlides introduces a semantic component layer separating
authoring content from backend rendering and staged checks
\citep{slideforge, seaslides}. Both approaches make document structure
an explicit state, but at different levels. One emphasizes recovered
native objects and transformations; the other separates semantic
authoring decisions from rendering details. These interfaces support
reuse when a change affects several coordinated objects.

DeepPresenter conditions presentation refinement on rendered
environmental observations. PPTArena assesses instruction following
through structural differences and visual quality through manually
verified task-specific rubrics \citep{deeppresenter, pptarena}. The
distinction is central for slide editing. Moving a title should leave
body content and figures intact; changing a theme may legitimately
modify many style properties. Structural and visual evidence together
can express the permitted scope of the change.

Native editability also changes the final user's role. The user may
continue in PowerPoint, a browser editor, or a design application after
the generation system stops. A source file that only embeds a flattened
image offers different continuation affordances from a document with
editable text, groups, and vectors. This is why document-oriented visual
coding should evaluate the delivered object model as well as the
exported PDF or screenshot.

\subsection{Benchmarks and reusable
resources}\label{benchmarks-and-reusable-resources}

The benchmark landscape can be organized by the authoring obligation it
observes. Reconstruction asks whether an implementation reproduces
supplied evidence. Instruction-based generation asks whether the
artifact satisfies an open-ended specification. Editing adds an initial
artifact and preservation requirements. Interaction and temporal tasks
add observations across states. Tables~\ref{tab:bench_web_vis} and
\ref{tab:bench_struct_doc} provide a compact navigation aid; the
categories overlap because several resources contain multiple tasks.

\begin{table}[t]
\centering
\caption{\textbf{Benchmarks for interfaces and scientific
visualization.} Entries compare the tasks and the evidence each benchmark collects.}\label{tab:bench_web_vis}
\footnotesize
\setlength{\tabcolsep}{4pt}
\begin{tabular}{@{}
  >{\raggedright\arraybackslash}p{(\linewidth - 6\tabcolsep) * \real{0.2500}}
  >{\raggedright\arraybackslash}p{(\linewidth - 6\tabcolsep) * \real{0.2500}}
  >{\raggedright\arraybackslash}p{(\linewidth - 6\tabcolsep) * \real{0.2500}}
  >{\raggedright\arraybackslash}p{(\linewidth - 6\tabcolsep) * \real{0.2500}}@{}}
\toprule\noalign{}
\textbf{Resource} & \textbf{Principal task interface} & \textbf{Evidence emphasized} & \textbf{Interpretation for system design} \\
\midrule\noalign{}

Design2Code; Web2Code \citep{design2code, yun2024web2code} & Screenshot
to webpage & Rendered fidelity, elements, human judgment & Tests visible
reconstruction; additional states require additional evidence. \\
MT-Web2Code \citep{mtweb2code} & Regional generation and editing &
In-region change and out-of-region preservation & Makes the scope of a
modification explicit. \\
InteractWeb-Bench; FronTalk \citep{interactweb, frontalk} & Interactive
requirements and user behavior & Actions, requirement checking,
exploratory use & Extends evidence beyond the initial page. \\
Plot2Code; ChartMimic; RealChart2Code \citep{wu2024plot2code, chartmimic,
realchart2code} & Figure/instruction/data to chart code &
Reconstruction, customization, data and refinement & Separates visible
style from available data evidence. \\
ChartEditBench; VisEditBench \citep{charteditbench, viseditbench} &
Stateful editing, repair, restyling & Rendered quality and edit-specific
outcomes & Requires tracking predecessor state and failures. \\
SciVisAgentBench \citep{scivisbench} & Scientific visualization
workflows & Execution, visual, rule-based, case-specific checks &
Connects the figure to its computational workflow. \\
\bottomrule\noalign{}
\end{tabular}
\end{table}

\begin{table}[t]
\centering
\caption{\textbf{Benchmarks for structured, spatial, temporal, and
document artifacts.} CADTests is the method and CADTestBench its
benchmark.}\label{tab:bench_struct_doc}
\footnotesize
\setlength{\tabcolsep}{4pt}
\begin{tabular}{@{}
  >{\raggedright\arraybackslash}p{(\linewidth - 6\tabcolsep) * \real{0.2500}}
  >{\raggedright\arraybackslash}p{(\linewidth - 6\tabcolsep) * \real{0.2500}}
  >{\raggedright\arraybackslash}p{(\linewidth - 6\tabcolsep) * \real{0.2500}}
  >{\raggedright\arraybackslash}p{(\linewidth - 6\tabcolsep) * \real{0.2500}}@{}}
\toprule\noalign{}
\textbf{Resource} & \textbf{Principal task interface} & \textbf{Evidence emphasized} & \textbf{Interpretation for system design} \\
\midrule\noalign{}

VectorGym; DrawAI \citep{vectorgym, drawai} & SVG tasks and editable
reconstruction & Visual quality, task-specific semantics, structure &
Distinguishes a matching picture from a useful object model. \\
CADTestBench \citep{cadtests} & CAD programs and executable tests &
B-rep properties, mutations, transformations & Tests specified geometric
obligations. \\
BlenderGym; 3DCodeBench \citep{blendergym, code3dbench} & Graphics
editing and procedural 3D & Renderability, views, geometry, compute
allocation & Couples quality to representation and observation
budget. \\
Animation2Code \citep{animation2code} & Video to animation source &
Appearance and temporal correspondence & Requires an explicit temporal
observation protocol. \\
GameDevBench; GameCraft-Bench \citep{gamedevbench, gamecraft} & Project
changes and generated games & Assets, engine execution, gameplay
evidence & Separates build success from working mechanics. \\
PPTArena; PosterMELD \citep{pptarena, postermeld} & Slide edits and
poster requests & Structural change, visual quality, readiness &
Includes continuation and delivery obligations. \\
ArtifactsBench; Omni-I2C \citep{artifactsbench, omnii2c} & Cross-domain
visual artifacts & Staged visual evidence; perceptual and symbolic
quality & Supports breadth while retaining task-specific
interpretations. \\
\bottomrule\noalign{}
\end{tabular}
\end{table}

ArtifactsBench contains 1,825 tasks and uses checklist-based assessment
with staged screenshots. Omni-I2C contains 1,080 structured visual
samples and distinguishes perceptual from symbolic quality
\citep{artifactsbench, omnii2c}. Such cross-domain resources are
valuable for characterizing performance across output languages and
artifact domains. Their breadth also creates a design challenge: the
observations appropriate for a poster are insufficient for a game, and a
metric for a static diagram does not measure long-term interaction. A
unified reporting format should therefore retain domain-specific checks
rather than average away their meanings.

Across these resources, three practices make results useful to readers.
First, identify the delivered object: a source file, a native project, a
flattened rendering, or a complete executable bundle. Second, report
which observations and operations the system received, including runtime
budget and failure handling. Third, preserve the connection between the
claimed capability and its test: reconstruction, controlled editing, and
interactive behavior are related but distinct. These practices turn
benchmark results into evidence about design choices in the
policy--representation--runtime system, which is the central object of
this survey.

\section{Frontier: Generalization, Reliability, Efficiency, and Human
Control}\label{frontier-generalization-reliability-efficiency-and-human-control}

Visual authoring depends on the joint design of a learned policy, an
executable representation, and a runtime that observes and revises its
consequences. Progress along one component can expose limitations in
another. Better perception cannot recover a relation absent from the
output language; richer structure does not ensure that an editor uses it
correctly; additional execution helps only when its observations inform
the next decision. The frontier therefore concerns how these components
cooperate under unfamiliar tasks, incomplete evidence, limited
resources, and changing human requirements.

Four axes organize the following nine research directions.
\textbf{Generalization} concerns transfer beyond familiar source
families and environments. \textbf{Reliability} concerns identifying
defects, preserving requirements, and acting appropriately on uncertain
feedback. \textbf{Efficiency} concerns how computation and accumulated
experience translate into useful authoring. \textbf{Human control}
concerns whether people can express, inspect, and revise what matters.
Each direction starts from observed methods, identifies a technical
bottleneck, and specifies an experiment that could test a proposed
advance. Table~\ref{tab:frontier} summarizes these designs; the subsequent discussion
explains their mechanisms and controls.

\begin{table}[t]
\centering
\caption{\textbf{Research directions across generalization, reliability,
efficiency, and human control.} Limitations identify the mechanism each
proposed design targets; the evaluation column specifies prospective
tests rather than reported results.}\label{tab:frontier}
\footnotesize
\setlength{\tabcolsep}{4pt}
\begin{tabular}{@{}
  >{\raggedright\arraybackslash}p{(\linewidth - 6\tabcolsep) * \real{0.2500}}
  >{\raggedright\arraybackslash}p{(\linewidth - 6\tabcolsep) * \real{0.2500}}
  >{\raggedright\arraybackslash}p{(\linewidth - 6\tabcolsep) * \real{0.2500}}
  >{\raggedright\arraybackslash}p{(\linewidth - 6\tabcolsep) * \real{0.2500}}@{}}
\toprule\noalign{}
\textbf{Direction} & \textbf{Present limitation} & \textbf{Research lever} & \textbf{Evaluation design} \\
\midrule\noalign{}

1. Transfer across representations & Shared appearance conceals
different editable semantics & Typed operations with executable domain
adapters & Hold out representations and compositions; test corresponding
edits. \\
2. Adaptation to new states and environments & Synthetic errors and
fixed runtimes narrow training coverage & Student-generated failures
plus controlled environment changes & Separate source families and vary
environment and error origin. \\
3. Active observation & Fixed screenshots or views leave relevant
properties hidden & Requirement-conditioned selection of views, events,
and tests & Matched initial appearances; measure failure discovery per
observation cost. \\
4. Preservation across edit sequences & Local changes can invalidate
earlier requirements & Persistent contracts, dependency tracking, and
rollback & Branching edit histories with target and retained
predicates. \\
5. Calibrated verification & Judge confidence and feedback usefulness
can diverge & Property-specific checks and learned acceptance or
stopping & Measure false acceptance and revision harm on held-out
defects. \\
6. Adaptive computation & Fixed generation and checking budgets waste
resources & Scheduling by predicted improvement and actual cost &
Quality--cost curves under matched end-to-end budgets. \\
7. Experience consolidation & Libraries, memory, and weights retain
different knowledge & Selective conversion of episodes into reusable
functions or training & Transfer, retention, stale-knowledge recovery,
and total resource accounting. \\
8. Human-editable controls & Source availability does not establish
usable authoring & Semantic objects and inspectable dependencies &
Matched initial fidelity followed by human editing and handoff tasks. \\
9. Intent negotiation & Ambiguous instructions admit incompatible valid
outputs & Clarification, alternatives, and revision of assumptions &
Controlled ambiguity followed by studies with real users. \\
\bottomrule\noalign{}
\end{tabular}
\end{table}

\subsection{Generalization}\label{generalization}

\subsubsection{Transfer operations across executable
representations}\label{transfer-operations-across-executable-representations}

Current methods reveal both common structure and representation-specific
specialization. StarVector learns SVG tokens that preserve multiple
primitive types, DeTikZify learns scientific figures as TikZ, and
VisCoder2 trains visualization code across several languages
\citep{starvector, detikzify, viscoder2}. ShapeAssembly and DeepCAD
encode different construction semantics even within three-dimensional
modeling: hierarchical attachments versus ordered sketch-and-extrude
operations \citep{shapeassembly, deepcad}. These studies provide
concrete representations and learning mechanisms from which to
investigate transfer beyond sharing a backbone.

The difficult correspondence is between operations, not simply images or
token strings. Resizing a diagram node should reposition attached edges;
rebinding chart data should recompute marks; changing a CAD dimension
should propagate through dependent features. Two representations can
match before an edit while exposing different dependencies afterward. A
universal intermediate language could aid transfer, but excessive
abstraction could erase domain constraints, while a detailed language
could reproduce the complexity of every backend.

A testable design would represent shared operations through typed
objects, relations, and invariants, with executable adapters to each
domain. Training would combine rendering correspondence with matched
interventions: the same semantic change would produce different source
edits but compatible observable outcomes. Evaluation should hold out
both a representation and a composition of familiar operations. Compare
direct multilingual code prediction, a shared intermediate
representation, and domain-specific policies under matched training and
execution budgets. Measure successful target changes, preserved
relations, adapter failures, and the cost of additional supervision. The
central hypothesis is that operation-level correspondence transfers
dependency reasoning more effectively than appearance-only alignment. It
would be weakened if gains disappear when templates and source families
are separated.

\subsubsection{Learn adaptation from realistic failures and changing
environments}\label{learn-adaptation-from-realistic-failures-and-changing-environments}

IterCAD creates executable geometric errors through structured ShapeSpec
perturbations and learns revision and stopping behavior. MM-ReCoder
introduces teacher-generated chart corrections before optimizing its own
trajectories \citep{itercad, mmrecoder}. WebVIA constructs controlled
interactive webpages, while Infinigen exposes procedural scene
generation and geometric annotations \citep{webvia, infinigen}. Together
these methods supply practical ways to generate initial states,
intermediate defects, and observable consequences.

Their different construction processes raise a distribution problem.
Perturbing a correct design may produce cleanly localized errors,
whereas a deployed policy can create correlated mistakes in object
identity, numerical parameters, and program structure. Runtime changes
add another cause: the same program may behave differently with a new
plotting default, unavailable asset, or changed dependency. Treating all
failures as code-generation errors can train the policy to rewrite
correct logic when the environment is responsible.

A proposed adaptation study would cross error origin with environment
condition. Use semantic perturbations, actual student-generated
failures, and controlled dependency or asset changes, while keeping all
variants of an underlying source within the same split. Train policies
with explicit environment observations and compare them with code-only
correction policies and policies trained solely on synthetic corruption.
Evaluate on new source families and previously unseen combinations of
runtime changes. Diagnosis should distinguish code defects from
environmental causes before repair is assessed. Report correction
success, unnecessary rewrites, preservation, and retention on the
original environment. Learning from student states should improve
recovery from realistic failures; environment-aware policies should
avoid compensatory code changes that break later when the environment is
restored. This separates adaptation competence from memorizing
additional variants.

\subsection{Reliability}\label{reliability}

\subsubsection{Select observations that resolve consequential
uncertainty}\label{select-observations-that-resolve-consequential-uncertainty}

WebVIA demonstrates that interaction graphs provide evidence unavailable
in one webpage screenshot. CADTests instead exposes geometric and
topological requirements through executable tests
\citep{webvia, cadtests}. Temporal artifacts introduce another
observation dimension: Animation2Code distinguishes appearance from
temporal similarity, and OmniManim trains layouts with constraints on
interpolated frames between keyframes \citep{animation2code, omnimanim}.
These methods make observation choice part of the task, whether through
actions, geometric queries, or time sampling.

The remaining problem is deciding which evidence to obtain next.
Uniformly collecting more views or frames can be expensive and still
miss the relevant defect. Conversely, restricting verification to the
current rendering can leave hidden geometry, an unopened menu, or a
transient collision unexamined. The useful observation depends on both
the requested operation and uncertainty about its consequences. A policy
needs access to this dependence through the representation and runtime
interface.

One research design would give the authoring agent a budgeted menu of
camera changes, event sequences, time samples, and symbolic tests.
Construct paired artifacts with similar initial observations but
different responses to a specified intervention. Compare fixed
observation schedules, random sampling, and a learned selector
conditioned on the current requirement and suspected failure. Hidden
evaluation probes should remain inaccessible to the selector during
development. Measure defect discovery, missed requirements, successful
correction, and observation cost separately. For animation, include
failures between supplied keyframes; for interfaces, include state
transitions beyond the default page; for CAD, include properties absent
from the initial camera. Success would mean selecting evidence that
changes a consequential decision, rather than merely increasing the
quantity of visual context.

\subsubsection{Preserve requirements throughout branching edit
histories}\label{preserve-requirements-throughout-branching-edit-histories}

ChartEditBench continues from a model's previous prediction and falls
back to the last renderable state when an edit fails, making accumulated
state and recovery policy explicit \citep{charteditbench}.
BlenderAlchemy retains the current best candidate during selection,
while IterCAD learns when to revise or stop
\citep{blenderalchemy, itercad}. These mechanisms protect or control a
trajectory, but they address different aspects of persistence: execution
continuity, judged quality, and termination.

Preserving an artifact requires remembering which earlier requirements
remain active and where they are implemented. A small source patch can
have a large semantic effect through shared styles, data
transformations, or parent geometry. A complete rewrite can preserve
every visible element yet discard a dependency required by a later
request. The bottleneck is maintaining relationships among user
commitments, program objects, and tests as the source changes. Textual
history alone can be difficult to reconcile with renamed or regenerated
objects.

A testable system would maintain a versioned requirement set linked to
stable semantic objects and executable checks. Each edit would update
affected dependencies, re-evaluate relevant requirements, and retain a
recoverable prior state. Evaluate full regeneration, local patching, and
dependency-aware editing with the same backbone on branching histories
containing additions, reversals, and conflicting requests. Include cases
where an old requirement is explicitly withdrawn so that rigid
preservation is also penalized. Score the requested change, retained
requirements, rollback correctness, and unnecessary revalidation. An
additional handoff condition should let a second editor continue from
the stored state. This tests whether the representation preserves usable
commitments beyond the first policy's conversational memory.

\subsubsection{Calibrate verification to the decisions it
controls}\label{calibrate-verification-to-the-decisions-it-controls}

MM-ReCoder shows why attribute extraction and visual judgment provide
complementary rewards: a chart can obtain full rule-based reward despite
overlapping text \citep{mmrecoder}. The TikZ verification study finds
that refinement outcomes depend on the generator, verifier, and
feedback, with weaker and stronger generators benefiting differently
\citep{tikzverification}. ManimAgent separates human headline assessment
from the VLM that scores outputs and gates memory writes
\citep{manimagent}. These examples locate verification errors inside an
authoring process rather than treating judge quality as an isolated
ranking task.

A verifier must support several decisions: accept a result, request
another observation, localize a defect, suggest a correction, or stop
refining. Accuracy at one decision does not establish usefulness at
another. A judge may identify an imperfect layout but propose a harmful
edit; a conservative detector may prevent false acceptance while
triggering unnecessary rewrites. Moreover, training and judging with
related signals can encourage agreement with the evaluator's preferences
without improving the underlying requirement.

A proposed verification study would label properties and state
transitions separately. Build executable defects where possible and use
independent human annotation for visual or semantic properties that
resist formal checks. Compare a single global judge with
property-specific checks and a policy that chooses acceptance,
escalation, or revision. Hold out defect families and generator
families, and calibrate thresholds on a development set. Measure false
acceptance, false rejection, correct localization, and the probability
that acting on feedback improves or harms the artifact. Evaluate
stopping on already adequate outputs as well as recovery from failed
ones. The strongest test is improved end-to-end requirement satisfaction
at a fixed budget, accompanied by calibrated decisions about when the
available evidence is insufficient.

\subsection{Efficiency}\label{efficiency}

\subsubsection{Allocate computation according to the next useful
action}\label{allocate-computation-according-to-the-next-useful-action}

BlenderGym explicitly varies the allocation of queries between
generation and verification and finds that favorable allocations depend
on the total budget in its studied settings \citep{blendergym}.
DeTikZify spends additional inference effort on tree search, and
BlenderAlchemy trades breadth against successive refinement
\citep{detikzify, blenderalchemy}. These systems show that computation
can purchase different resources: another proposal, better selection, or
a deeper revision trajectory.

A fixed number of rounds ignores variation in defect type and
uncertainty. A syntax failure may need one targeted repair; a material
mismatch may require a new hypothesis; an apparently correct result may
need a discriminating test instead of another generation. Query counts
also hide costs: rendering a complex scene and executing a simple chart
can have very different latency, and a visual verifier may consume more
resources than a generator. Efficiency therefore depends on scheduling
across the entire runtime.

A research controller could predict the expected improvement and cost of
candidate actions, including generation, rendering, symbolic checking,
visual comparison, and stopping. Train these estimates from recorded
trajectories, then evaluate on new tasks and rendering conditions.
Baselines should include fixed schedules, simple error-driven rules, and
an oracle schedule computed retrospectively for analysis. Charge all
model calls, failed executions, rendering, and selection overhead to the
same budget. Report quality--cost curves and time to the first
acceptable artifact, alongside final quality and premature stops. A
useful controller should adapt when renderer cost or verifier
reliability changes. If its advantage comes only from a larger hidden
candidate pool, it has not demonstrated better allocation.

\subsubsection{Consolidate experience into the appropriate reusable
form}\label{consolidate-experience-into-the-appropriate-reusable-form}

DreamCoder learns both program-library abstractions and a recognition
model that guides search. SceneCraft consolidates revised spatial
functions into a reusable Python library. ManimAgent retains success
rationales and failure lessons in external memory without updating model
weights \citep{dreamcoder, scenecraft, manimagent}. These are distinct
mechanisms for preserving work already paid for, and they suggest
several alternatives to repeatedly rediscovering the same correction.

The unresolved decision is where a lesson should live. A general syntax
pattern may fit parameter learning; a validated spatial relation may fit
a callable function; a rare environment-specific failure may fit a
versioned memory record. Storing everything increases retrieval and
maintenance costs. Compressing everything into weights removes explicit
provenance and can make obsolete knowledge difficult to isolate.
Libraries can also accumulate assumptions that silently conflict with a
new environment or composition.

A proposed consolidation policy would choose among discarding an
episode, retaining a diagnostic, creating a tested function, and adding
a training example. Compare memory-only, library-only, parameter-only,
and selective hybrid systems on the same sequential task stream.
Evaluate frozen checkpoints on disjoint probes to separate accumulated
experience from test-time feedback, following the useful snapshot
principle in ManimAgent. Introduce controlled API or
coordinate-convention changes and test whether the system can revise or
retire stale knowledge. Measure new-task performance, retention on
earlier tasks, retrieval and training cost, library size, and recovery
after invalidation. This would test whether selective consolidation
offers a better quality--resource tradeoff than simply growing memory or
periodically fine-tuning on every successful trace.

\subsection{Human control}\label{human-control}

\subsubsection{Make semantic controls usable by subsequent
authors}\label{make-semantic-controls-usable-by-subsequent-authors}

DesignAsCode separates layout planning, asset acquisition, HTML/CSS
composition, and visual reflection, with explicit text and image
elements. aDSL exposes hierarchical assets and relational positioning;
ShapeAssembly represents part attachments and symmetry
\citep{designascode, adsl, shapeassembly}. These representations provide
concrete control surfaces that are absent from a flat rendering. Their
value for human work, however, depends on whether the intended author
can find and safely manipulate those controls.

Source availability and usable editability are different engineering
properties. A generated file may contain anonymous paths, repeated
constants, or dependencies that are technically explicit but difficult
to understand. Conversely, a compact abstraction may offer convenient
global control while obstructing a requested local exception. The
appropriate representation depends on the authoring operations, the
editor interface, and the user's expertise. Maximizing abstraction or
minimizing source length alone does not settle that choice.

A controlled study would match initial visual fidelity across
alternative representations, then ask users to perform predefined
semantic edits and continue one another's work. Example tasks include
replacing text while preserving typography, changing a dimension while
retaining attachment, and creating a local style exception without
affecting siblings. Compare raw source, named object controls, and a
dependency-aware interface, keeping agent assistance and task
instructions fixed. Measure completion, unintended changes, recovery
effort, and the correctness of users' predictions about edit effects.
Include both experienced and novice authors and distinguish learning the
interface from completing the task. The proposed hypothesis is that
explicit semantic identity and visible dependencies improve handoff and
predictability, even when they do not change the initial image score.

\subsubsection{Learn when to clarify, offer alternatives, and revise
assumptions}\label{learn-when-to-clarify-offer-alternatives-and-revise-assumptions}

VisInteract treats imperfect visualization queries as an interactive
intent-recovery problem. Its benchmark hides key intent features from
the authoring system and exposes them to a User Agent. Vis-MCTS
interleaves data queries, visualization code, and textual clarification,
shares information across rollouts, and obtains visual satisfaction
feedback at valid terminal nodes \citep{visinteract}.
ChartEditBench complements this setting by studying continued
modifications to an existing chart \citep{charteditbench}. The two
settings distinguish recovering an initially underspecified goal from
responding to a goal that evolves during editing.

Human control requires both. A system that never asks may commit to the
wrong aggregation or layout; one that asks about every detail transfers
the work back to the user. Alternative previews can reveal preferences
that are difficult to verbalize, but repeated exploration consumes
attention. The policy must estimate which uncertainty matters, the
representation must expose the alternatives, and the runtime must
preserve what the user has already accepted.

A testable design would compare immediate generation, fixed
clarification scripts, and a policy that chooses among asking, showing
alternatives, editing, and proceeding under an explicit assumption.
Start with controlled ambiguity and hidden intent features, then
evaluate with real users whose preferences can change after seeing an
artifact. User-simulator results and human-study outcomes should be
reported separately. Measure recovery of important requirements,
unnecessary questions, preference reversals handled correctly, user
effort, and the survival of accepted decisions after subsequent edits.
Randomize the order of alternatives to reduce presentation bias. Success
would be achieving an agreed artifact with predictable opportunities for
intervention, rather than maximizing agreement with a single reference
design or simulated satisfaction score.

These directions suggest a common experimental discipline: vary the
learned policy, representation, and runtime separately where possible,
then test their interaction on the same authoring contract. Report what
changed, what remained correct, what evidence was acquired, and what
resources and human effort were required. Such experiments would make
progress interpretable across domains while preserving the differences
between generating a plausible image, constructing a useful program, and
supporting continued authorship.

\section{Conclusion}\label{conclusion}

Visual coding translates human intent into executable, verifiable, and
revisable visual artifacts. Its scope spans reconstructing observed
designs, synthesizing new artifacts from multimodal specifications,
modifying existing programs while preserving prior commitments, and
implementing dynamic behavior across interaction or time. Across the
reviewed literature, these capabilities cannot be attributed to the
generator alone: the learned policy governs which constructions and
edits are proposed, the executable representation determines which
objects and dependencies can be controlled, and the runtime governs
which consequences are observed and which revisions survive.

The comparisons developed throughout this paper make this coupling
concrete. IterCAD's correction supervision and iterative deployment
produce markedly different outcomes from one-pass generation, showing
that training gains materialize through the behavior elicited by the
deployment loop \citep{itercad}. Likewise, retaining the
highest-scoring candidate in a visual search and restoring the last
renderable state after a failed edit protect distinct properties
\citep{rila, charteditbench}: one preserves a judged objective, whereas
the other preserves execution continuity, and neither alone guarantees
that all prior requirements survived. These distinctions explain why
improving a model, a representation, or a verifier in isolation does not
automatically yield commensurate gains in end-to-end visual authoring.

Several practical conclusions follow. First, executable representations
should be judged by the semantic operations and dependencies they
expose, not solely by the static rendering they reproduce. Second,
runtime feedback improves outcomes only when paired with informative
observations, fault localization, and disciplined state recovery. Third,
learning from correct final programs and learning to act on imperfect
intermediate states target fundamentally different distributions.
Fourth, domain-specific contracts remain indispensable even as models
and benchmarks span many artifact families: a chart, a CAD assembly, and
an interactive game are all executable programs, yet their decisive
failures demand distinct forms of evidence.

Looking ahead, the next generation of visual coding systems should make
these couplings explicit. Representations should retain semantic objects
and inspectable dependencies that support continued authorship; training
pipelines should incorporate realistic intermediate failures and
explicit stopping decisions; and verification should be calibrated to
the accept, inspect, and revise actions it controls. Evaluating systems
through meaningful interventions, cross-author handoffs, and end-to-end
compute budgets will align technical progress more closely with the
central goal of visual coding: turning human intent into reliable,
expressive, and lasting visual artifacts.

\phantomsection
\section*{Contributions}\label{sec:contributions}
\addcontentsline{toc}{section}{Contributions}

{\raggedright\noindent\textbf{Authors}\quad
Yuzhu~Wang$^*$, Tianfei~Ren$^*$, Junyan~Ye, Junpeng~Tan, Zhen~Fang,
Siqi~Dai, Dongzhi~Jiang, Siming~Chen, Yiming~Zhao, Minhao~Jing,
Donghao~Zhou, Wei~Liu, Wenhao~Yan, Ziyu~Guo, Yihang~Zou, Yixuan~Ye,
Weidong~Tang, Jiaxin~Lin, Feng~Zhao$^\dagger$, Yuzhi~Xu$^\dagger$,
Haodong~Li$^\dagger$, Pheng-Ann~Heng$^\dagger$\par}

\vspace{4pt}
{\small\setlength{\parskip}{1.5pt}%
\noindent $^*$~Equal contribution.\par
\noindent $^\dagger$~Corresponding authors.\par}

\clearpage
\setlength{\bibsep}{4pt plus 1pt minus 0.8pt}
\bibliographystyle{plainnat}
\bibliography{references}

\end{document}